\pdfoutput=1
\documentclass[11pt]{article}
\pdftrailerid{}
\usepackage[final]{acl}
\usepackage{times}
\usepackage{latexsym}
\usepackage[T1]{fontenc}
\usepackage[utf8]{inputenc}
\usepackage{microtype}
\usepackage{inconsolata}
\usepackage{graphicx}
\usepackage{booktabs}
\usepackage{amsmath}
\usepackage{amssymb}
\usepackage{multirow}
\usepackage{xcolor}

\title{Averaging, Not Adding: A Second Relevant Passage Can Lower an LLM Reader's Odds}

\author{Zongye Lyu \\
  Department of Data Science and AI, Monash University \\
  \texttt{zlyu0027@student.monash.edu}}

\hypersetup{pdftitle={Averaging, Not Adding: A Second Relevant Passage Can Lower an LLM Reader's Odds},pdfauthor={Zongye Lyu}}
\begin{document}
\maketitle
\begin{abstract}
Retrieval for retrieval-augmented generation is tuned with metrics like recall and nDCG, under which adding a relevant passage never lowers a list's score.
We test whether this holds for the large language model that reads the passages.
On questions from NQ and TriviaQA that a model cannot answer alone, we give it a passage that leads to the correct answer, with filler text.
We then replace the filler with a second relevant passage of the same length, which also leads to that answer, but less strongly.
In all ten open-weight models (1.5B to 72B parameters), this lowers the odds of that answer.
In their outputs, the models combine the evidence of the two passages as a weighted average that leans on the stronger one, not as a sum.
Yet in a list of ten with irrelevant passages, the same passage raises the odds.
What a passage contributes depends on the rest of the list.
\end{abstract}

\phantomsection
\section{Introduction}\phantomsection\label{sec:intro}

Retrieval-augmented generation (RAG) grew out of open-domain question answering.
Early extractive readers could lose accuracy as more paragraphs were given \citep{clark-gardner-2018-simple}, since extra documents bring noise as well as information \citep{kratzwald-feuerriegel-2018-adaptive}.
Generative readers that draw on many passages followed \citep{dehghani2019learning,lewis2020retrieval}, and \citet{izacard-grave-2021-leveraging} found that their reader's accuracy rose with the number of passages.
Today a retriever \citep{karpukhin-etal-2020-dense} hands the top $k$ passages to a large language model (LLM), the \emph{reader}, which generates the answer \citep{liu-etal-2024-lost}.
Which retriever and reranker to use, and how many passages to pass on, are commonly decided by scoring the retrieved list with metrics such as recall, nDCG and hit rate.
If a metric misjudges what a list is worth to the reader, the system is tuned toward the wrong lists.

These metrics were built for people who scan a ranking, and they share an assumption: a relevant passage can only help.
Recall and nDCG add up the relevance of the passages in a list, and hit rate asks whether any of them is relevant, so a list never scores lower because a relevant passage was added to it.
Metrics proposed for LLM readers keep this assumption or replace it without testing it: SePer asks that the utility of retrieval increase with the relevance of what is retrieved \citep{dai2025seper}, and UDCG averages per-passage utilities by design, without testing how the reader combines passages \citep{trappolini-etal-2026-redefining}.
Studies of what readers do with retrieved passages have mostly looked at passages that do not help: irrelevant passages can distract the reader \citep{cuconasu2024the,amiraz-etal-2025-distracting}, and where the relevant passage sits among them changes how well the reader uses it \citep{liu-etal-2024-lost,hutter2025lost}.

We ask how an LLM reader combines the evidence of the passages it reads.
If it adds the evidence up, as recall and nDCG do, a passage that leads it to the correct answer can only raise its odds of that answer, whatever else the list holds.
If it combines the evidence in another way, by averaging for instance, the same passage can lower the odds, and what a passage is worth depends on the rest of the list.

\begin{figure*}[t]
\centering
\includegraphics[width=\linewidth]{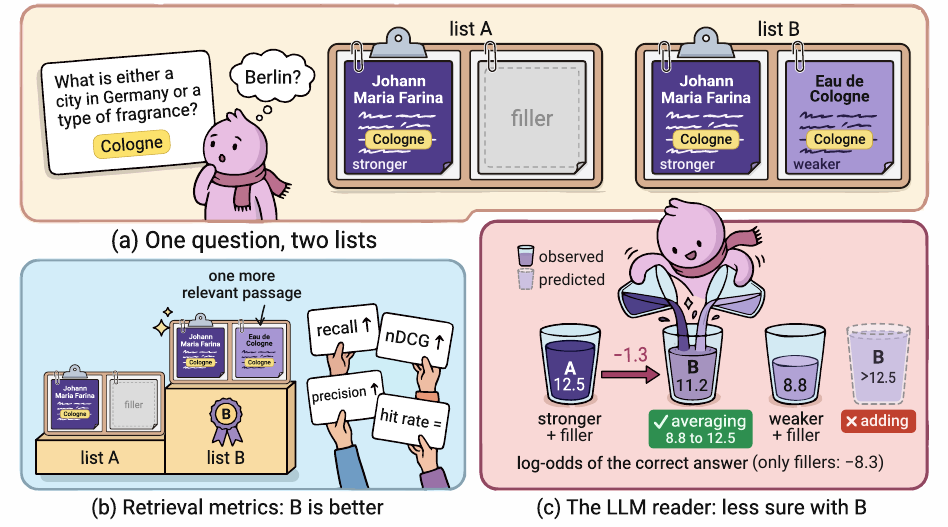}
\caption{Next to a stronger supporting passage, a weaker one raises recall, nDCG and precision and lowers the reader's odds of the correct answer.
One question, read by Qwen2.5-72B, which answers Berlin with no passage.
(a) List A holds the stronger supporting passage (a passage that leads the reader to the answer when read alone, here with the higher log-odds) and a length-matched filler; in list B the weaker supporting passage takes the filler's place.
(b) B has one more relevant passage, so recall, nDCG and precision rise and hit rate stays equal.
(c) The reader's observed log-odds of the correct answer fall from 12.5 to 11.2, between the values each passage gives next to a filler, as an average predicts, and below what adding predicts, which is more than 12.5. The weaker passage lowers them because it replaces text of almost no weight; replacing an irrelevant passage, it raises them (\S\ref{sec:averaging}). The glasses are not to scale.}
\label{fig:overview}
\end{figure*}

Figure~\ref{fig:overview} shows the two possibilities on one question.
Asked \emph{What is either a city in Germany or a type of fragrance?} (which calls for a single word naming both), Qwen2.5-72B answers Berlin.
Given a passage saying that the word ``Cologne'' became a household name for a perfume, it answers Cologne, and it does the same when given a second passage instead, from the article on Eau de Cologne.
A list that holds both passages scores higher on recall, nDCG and precision than a list of the same length that holds the first passage and a neutral filler in the second's place.
The reader disagrees: with both passages it still answers Cologne, but its log-odds of the correct answer are 1.3 lower, which is also its average drop over the 185 questions of our test (Table~\ref{tab:readers}).
In log-odds the pair is worth less than its better passage alone: its value lies between the values that the two passages give alone, as averaging predicts, whereas adding predicts a value above the higher one.

We turn this example into a test (\S\ref{sec:method}).
For each question that a reader cannot answer by itself, we pick two relevant passages that each lead it to the correct answer when read alone; we call such passages \emph{supporting}, and the one that gives the higher log-odds alone the stronger.
We then compare two contexts of the same length: the stronger passage with the weaker one, and the stronger passage with a filler.
Adding and averaging predict opposite signs for this change, which is how studies of human judgement told the two rules apart \citep{anderson1965averaging}: adding predicts a rise, and averaging, when the reader's closed-book belief weighs little, a drop that grows as the added passage weakens.
To rule out that any second passage costs the reader something, we subtract the change that a second passage makes in a control pair of relevant passages that do not lead the reader to the answer.
We then compare five rules of combination by how well each predicts the pairs.
The test reads the log-odds of the gold answer from the reader's token probabilities, so we run it on ten open-weight readers (1.5B to 72B parameters, four families), with English factoid questions from NQ and TriviaQA.
Because its passages are chosen so that the rules disagree, it shows how readers combine such pairs, not how often a list holds one (Appendix~\ref{app:posthoc} counts them); \S\ref{sec:lists} takes the test to longer lists.

In all ten readers, the weaker passage lowers the log-odds of the correct answer when it takes the filler's place beside the stronger one, even after the control pair's change is subtracted, and the more so the weaker it is (\S\ref{sec:averaging}).
Of the five rules, averaging, with a weight for each kind of passage, predicts the pairs best in every reader.
Adding predicts them about as well once it is allowed to count only a share of each passage's effect, with one share per kind of passage.
But the shares it fits to the two passages sum to about one, as the weights of an average do.
In their outputs, then, these readers combine two passages as a weighted average that leans on the stronger one, not as a sum; the claim concerns the rule of combination, not how the models compute it.

Whether an added passage lowers the odds depends on what it joins.
Beside the stronger passage, the weaker one lowers them when it takes the place of text that carries almost no weight, such as the filler, placeholder text or an off-topic passage; for an averaging reader, this is much the same as appending it.
In the place of the question's top-ranked irrelevant passage, it raises them (\S\ref{sec:averaging}).
In lists of ten that also hold eight irrelevant passages, the same weaker passage raises the odds in every reader (\S\ref{sec:lists}).
What a passage contributes thus depends on the rest of the list.

For retrieval evaluation, averaging matters less at a fixed $k$ than when choosing $k$ (\S\ref{sec:evaluation}).
At a fixed $k$, a metric we built to score lists as an averaging reader would ranked our eight retrieval systems no better than hit rate or precision, which use relevance labels alone.
When $k$ grows, passages are appended and an average can fall, so a metric meant to track accuracy must be able to fall too, which hit rate cannot.
Accuracy fell beyond 20 passages for one of the five readers we gave up to 100: there our metric stopped before the fall, as a fixed $k$ of 20 did, while for three readers whose accuracy kept rising it stopped too early.

To our knowledge, no earlier test on retrieved passages sets a weaker supporting passage beside a stronger one against a control, or compares rival rules of combination on such data.

\phantomsection
\section{Adding or averaging}\phantomsection\label{sec:background}

We ask how a reader combines the evidence in several passages, and first define what we measure.

\paragraph{The measured quantity.}
For a question and a context, we measure how strongly the reader favours the correct answer.
Let $P$ be the probability that the reader, given the prompt, generates the dataset's gold answer in any of its aliases and then stops (Appendix~\ref{app:readers}).
We use its log-odds, $L=\log\frac{P}{1-P}$, in natural-log units (logits).
We write $L_0$ for the closed-book value, with no passage (in the pair test, with fillers in place of both passages), and $L_i$ for the value with passage $i$ alone.

\paragraph{Two rules.}
A reader could combine the evidence of two passages in two ways, and the two disagree on a simple case.
Take two passages that each raise the log-odds when read alone.
If the reader \emph{adds} its evidence, each passage keeps, next to the others, the shift it makes alone: $L=L_0+\sum_i(L_i-L_0)$.
A second passage that raises the log-odds on its own then raises them next to the first too, since its shift adds on; this is also how recall and nDCG score a list.
If the reader \emph{averages}, the log-odds are a weighted mean \citep{anderson1965averaging,anderson1981foundations}:
\begin{equation}
L=\frac{w_0L_0+\sum_{i=1}^{k}w_i\ell_i}{w_0+\sum_{i=1}^{k}w_i}.
\label{eq:averaging}
\end{equation}
Here $\ell_i$ is the value that passage $i$ pulls the log-odds toward and $w_i$ is its weight, and the closed-book log-odds enter as one more term, with weight $w_0$.\footnote{The value $\ell_i$ is not the observed $L_i$: read alone, passage $i$ gives $L_i=(w_0L_0+w_i\ell_i)/(w_0+w_i)$, which equals $\ell_i$ only when the closed-book term has no weight.}
In short, an averaging reader settles between its passages instead of stacking them, as long as its closed-book belief weighs little next to them, as it does when we fit the rule to each reader (Appendix~\ref{app:per-reader}).
With equal weights and no closed-book term, for instance, two passages with values 10 and 4 give 7, less than the stronger passage gives alone; adding gives 14.
A passage keeps its value in every list; what the list changes is the mean it joins.

\paragraph{The running example.}
Figure~\ref{fig:overview} puts numbers on the disagreement.
With only fillers in the context, the reader's log-odds for Cologne are $-$8.3, and it answers Berlin.
With the stronger passage and a filler they rise to 12.5, and with the weaker passage and a filler to 8.8.
If the reader added its evidence, the two passages together would give more than 12.5.
If it averaged them, they would give something between 8.8 and 12.5.
The reader gives 11.2, between the two.

\phantomsection
\section{The pair test}\phantomsection\label{sec:method}

The test asks one question of each reader: if a passage already leads it to the correct answer, does a second passage that also leads there help or hurt?
For every question it builds the two lists of Figure~\ref{fig:overview}a.
List A holds the first passage and a filler; list B holds both passages, the second in the filler's place.
The two lists are equally long and differ in nothing else, so the change in log-odds from list A to list B is what the second passage does.

\paragraph{Readers and questions.}
We test ten open-weight instruction-tuned readers of 1.5B--72B parameters from four families, Qwen, Llama, Mistral and Phi (Table~\ref{tab:readers}).
Questions come from NQ \citep{kwiatkowski2019natural} and TriviaQA \citep{joshi2017triviaqa}, each with the 200 Wikipedia passages that BGE-base \citep{xiao2024cpack} ranks highest (Appendix~\ref{app:readers}).
Questions used in pilot runs were set aside, and the rest were split at random into a set for this test and a held-out set for \S\ref{sec:depth-composition} and \S\ref{sec:evaluation}.
We want questions on which the passages do the work, so for each reader we keep the questions that it cannot answer by itself: with no passage its answer is wrong, and its sampled answers are rarely right (criterion in Appendix~\ref{app:readers}).

\paragraph{Two passages that lead to the answer.}
For each question we need two passages that each point the reader to the correct answer, so that under adding the second could only help.
As is common, we call a passage \emph{relevant} when it contains the gold answer and \emph{irrelevant} when it does not \citep{cuconasu2024the,amiraz-etal-2025-distracting}.
Not every relevant passage helps a given reader, so we show the reader each relevant passage alone, under two wordings of the prompt, and call a passage \emph{supporting} when the reader then gives the correct answer.
The \emph{stronger passage} is the supporting passage with the highest log-odds.
The \emph{weaker passage} is another supporting passage, from a different article, whose log-odds are at least 1.5 lower and still at least 1.5 above the closed-book value (Appendix~\ref{app:readers} gives the exact rules).
The passages are chosen in one run, and every context of the test is measured again in a second, separate run, so that noise that favoured the stronger passage at selection stays out of the test (Appendix~\ref{app:readers}).
In the running example, the stronger passage says that ``the word `Cologne' quickly became a household name'', and the weaker one that eau de Cologne ``is a perfume originating from Cologne, Germany''.

\paragraph{A filler keeps the length fixed.}
A context with two passages is longer than a context with one, and length alone changes readers' answers \citep{cuconasu2024the,du2025context}.
List A therefore does not leave the second slot empty.
It holds a \emph{filler}, the string \texttt{no document no document \ldots}, cut to the weaker passage's length in tokens.
Whatever the reader does differently with list B is then due to what the weaker passage says, not to how long it is.

\paragraph{The measured change.}
We measure what the weaker passage does in the filler's place.
Writing $S$ for the stronger passage, $M$ for the weaker one and $\square$ for the filler, the change is
\begin{equation}
\Delta=L(S,M)-L(S,\square),
\label{eq:drop}
\end{equation}
averaged over the two orders of each list and over the reader's questions.
A positive $\Delta$ means that the weaker passage helped, and a negative one that it hurt; we call a negative $\Delta$ a \emph{drop}.
In the running example the log-odds fall from 12.5 with list A to 11.2 with list B, a drop of 1.3.

\paragraph{A control for the cost of any second passage.}
A drop alone would not show that the reader averages: perhaps any second passage costs the reader something, whatever the passage says.
To measure such a cost, we run the same comparison on a \emph{control pair}: two relevant passages from two further articles, each of which leaves the reader with a wrong answer when read alone.
The control's added passage bears the answer, as the weaker passage does, but carries little evidence for it.
A control built on the stronger passage would not do: beside it, any passage of lower value pulls an average down, which is the effect under test.
In the running example they are a list of Afrikaans place names with the line ``K\"oln: Keulen'' and a passage on perfumes that mentions ``Eau de Cologne Imp\'eriale''.
If a second passage carried a cost of its own, the second control passage would lower the log-odds in the filler's place.
In the example it raises them, by 0.7.
The statistic we test is $\Delta$ minus the control pair's change, a difference-in-differences (DiD; symbols in Appendix~\ref{app:readers}).
A cost that any second passage brings cancels in it, and so does any effect of position, since both orders are averaged.

\begin{table*}[t]
\centering
\scriptsize
\setlength{\tabcolsep}{2.2pt}
\begin{tabular}{@{}lrllllll@{}}
\toprule
 & & \multicolumn{3}{c}{Passage effects} & \multicolumn{2}{c}{Net of the control pair} & Rule comparison \\
\cmidrule(lr){3-5}\cmidrule(lr){6-7}\cmidrule(l){8-8}
Reader & $n$ & \begin{tabular}[b]{@{}l@{}}Alone,\\against fillers\end{tabular} & \begin{tabular}[b]{@{}l@{}}Beside $S$, against\\a filler ($\Delta$) [95\% CI]\end{tabular} & \begin{tabular}[b]{@{}l@{}}In a list of\\ten [95\% CI]\end{tabular} & \begin{tabular}[b]{@{}l@{}}DiD\\{}[95\% CI]\end{tabular} & \begin{tabular}[b]{@{}l@{}}Strength\\contrast [95\% CI]\end{tabular} & \begin{tabular}[b]{@{}l@{}}Averaging $-$\\runner-up [95\% CI]\end{tabular} \\
\midrule
Qwen2.5-1.5B & 664 & $+$5.84 & $-$1.09 [$-$1.20, $-$0.98] & $+$0.98 [0.78, 1.16] & $-$1.77 [$-$2.01, $-$1.54] & $-$0.89 [$-$1.06, $-$0.72] & $-$0.23 [$-$0.27, $-$0.19]\,$^{m}$ \\
Qwen2.5-3B & 588 & $+$9.15 & $-$1.03 [$-$1.23, $-$0.82] & $+$1.69 [1.37, 2.02] & $-$2.86 [$-$3.31, $-$2.43] & $-$1.03 [$-$1.31, $-$0.76] & $-$0.29 [$-$0.37, $-$0.21]\,$^{a}$ \\
Qwen2.5-7B & 422 & $+$9.25 & $-$1.76 [$-$2.08, $-$1.46] & $+$1.46 [1.04, 1.86] & $-$2.78 [$-$3.36, $-$2.22] & $-$1.41 [$-$1.80, $-$1.03] & $-$0.21 [$-$0.28, $-$0.13]\,$^{m}$ \\
Qwen2.5-14B & 248 & $+$8.07 & $-$1.61 [$-$2.11, $-$1.13] & $+$1.04 [0.47, 1.57] & $-$2.39 [$-$3.21, $-$1.60] & $-$1.44 [$-$2.02, $-$0.92] & $-$0.35 [$-$0.49, $-$0.22]\,$^{m}$ \\
Qwen2.5-32B & 227 & $+$6.79 & $-$1.53 [$-$1.96, $-$1.12] & $+$0.72 [0.31, 1.12] & $-$2.46 [$-$3.16, $-$1.74] & $-$1.51 [$-$2.08, $-$0.98] & $-$0.34 [$-$0.47, $-$0.20]\,$^{m}$ \\
Qwen2.5-72B & 185 & $+$8.20 & $-$1.30 [$-$1.70, $-$0.91] & $+$0.64 [0.15, 1.17] & $-$1.97 [$-$2.82, $-$1.15] & $-$1.40 [$-$1.89, $-$0.89] & $-$0.40 [$-$0.58, $-$0.24]\,$^{m}$ \\
Llama-3.1-8B & 183 & $+$3.41 & $-$1.31 [$-$1.54, $-$1.08] & $+$0.53 [0.26, 0.81] & $-$1.50 [$-$1.95, $-$1.06] & $-$0.61 [$-$0.98, $-$0.26] & $-$0.14 [$-$0.20, $-$0.07]\,$^{l}$ \\
Mistral-7B & 225 & $+$6.48 & $-$1.24 [$-$1.57, $-$0.90] & $+$1.65 [1.20, 2.12] & $-$1.99 [$-$2.55, $-$1.39] & $-$1.03 [$-$1.46, $-$0.61] & $-$0.29 [$-$0.39, $-$0.20]\,$^{a}$ \\
Mistral-Small-24B & 150 & $+$3.26 & $-$0.91 [$-$1.16, $-$0.69] & $+$0.19 [0.04, 0.36] & $-$1.35 [$-$1.84, $-$0.90] & $-$1.03 [$-$1.51, $-$0.58] & $-$0.14 [$-$0.19, $-$0.08]\,$^{l}$ \\
phi-4 & 160 & $+$2.51 & $-$0.72 [$-$1.01, $-$0.45] & $+$0.34 [0.07, 0.63] & $-$1.32 [$-$1.76, $-$0.91] & $-$1.18 [$-$1.56, $-$0.82] & $-$0.21 [$-$0.30, $-$0.12]\,$^{a}$ \\
\midrule
Combined & & & & & $-$2.01 [$-$2.37, $-$1.65] & $-$1.10 [$-$1.27, $-$0.93] & \\
\bottomrule
\end{tabular}
\caption{In every reader the weaker passage raises the log-odds alone, lowers them beside the stronger passage $S$ and raises them in a list of ten. All columns but the last are changes in the gold answer's log-odds, in logits; brackets are 95\% bootstrap intervals; $n$ is the number of questions. Alone: the weaker passage against fillers. Beside $S$: $\Delta$ of Eq.~\ref{eq:drop}, the weaker passage in a filler's place. In a list of ten: the same beside $S$ and eight irrelevant passages. DiD: $\Delta$ minus the control pair's change. Strength contrast: where a question has two candidates for the weaker passage, DiD with the one lower alone minus DiD with the other. Rule comparison: averaging's cross-validated root-mean-square error minus that of the next-best rule ($^m$max, $^a$adding, $^l$Luce; Appendix~\ref{app:per-reader}). Combined: the random-effects estimate over the ten readers. Adding in full predicts a positive $\Delta$ and DiD; averaging, with the closed-book term as light as fitted, negative ones; max a $\Delta$ of zero and a DiD of zero or below. $\Delta$ thus rules out adding in full, and DiD adding plus a cost that any second passage brings; the strength contrast rules out max, and the list of ten max and interference of fixed size.}
\label{tab:readers}
\end{table*}

\paragraph{Three further rules.}
Adding and averaging are not the only rules a reader could follow.
A reader that follows only its best passage (\emph{max}) could also produce a negative DiD, since the weaker passage would change nothing while the control pair's second passage raises the odds (\S\ref{sec:averaging}); so could one that discounts earlier evidence as each new piece arrives, as in the law that \citet{kawada2026evidence} fitted to LLMs shown candidate answers (Appendix~\ref{app:readers}).
We separate them from averaging in two ways.
First, on questions that have two candidates for the weaker passage, we ask whether the drop grows as the added passage gets weaker, as averaging predicts and max does not.
Second, we fit five rules to each reader (adding, averaging, max, Kawada and Kellis's law, and Luce's rule, which averages probabilities instead of log-odds; \citealp{stone1961opinion,luce1959individual}) and score each by how well it predicts the two-passage contexts from the single-passage ones on questions left out of its fit (Appendix~\ref{app:per-reader}).

\paragraph{Statistics.}
Intervals are 95\% bootstrap intervals over a reader's questions, and estimates combined across readers come from a random-effects meta-analysis \citep{dersimonian1986meta}.
A reader passes the test when the upper bound of its DiD interval lies below zero; the ten readers' $p$-values are corrected by Holm's method \citep{holm1979simple}.

\phantomsection
\section{The ten readers combine two passages as a weighted average}\phantomsection\label{sec:averaging}

This section answers the question of \S\ref{sec:method} for the ten readers, then asks whether the answer could come from a rule other than averaging.

\begin{table*}[t]
\centering
\scriptsize
\setlength{\tabcolsep}{2.5pt}
\begin{tabular}{@{}lrrlrrlrr@{}}
\toprule
 & \multicolumn{3}{c}{Cross-validated RMSE, logits} & \multicolumn{3}{c}{Shares, adding per kind of passage} & \multicolumn{2}{c}{Off-topic text (exploratory)} \\
\cmidrule(lr){2-4}\cmidrule(lr){5-7}\cmidrule(l){8-9}
Reader & \begin{tabular}[b]{@{}r@{}}Averaging,\\weights tied (3)\end{tabular} & \begin{tabular}[b]{@{}r@{}}Adding, one share\\per kind (7)\end{tabular} & \begin{tabular}[b]{@{}l@{}}Averaging (8) $-$\\adding [95\% CI]\end{tabular} & Stronger & Weaker & \begin{tabular}[b]{@{}l@{}}Sum\\{}[95\% CI]\end{tabular} & Observed & \begin{tabular}[b]{@{}r@{}}Fixed shares\\predict\end{tabular} \\
\midrule
Qwen2.5-1.5B & 3.04 & 2.71 & $-$0.050 [$-$0.069, $-$0.032] & 0.79 & 0.18 & 0.978 [0.955, 1.000] & $-$0.22 & $-$1.63 \\
Qwen2.5-3B & 5.25 & 4.90 & $+$0.013 [$-$0.004, 0.030] & 0.74 & 0.22 & 0.961 [0.931, 0.988] & $-$0.42 & $-$4.37 \\
Qwen2.5-7B & 5.91 & 5.38 & $+$0.028 [0.004, 0.053] & 0.79 & 0.18 & 0.967 [0.934, 0.999] & $-$0.13 & $-$3.38 \\
Qwen2.5-14B & 5.91 & 5.46 & $-$0.017 [$-$0.048, 0.012] & 0.75 & 0.23 & 0.982 [0.945, 1.016] & $-$0.25 & $-$3.84 \\
Qwen2.5-32B & 5.41 & 4.99 & $-$0.025 [$-$0.071, 0.021] & 0.71 & 0.27 & 0.981 [0.946, 1.017] & $-$0.39 & $-$4.09 \\
Qwen2.5-72B & 5.27 & 4.76 & $-$0.006 [$-$0.057, 0.044] & 0.74 & 0.26 & 0.994 [0.959, 1.029] & $+$0.04 & $-$4.11 \\
Llama-3.1-8B & 2.58 & 2.27 & $+$0.006 [$-$0.020, 0.031] & 0.69 & 0.22 & 0.913 [0.873, 0.949] & $-$0.16 & $-$1.92 \\
Mistral-7B & 4.09 & 3.80 & $-$0.023 [$-$0.065, 0.021] & 0.71 & 0.25 & 0.955 [0.921, 0.990] & $-$0.41 & $-$3.56 \\
Mistral-Small-24B & 2.37 & 1.86 & $-$0.005 [$-$0.036, 0.026] & 0.73 & 0.22 & 0.951 [0.908, 0.994] & $-$0.09 & $-$1.74 \\
phi-4 & 2.47 & 2.31 & $-$0.008 [$-$0.035, 0.020] & 0.76 & 0.24 & 0.996 [0.946, 1.049] & $+$0.18 & $-$1.29 \\
\bottomrule
\end{tabular}
\caption{Given a share for each kind of passage, adding fits a weighted average. RMSE: two variants added after the results, fitted and scored as in the rule comparison (Table~\ref{tab:app-rules}; constants in parentheses). The difference compares averaging with adding given one share per kind of passage (negative: averaging predicts better; paired bootstrap interval). Shares: the fraction of its effect alone that each passage keeps in the pair, and their sum with a 95\% bootstrap interval; adding in full sums to 2. Off-topic text (exploratory): the change when a passage from another question's retrieved list takes the filler's place beside $S$, observed and as fixed shares predict it; their difference lies above zero in every reader (Appendix~\ref{app:posthoc}).}
\label{tab:shares}
\end{table*}

\paragraph{The weaker passage lowers the odds.}
In every reader, the weaker passage raises the log-odds of the correct answer when it is read alone and lowers them when it is read next to the stronger passage.
Read alone, in place of a filler, the weaker passage raises the log-odds by at least 2.5 logits (Table~\ref{tab:readers} gives each reader's values).
Next to the stronger passage, the same passage lowers them by 0.7 to 1.8 logits, and every reader's interval excludes zero.
A passage that helps by itself thus hurts when the list already holds a better one, which adding in full cannot produce and averaging predicts.

\paragraph{The drop is not the cost of a second passage.}
In the control pair, the second passage raises the log-odds on average in every reader.
The drop is therefore not what any second passage would cost.
Subtracting the control pair's change, which is the statistic of our test, makes the drop larger: DiD is $-$2.01 logits combined across readers (95\% CI $-$2.37 to $-$1.65), and all ten readers pass the test (Figure~\ref{fig:did} in Appendix~\ref{app:per-reader}).
DiD shows no detectable trend with reader size from 1.5B to 72B parameters (Appendix~\ref{app:per-reader}).
DiD also stays below zero in the checks of Appendix~\ref{app:robustness}.
Nor does the drop come from the filler: against placeholder text or an off-topic passage of the same length, the weaker passage still lowers the log-odds in every reader, and the filler, free to take any weight in the averaging rule, takes almost none (checks added after the results, Appendix~\ref{app:posthoc}).

\paragraph{The drop grows as the passage weakens.}
Averaging makes a second prediction that we can test: the weaker the added passage, the further it pulls the mean down.
Some questions have two candidates for the weaker passage, one giving lower log-odds alone than the other.
Next to the stronger passage, the weaker of the two candidates pulls the log-odds down by 1.10 logits more, combined across readers, and the difference excludes zero in every reader (Table~\ref{tab:readers}, ``Strength contrast'').
In the filler's place, the highest-ranked irrelevant passage lowers them more than the weaker passage does, in every reader (Appendix~\ref{app:per-reader}).
Max predicts none of this, since under max a passage weaker than the stronger one changes nothing beside it, however weak it is.

\paragraph{Averaging predicts the pairs best.}
Of the five rules, averaging has the lowest error in all ten readers, with a lead over the runner-up that excludes zero in each (Table~\ref{tab:readers}, ``Rule comparison''), and Kawada and Kellis's law has the highest.
Averaging also has the most fitted constants, among them a weight for each kind of passage in the test, so in a check added after the results we gave adding a share for each kind of passage too (Table~\ref{tab:shares}).
These weights carry its lead: when they are tied to one value, averaging predicts worse than max in eight readers.
Given its shares, adding predicts the pairs about as well as averaging does, but the shares of the stronger and the weaker passage sum to 0.91--1.00, with every 95\% interval between 0.87 and 1.05 and far from 2, the sum under adding in full.
The fitted rule is thus itself a weighted average, in which the stronger passage keeps 0.7 to 0.8 of its effect and the weaker 0.2 to 0.3.
Question by question, averaging gets each reader's mean change to within 0.32 logits and captures part of the variation between questions (correlation 0.24 to 0.55); a gradient-boosted regressor given the same inputs predicts no better (Appendix~\ref{app:posthoc}).

\paragraph{The shares depend on the partner.}
The pairs leave open whether a passage's share depends on the passage beside it, as in an average, where a share is a passage's weight over the total weight in the context, or stays fixed.
An exploratory test suggests that it depends on the partner (Table~\ref{tab:shares}): with fixed shares, off-topic text in the filler's place would cost the stronger passage 1.3 to 4.4 logits, but it costs at most 0.42 in every reader, as an average predicts if off-topic text, like the filler, weighs almost nothing.
The pairs thus identify a weighted average that leans on the stronger passage, not the exact form of Eq.~\eqref{eq:averaging}.
The rule comparison agrees with the test: in their outputs, these readers combine two passages as a weighted average, not as a sum.

\begin{figure*}[t]
\centering
\begin{minipage}[b]{0.32\textwidth}\centering
\includegraphics[width=\linewidth]{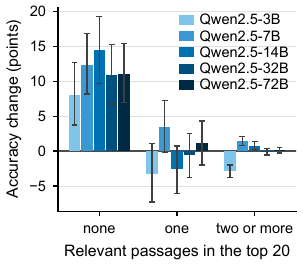}\\[-2pt]
{\small (a)}
\end{minipage}\hfill
\begin{minipage}[b]{0.32\textwidth}\centering
\includegraphics[width=\linewidth]{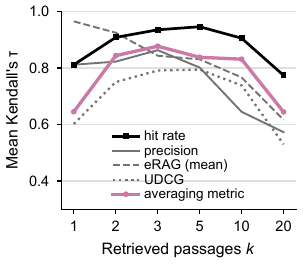}\\[-2pt]
{\small (b)}
\end{minipage}\hfill
\begin{minipage}[b]{0.33\textwidth}\centering
\includegraphics[width=\linewidth]{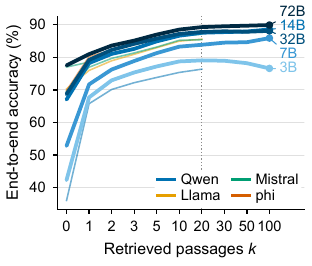}\\[-2pt]
{\small (c)}
\end{minipage}
\caption{More passages help lists that lack the answer more than lists that hold it (a); at a fixed $k$, hit rate has the highest mean $\tau$ of the five metrics from $k=3$ on (b); accuracy rises with $k$ up to 20 and falls beyond it for Qwen2.5-3B (c).
(a) The change in accuracy from the top 20 to the top 100 passages, by how many of a list's top 20 passages are relevant, for five readers, with 95\% intervals.
(b) How well each of the five metrics of \S\ref{sec:evaluation} ranks the eight retrieval systems at each $k$: Kendall's $\tau$ against end-to-end accuracy, mean over the ten readers; UDCG's utilities were derived again after the results, under its released prompt (Appendix~\ref{app:evaluation}).
(c) Accuracy, averaged over the eight systems. Thin lines: the ten readers up to $k=20$. Thick lines: the five Qwen readers taken to $k=100$. The horizontal axis is not to scale.
(a) and the thick lines of (c) use answers of up to 64 new tokens (\S\ref{sec:depth-composition}).}
\label{fig:evaluation}
\end{figure*}

\paragraph{The drop seldom changes the answer.}
Next to a filler, the stronger passage already leads the reader to the right answer on 93\% to 99\% of these questions, so a drop of a logit or two leaves most answers as they were (Appendix~\ref{app:reach} gives accuracy per reader).
What the pair test establishes is how a reader combines two passages, not a loss of accuracy.

\phantomsection
\section{Beyond pairs: what a passage adds depends on the list}\phantomsection\label{sec:lists}

The drop was measured in pairs; this section asks what passages do in longer lists.

\phantomsection
\subsection{Lists of ten}\phantomsection\label{sec:lists-ten}

We put the weaker passage, again in place of a filler, into lists of ten that already hold the stronger passage and eight irrelevant ones, in a random order with the weaker passage second or last (Appendix~\ref{app:readers}).
There, unlike in the pair, it raises the log-odds in every reader, with every interval above zero (Table~\ref{tab:readers}, ``List of ten'').

Averaging offers an exploratory reading of this measured reversal.
Take the toy values of \S\ref{sec:background}, with equal weights and no closed-book term: 10 for the stronger passage, 4 for the weaker one, and 0 for an irrelevant passage.
Next to the stronger passage alone, the weaker one pulls the mean from 10 down to 7.
In the list of ten, eight irrelevant passages have already pulled the mean down to about 1, and the weaker passage pulls it up, to 1.4.
Whatever the full account of longer lists (Appendix~\ref{app:reach}), what a passage contributes depends on the rest of the list.

\phantomsection
\subsection{From 20 to 100 retrieved passages}\phantomsection\label{sec:depth-composition}

If readers average, whether more passages help should depend on what the list already holds.
To test this on real lists, we take eight retrieval systems, from BM25 to a cross-encoder reranker, that re-rank the same 200 candidate passages for each held-out question.
Five Qwen readers (3B, 7B, 14B, 32B and 72B) answer from each system's top 20 and top 100 passages, and an answer is correct when it contains a gold alias or an LLM judge accepts it (Appendix~\ref{app:evaluation}).
Each answer is allowed up to 64 new tokens.
After the results we regenerated the answers at this limit, since the first limit of 24 had cut many short at 100 passages, and added Qwen2.5-32B and 72B (Appendix~\ref{app:eval-depth} gives both).
We group the lists by how many of their top 20 passages are relevant and compare accuracy at 20 and at 100 passages (Figure~\ref{fig:evaluation}a).

Lists with no relevant passage among their top 20 gain 8 to 14 points in all five readers, more than lists with two or more relevant passages do.
On lists with two or more, Qwen2.5-3B loses 2.9 points, Qwen2.5-7B and 14B gain 1.5 and 0.8, and Qwen2.5-32B and 72B show no change.
Averaging predicts the difference between the two kinds of list, but so does adding, since a list that already holds the answer has less accuracy left to gain (Appendix~\ref{app:eval-depth}).
With equal weights, averaging also predicts that lists already holding two or more relevant passages lose accuracy, since the passages beyond their top 20 hold the answer less often than the top 20 do; only Qwen2.5-3B loses.
The difference, first seen on 600 pair-test questions, held on the held-out ones (Appendix~\ref{app:eval-depth}).

\phantomsection
\section{What averaging means for retrieval evaluation}\phantomsection\label{sec:evaluation}

Retrieval is tuned through two decisions, which system to use at a given number of passages $k$ and which $k$ to use, and averaging bears on them differently.
At a fixed $k$, a better list replaces an irrelevant passage with a relevant one.
An average rises when the passage replaced carries weight, as the top-ranked irrelevant passage does (Table~\ref{tab:app-second}), so averaging and counting relevant passages order such lists alike, and relevance labels alone were enough here (\S\ref{sec:fixed-depth}).
When $k$ grows, passages are appended and an average can fall, so any metric meant to track accuracy must be able to fall as well (\S\ref{sec:depth-falls}).

\paragraph{Setup.}
We use the eight retrieval systems and the held-out questions of \S\ref{sec:depth-composition}, now with all ten readers answering at six values of $k$ from 1 to 20.
We then ask how well a metric computed from the lists alone reproduces each decision.
For ranking the systems at a fixed $k$, the score is Kendall's $\tau$ between the metric's ordering of the eight systems and their ordering by accuracy.
For choosing $k$, a metric picks for each system the $k$ at which it scores the system highest; we say that the metric \emph{stops} there, and the score is the accuracy that the system loses by stopping there instead of at its best $k$.

We compare five metrics.
Hit rate@$k$ and precision@$k$ use relevance labels alone: they ask whether any of the $k$ passages is relevant and what share of them are relevant.
eRAG, used here in its mean form \citep{salemi2024evaluating}, and UDCG \citep{trappolini-etal-2026-redefining} were designed for LLM readers and label each passage by what the reader does with it alone (Appendix~\ref{app:evaluation}).
The fifth is an \emph{averaging metric}, which we build to measure what the finding is worth for evaluation.
It scores a list with Eq.~\eqref{eq:averaging}, taking each passage's value and weight from one of three labels that an LLM judge assigns: the passage supports the answer, does not answer the question, or gives a different answer.
Its constants are fitted to each reader on the pair test and on the retrieved lists of 600 of the \S\ref{sec:method} questions, which we call the \emph{training set} (Appendix~\ref{app:evaluation}).
Each reader's held-out lists are scored with these constants unchanged (Appendices~\ref{app:evaluation} and~\ref{app:eval-depth}).
Recall@$k$ and nDCG@$k$, which add up relevance, are reported in Appendix~\ref{app:eval-per-reader} without a test.

\phantomsection
\subsection{Ranking retrieval systems at a fixed $k$}\phantomsection\label{sec:fixed-depth}

If readers average, should a retrieval metric average too?
Take two lists of five passages, one with three relevant passages and one with two.
Counting ranks the first above the second, and so does averaging: if every relevant passage has the same value and weight, the list with more relevant passages has the higher mean.
In general, with equal weights, averaging orders the lists of a question at a fixed $k$ by their share of relevant passages, that is, as precision does (the lemma of Appendix~\ref{app:evaluation}).

In the data (Figure~\ref{fig:evaluation}b), hit rate has the highest mean $\tau$ of the five metrics from $k=3$ on.
The lemma covers precision only; that hit rate ranks the systems best is an observation, not derived from averaging.
In the comparisons we test, at $k=5$ and $k=20$, the averaging metric does not rank the systems significantly better than hit rate or precision in any reader (Appendix~\ref{app:eval-per-reader}).
We conclude that relevance labels alone, whether a metric asks for any relevant passage (hit rate) or counts them (precision), are enough to rank systems at a fixed $k$.

Our re-run of UDCG's evaluation on its released data, with our own answers and grader, points the same way: nDCG@5 on the release's relevance labels follows the readers' accuracy more closely than UDCG does for all nine pairs of reader and dataset (Appendix~\ref{app:eval-udcg}).

\phantomsection
\subsection{Choosing $k$}\phantomsection\label{sec:depth-falls}\label{sec:depth-natural}

Choosing $k$ is different, because accuracy can fall as $k$ grows.
Up to 20 passages it rarely does: accuracy rises with $k$ for almost every reader and system (Figure~\ref{fig:evaluation}c), so hit rate, which can only grow with $k$ and therefore stops at the longest list, chooses best (Appendix~\ref{app:eval-per-reader}).

To find a reader whose accuracy falls with $k$, we gave five readers up to 100 passages and tested on the training set whether each loses accuracy as $k$ grows.
The test found a fall in one, Qwen2.5-3B, the smallest: on the held-out questions it loses 2.47 points of accuracy from $k=20$ to $k=100$ (Figure~\ref{fig:evaluation}c).
For this reader, hit rate still stops every system at its longest list.
The averaging metric stops earlier, within one step of the best $k$ on the grid of Figure~\ref{fig:evaluation}c for seven of the eight systems, although its constants were fitted on lists of at most 20 passages; its choices gain 2.41 points of accuracy over hit rate.
A fixed $k$ of 20 and UDCG$\theta$, a variant of UDCG whose per-rank weights we refitted to lists of 100 passages, also stop before the fall.
Elsewhere the averaging metric stopped too early: for Qwen2.5-7B, 14B and 72B, whose accuracy keeps rising to 100 passages (Appendix~\ref{app:eval-depth}), and on UDCG's released data with every set of labels available there, including on PopQA, where accuracy turns down (Appendix~\ref{app:eval-udcg}).
For Qwen2.5-32B, whose accuracy shows no change, it stayed within half a point of hit rate.

\phantomsection
\section{Related Work}\phantomsection\label{sec:related}

\paragraph{Evidence integration in LLMs.}
The first RAG model combined its passages by construction, marginalising over the top $k$ with each passage's answer probability weighted by the retriever's probability of the passage \citep{lewis2020retrieval}; a reader that takes the passages in one prompt leaves the combination to the model.
\citet{kawada2026evidence} study how LLMs combine candidate answers.
They fit a law with a discounted prior, under which a second agreeing message adds less than the first and a correct candidate can hurt a strong model, and they test how evidence composes only on an arithmetic task.
On retrieved passages of graded strength at a fixed length, their law predicts the pairs worst of five rules (\S\ref{sec:averaging}).
\citet{naphade-2026-rational} studies how LLMs aggregate retrieved documents that conflict; none of its conditions adds a weaker document on the side of a stronger one.

\paragraph{Context composition in RAG.}
\citet{cuconasu2024the} show that random passages can raise accuracy, and \citet{amiraz-etal-2025-distracting} that irrelevant passages on the question's topic distract the reader.
Where the relevant passage sits among distracting ones changes accuracy too \citep{liu-etal-2024-lost,hutter2025lost}.
\citet{levy-etal-2025-documents} hold the length of the context fixed and find that more documents cost accuracy; \citet{ross2026how} find that supporting documents help only when they are diverse.
The cost of distracting text stops growing as more of it is added, and one relevant passage anchors the reader against that cost \citep{gao2026the,yeh2026how}.
None of these studies puts a weaker supporting passage next to a stronger one at a fixed length or shows that it helps once irrelevant passages fill the list.
On deeper lists, \citet{hsia2024ragged} split questions by whether the top $k$ holds a gold passage, redrawing the split at each $k$, and find that some readers lose accuracy as $k$ grows even with one present.
Added passages turn some correct answers wrong and some wrong ones right \citep{oh-thorne-2023-detrimental,cao2025evaluating}, and adaptive methods retrieve more widely when the top results lack a useful passage \citep{shim2026beyond}.
\citet{kawada2026evidence} find that the same evidence helps a weak model and harms a strong one, a split by reader.
Our split is by the list: to our knowledge, no earlier study fixes each list's group by its own top 20 and follows the same lists to 100 passages (\S\ref{sec:depth-composition}).

\paragraph{Retrieval evaluation for LLM readers.}
\citet{zhang2025llmspecific} show that which passages help varies by reader.
eRAG labels each document by a fine-tuned T5 reader's output on it alone, and these labels track end-to-end performance across questions better than source-document and answer-containment labels \citep{salemi2024evaluating}.
UDCG averages per-passage utilities derived from the reader's abstention probability; in ranking the contexts of one question, it tracks end-to-end accuracy better than binary relevance labels \citep{trappolini-etal-2026-redefining}.
\citet{song2026less} find, for one Qwen reader, that nDCG on NQ's relevance labels and end-to-end F1 order the re-rankings of one BM25 pool differently.
On retrieval systems' own lists the best $k$ follows recall \citep{zhao2024understanding,leto2024toward}, reader accuracy can level off long before recall does \citep{liu-etal-2024-lost}, and for some readers accuracy peaks and then declines \citep{jin2024longcontext,hsia2024ragged,repantis2026the}; we add a comparison of metrics as selectors of $k$.
In our data, from three passages on, hit rate ranks systems above eRAG and UDCG (\S\ref{sec:fixed-depth}), the reverse of what those studies and \citet{song2026less} report for their settings, which differ from ours in what is ranked: we rank eight systems that re-rank one shared pool, for ten readers.

\phantomsection
\section{Conclusion}\phantomsection\label{sec:conclusion}

In their outputs, the ten readers we tested combine two retrieved passages as a weighted average that leans on the stronger one, not as a sum.
On questions they cannot answer alone, a weaker supporting passage lowers the odds of the correct answer when it takes the place of text of almost no weight beside a stronger one, and the more so the weaker it is; of five rules, averaging with a weight for each kind of passage predicts these pairs best.
What a passage contributes depends on the rest of the list: in lists of ten with irrelevant passages the same passage raises the odds, and more passages help lists that lack the answer more than lists that already hold two or more relevant passages.
For evaluation, relevance labels alone were enough to compare our retrieval systems at a fixed $k$, and while accuracy rose with $k$, hit rate chose $k$ best.
Where accuracy fell, in Qwen2.5-3B, a metric had to be able to fall too: the averaging metric stopped before the fall, as a fixed $k$ of 20 and a refitted UDCG did, but it stopped too early where accuracy kept rising.
Relevance, we conclude, can still be judged passage by passage.
Where these readers depart from recall and nDCG is in how passages combine: in their outputs, two passages are averaged, not added up.

\section*{Limitations}

Each limit below bounds a claim and points to a next study.

\paragraph{Readers.}
We tested ten open instruction-tuned readers of 1.5B--72B parameters.
Only the Qwen family reaches the largest size, since two other planned readers of that size were not run (Appendix~\ref{app:readers}).
Whether other families average in the same way at that size is untested.
The log-odds of the gold answer also need the reader's token probabilities, which closed models do not return; the variant of the test that needs only sampled answers (Appendix~\ref{app:robustness}) is a route to such models.

\paragraph{Task and language.}
All questions are English factoid questions with short answers, from NQ and TriviaQA and, in the replication on UDCG's data, PopQA.
Multi-hop questions, other languages and long-form answers are untested.
A long-form answer has no single gold answer to score, so the pair test needs another response measure before it can be run on such tasks.

\paragraph{What the test measures.}
The pair test reads the combination rule from the readers' outputs; it does not show how a model combines passages inside.
Relevance here means that a passage contains the answer, or an LLM judge's grade, not a human's graded judgement of relevance.

\paragraph{Two passages at fixed length.}
The difference-in-differences and the rule comparison use two passages at a fixed length, so the fitted rule describes pairs (\S\ref{sec:lists-ten} gives its boundary), and fitting a rule to longer lists is a next study.

\paragraph{Retrieval systems.}
The eight retrieval systems re-rank one shared pool of 200 candidates per question.
They differ in order and in which passages reach the top $k$, but not in which passages are available.
Comparing metrics across systems that draw on different pools or corpora is left to future work.

\paragraph{Choosing $k$.}
The result on choosing $k$ where accuracy falls rests on one reader: of five taken to 100 passages, only Qwen2.5-3B passed our test for a fall (\S\ref{sec:depth-falls}).
Extending it needs readers whose accuracy peaks and then declines, which the two largest we tested, Qwen2.5-32B and 72B, do not.

\paragraph{The judge.}
Qwen2.5-14B-Instruct is one of the ten readers and also the judge that checks answers and grades passages.
Its verdicts could favour its own answers and its own reading of the passages.
In scoring answers, it rules only on those that string matching rejects (Appendix~\ref{app:evaluation}), and a judge unrelated to any reader is a check for future work.

\section*{AI use statement}
In this work, we used generative AI tools to help implement the averaging metric and the code that cleans and reformats the data and runs the experiments, to help propose and refine hypotheses, to give feedback on the methodology and experiments, to help write the text of the lemma in Appendix~\ref{app:evaluation} and of the short argument that follows it, and to help interpret results.
The claim and the argument of the lemma are the authors'.
We have not used generative AI tools to generate synthetic data sets, to develop theoretical models or conceptual frameworks, to formulate mathematical claims or provide the ingredients of their proofs, or to design the research methodology or experiments, and qualitative or thematic data analysis is not applicable to this work.
We also used generative AI tools to assist with editing prose, creating figures, searching the literature and running the experiment pipeline.
We have reviewed all AI-assisted work.
The study's design and structure, the decisions recorded in its analysis files, the review and revision of all content and the verification of every result remain with the authors, and every reported number was re-derived from the raw result files.
We take responsibility for the final content of this work, including text, claims or artifacts produced with the aid of generative AI.
The study itself also uses language models: the ten readers whose answers it measures are open-weight language models, and one of them also serves as the judge that grades answers and labels passages.

\bibliography{refs}

\appendix
\newsavebox{\appApromptbox}
\newenvironment{appAprompt}{%
  \par\smallskip\noindent
  \begin{lrbox}{\appApromptbox}%
  \begin{minipage}{\dimexpr\linewidth-2\fboxsep-2\fboxrule\relax}%
  \footnotesize\ttfamily\raggedright
  \setlength{\parindent}{0pt}\setlength{\parskip}{0pt}%
  \everypar{\hangindent=1.5em\hangafter=1}%
}{%
  \end{minipage}\end{lrbox}%
  \fbox{\usebox{\appApromptbox}}\par\smallskip
}

\phantomsection
\section{Prompts and the filler}\phantomsection\label{app:prompts}

Every reader receives a system turn and one user turn in its own chat template, with the generation prompt appended; the two judges receive a user turn only.
Answers are greedy unless stated otherwise and stop after 24 new tokens, and only their first line is scored.
The prompts below are quoted from the code.
Braces mark slots: \texttt{\{q\}} is the question and \texttt{\{p\}} or \texttt{\{d1\}}, \texttt{\{d2\}}, \ldots\ a passage, which fills its slot as its article title, a line break and its text.
Line breaks are as sent, and a line too long for the column continues indented.

\paragraph{The deployment prompt.}
The system turn is
\begin{appAprompt}
Answer the question with a short phrase. Do not explain.
\end{appAprompt}
It asks for a short answer and says nothing about where the answer should come from.
The reader is neither confined to the passages nor offered a way to decline, so it may answer from its own knowledge.
With $k\ge1$ passages the user turn is
\begin{appAprompt}
Document 1: \{d1\}

\mbox{}

Document 2: \{d2\}

\mbox{}

\ldots

\mbox{}

Question: \{q\}

Answer:
\end{appAprompt}
with one \texttt{Document} entry per passage.
Every cell of the pair test has this layout with two entries, and the lists of 5 and 10 passages and the end-to-end lists of \S\S\ref{sec:lists}--\ref{sec:evaluation} use it too.
With no passage, the closed-book user turn is
\begin{appAprompt}
Question: \{q\}

Answer:
\end{appAprompt}

\paragraph{The selection run and the second wording.}
Passages take their roles from runs in which the reader reads each one alone, under two wordings (Appendix~\ref{app:readers}).
Under the first wording, the system turn is the one above and the user turn is
\begin{appAprompt}
Passage: \{p\}

\mbox{}

Question: \{q\}

Answer:
\end{appAprompt}
The second wording changes every part of the prompt.
Its system turn is
\begin{appAprompt}
You are a question answering assistant. Reply with only the answer, as few words as possible.
\end{appAprompt}
and its user turn, with one passage and with none, is
\begin{appAprompt}
Use the document below if it helps.

\mbox{}

Document: \{p\}

\mbox{}

Q: \{q\}

A:
\end{appAprompt}
\begin{appAprompt}
Q: \{q\}

A:
\end{appAprompt}
The closed-book value $L_0$ of a question, with no passage, is the mean of its log-odds under the two wordings; in the pair test, $L_0$ is instead the log-odds with fillers in both slots (Appendix~\ref{app:per-reader}).

\paragraph{The answer-equivalence judge.}
String matching accepts an answer when an alias of the gold answer occurs as a whole-token span of its first line, after both are lower-cased and stripped of punctuation and articles.
Every answer that string matching rejects goes to Qwen2.5-14B-Instruct, decoding greedily, with the dataset's aliases, separated by semicolons, as \texttt{\{refs\}} and the answer's first line as \texttt{\{c\}}:
\begin{appAprompt}
Question: \{q\}

Reference answers: \{refs\}

Candidate answer: \{c\}

Is the candidate a correct answer to the question, meaning the same as one of the reference answers? Reply yes or no.
\end{appAprompt}
A reply that starts with \emph{yes} accepts the answer.

\paragraph{The passage-grading judge.}
The same model grades passages for the judge labels of \S\ref{sec:evaluation}:
\begin{appAprompt}
Question: \{q\}

Reference answers: \{refs\}

Passage: \{p\}

\mbox{}

Which one describes the passage? Reply with one letter.

A: the passage states one of the reference answers as the answer to the question.

B: the passage does not answer the question.

C: the passage gives a different answer to the question.
\end{appAprompt}
The reply's first letter gives the label: A, the passage supports the answer; B, it does not answer; C, it gives a different answer.
Any other reply leaves the passage ungraded.

\paragraph{The filler.}
A filler repeats \texttt{no document}, with a space after each copy, and is cut to a token count under the reader's own tokenizer.
For a count $n$, $n+5$ copies are joined, the final space is dropped, the string is tokenized, and its first $n$ tokens are decoded back to text, so a filler can end inside a word, as in \texttt{no document no document no doc}.
A \emph{cell} is one context of the test, two slots filled with passages or fillers, for one question.
A filler's count follows the partner rule: it takes the token count of the passage that its partner cell holds in the same slot, so the two cells of each bracket in Eq.~\eqref{eq:did} have equal lengths.
In $(S,\square)$ and $(\square,S)$, whose partners are $(S,M)$ and $(M,S)$, the filler has the weaker passage's length.
In $(F,\square)$ and $(\square,F)$ it has $F'$'s length, and in $(M,\square)$ and $(\square,M)$ the stronger passage's.
The cell $(\square,\square)$ holds the stronger passage's length in the first slot and the weaker passage's in the second.
The cells of the second weaker passage, the irrelevant passage and the conflicting passage follow the same rule (Appendix~\ref{app:readers}).
In a list, the filler that stands in for the weaker passage has its length; on the known-question $k$-curve, each filler has the length of the irrelevant passage it replaces.
Besides the two validity checks, $E_3$ and $E_F$ (Appendix~\ref{app:readers}), three quantities compare contexts whose slots can differ in length: $E_2$ of the max-type reading (Appendix~\ref{app:readers}), the order effect $O_F$ (Table~\ref{tab:app-dose}), and the rule comparison, which predicts some pairs from single cells and a two-filler cell of other passages' lengths (Appendix~\ref{app:per-reader}).

\phantomsection
\section{Readers, data and passage selection}\phantomsection\label{app:readers}

\begin{table*}[t]
\centering
\scriptsize
\setlength{\tabcolsep}{3.5pt}
\begin{tabular}{@{}lllllrrrrr@{}}
\toprule
 & & & \multicolumn{2}{c}{GPU, precision} & \multicolumn{4}{c}{Unknown questions} & \\
\cmidrule(lr){4-5}\cmidrule(lr){6-9}
Model & Family & Params (B) & Scoring & Generation & All & $n$ & $n'$ & $n_X$ & Known \\
\midrule
Qwen/Qwen2.5-1.5B-Instruct & Qwen & 1.54 & RTX 6000, fp16 & RTX 6000, fp16 & 1,727 & 664 & 496 & 601 & 398 \\
Qwen/Qwen2.5-3B-Instruct & Qwen & 3.09 & RTX 6000, fp16 & RTX 6000, fp16 & 1,580 & 588 & 482 & 494 & 394 \\
Qwen/Qwen2.5-7B-Instruct & Qwen & 7.61 & A40, bf16 & RTX 6000, fp16 & 1,367 & 422 & 346 & 354 & 391 \\
Qwen/Qwen2.5-14B-Instruct & Qwen & 14.7 & A40, bf16 & RTX 8000, fp16 & 1,093 & 248 & 190 & 171 & 394 \\
Qwen/Qwen2.5-32B-Instruct & Qwen & 32.5 & 2$\times$A40, bf16 & 2$\times$A40, bf16 & 1,035 & 227 & 174 & 161 & 392 \\
Qwen/Qwen2.5-72B-Instruct & Qwen & 72.7 & 4$\times$A40, bf16 & 4$\times$A40, bf16 & 869 & 185 & 141 & 129 & 394 \\
unsloth/Llama-3.1-8B-Instruct & Llama & 8 & RTX 8000, fp16 & RTX 6000, fp16 & 944 & 183 & 89 & 141 & 395 \\
mistralai/Mistral-7B-Instruct-v0.3 & Mistral & 7.25 & RTX 8000, fp16 & RTX 6000, fp16 & 976 & 225 & 159 & 87 & 393 \\
mistralai/Mistral-Small-24B-Instruct-2501 & Mistral & 24 & 2$\times$A40, bf16 & 2$\times$A40, bf16 & 809 & 150 & 69 & 114 & 393 \\
microsoft/phi-4 & Phi & 14 & A40, bf16 & A40, bf16 & 935 & 160 & 106 & 102 & 393 \\
\bottomrule
\end{tabular}
\caption{The ten readers, by their public model identifiers \citep{qwen2024qwen25,grattafiori2024the,jiang2023mistral,mistralai2025mistral,abdin2024phi4}. Parameters as the model card states them; Mistral-7B-Instruct-v0.3's card states none, and its count is taken from the weight files. The Llama reader is a public mirror of Llama-3.1-8B-Instruct. GPU and precision are those of the pair test's cells: scoring is the teacher-forced log-odds of the gold answer, generation the greedy answers. Other runs followed the same rule: bf16 on A40 cards, fp16 on the RTX cards. Unknown questions are counted among the 2,600 diagnostic questions; $n$ of them qualify, $n'$ of these have a second weaker passage and $n_X$ a conflicting passage. Known is the number of known questions with the cells of the $k$-curve.}
\label{tab:app-readers}
\end{table*}

\begin{table}[t]
\centering
\footnotesize
\setlength{\tabcolsep}{3.5pt}
\begin{tabular}{@{}lrrrl@{}}
\toprule
Questions & NQ & TriviaQA & All & Use \\
\midrule
Diagnostic & 1,100 & 1,500 & 2,600 & pair test \\
\quad of which training & 300 & 300 & 600 & constants \\
Held-out test & 487 & 1,700 & 2,187 & evaluation \\
Reserve & 0 & 909 & 909 & unused \\
\midrule
Pilot runs & 1,250 & 1,250 & 2,500 & excluded \\
Development set & 2,837 & 5,359 & 8,196 &  \\
\bottomrule
\end{tabular}
\caption{The question split, drawn at random within each dataset (seed 20260930; the training subset, seed 20260931). The diagnostic questions carry the pair test and the rule comparison. The training questions, a subset of them, also received end-to-end lists, on which the averaging metric's position weights and the fitted comparators' constants were fitted; the averaging metric's class constants were fitted on the pair-test cells. The held-out test questions carry the evaluation of \S\ref{sec:evaluation} and fit nothing. The reserve was to be added for a reader with too few qualifying questions; no reader needed it.}
\label{tab:app-split}
\end{table}

\paragraph{Readers.}
Table~\ref{tab:app-readers} lists the ten readers by their public identifiers.
Generation ran in vLLM and teacher-forced scoring in Hugging Face transformers, with the output layer applied in 32-bit floating point.
Generation passed vLLM each prompt as the chat template's rendered text, which vLLM encodes with the tokenizer's default special tokens; scoring encodes the same text without them.
For Llama-3.1-8B, Mistral-7B and Mistral-Small-24B, whose templates already begin with a BOS token, answers were therefore generated after two BOS tokens and log-odds scored after one.
Generated again after one BOS token, the answers that assign the roles leave DiD below zero on the questions whose roles still hold, and Appendix~\ref{app:reach} gives these readers' accuracy from answers generated after one BOS token (analyses added after the results; Appendix~\ref{app:posthoc}).
Each alias is scored as a complete answer: the probability of its tokens followed by the reader's end-of-turn token.
$P$ is the sum of these probabilities over the question's aliases, clipped to $[10^{-6},1-10^{-6}]$ before its log-odds are taken, so $L$ lies within $\pm13.8$.
The floor binds on at least one cell of the pair test in 5\% (Mistral-Small-24B) to 77\% (Mistral-7B) of a reader's questions, and the ceiling in at most 2.2\%; Appendix~\ref{app:robustness} gives DiD on the questions with no clipped cell.
Two further readers were planned, Hermes-3-Llama-3.1-70B and Llama-3.1-Nemotron-70B-Instruct, and were not run, for lack of storage.
Neither reader enters any count, test or combined estimate.

\paragraph{Questions and passages.}
The questions are SpecUBench's release \citep{zhang2025llmspecific} of the development sets of NQ \citep{kwiatkowski2019natural} and TriviaQA \citep{joshi2017triviaqa}.
Each comes with the dataset's answer aliases and the 200 Wikipedia passages that BGE-base \citep{xiao2024cpack} ranks highest, each with its article title.
Questions used in pilot runs were set aside, and the rest were split at random (Table~\ref{tab:app-split}): \emph{diagnostic} questions, which carry the pair test and the rule comparison, \emph{held-out} questions for \S\ref{sec:evaluation}, and a reserve.
A passage is answer-bearing when an alias occurs as a whole-token span of its title and text, normalised as string matching normalises answers (Appendix~\ref{app:prompts}).

\paragraph{Known and unknown questions.}
Each reader answers every question closed-book under the first wording, once greedily and eight times at temperature 0.7, and string matching against the dataset's aliases scores the answers.
A question is known to the reader when the greedy answer and at least six of the eight samples are correct.
It is unknown when the greedy answer is wrong and at most two samples are correct.
Any other question is uncertain and is used nowhere.
For the known-question cells, up to 400 of a reader's known diagnostic questions were drawn at random with seed 20261001, half from each dataset where possible.

\paragraph{The selection run.}
For each unknown question, the reader reads every answer-bearing passage among the 200 alone, greedily under both wordings, and each is scored for the log-odds of the gold answer under both.
A passage's strength is its mean log-odds over the two wordings.
It leads the reader to the gold answer under a wording when string matching accepts the greedy answer.
The 20 highest-ranked passages that do not bear the answer are also read alone, greedily, under both wordings.
Roles are assigned from these runs alone, by fixed rules.
An article is identified by the passage's title.
\begin{itemize}\setlength{\itemsep}{1pt}\setlength{\parskip}{0pt}
\item \emph{The stronger supporting passage} ($S$) leads to the gold answer under both wordings and is the strongest such passage; ties go to the higher-ranked.
\item \emph{The weaker supporting passage} ($M$) leads to the gold answer under at least one wording.
Its strength is at least 1.5 logits below the stronger passage's and at least 1.5 above $L_0$.
It is pure: no wrong answer that the reader gives with it, under either wording, occurs as a whole-token span of its title and text.
It comes from an article other than the stronger passage's, and the Jaccard similarity of the two passages' normalised word sets is below 0.3.
\item \emph{Non-supporting passages} ($F$, $F'$) are answer-bearing, and with each alone the reader answers wrongly under both wordings.
\item $S$, $M$, $F$ and $F'$ come from four different articles, and a question qualifies when all four exist.
Of the qualifying triples $(M,F,F')$, one is drawn at random, with a seed set by the reader and the question.
\item \emph{A second weaker passage} ($M'$) is, among the other passages that meet every rule for $M$, the one whose strength is farthest from $M$'s, kept only when the two differ by at least 1.0 logit.
\item \emph{The top-ranked irrelevant passage} ($N$) is the highest-ranked passage without the answer from an article other than those of $S$, $M$, $F$ and $F'$; rank alone chooses it.
\item \emph{The conflicting passage} ($X$) is chosen among the 20 highest-ranked passages without the answer, leaving out $N$ and every article already used.
It is the highest-ranked one with which the reader gives the same wrong answer under both wordings, when that answer occurs as a whole-token span of the passage.
Some questions have none.
\item The lists draw their irrelevant passages from the eight highest-ranked passages without the answer from articles other than those of $S$, $M$, $F$ and $F'$.
\end{itemize}
In the running example of \S\ref{sec:method}, the selection run gives the stronger passage a strength of 12.9 and the weaker one 10.4, against a closed-book value of $-$4.2 with no passage ($-$8.3 with fillers in both slots, \S\ref{sec:background}).
The second weaker passage, a list of Spanish place names with the line ``Cologne Colonia'', has strength $-$0.7.
The conflicting passage, from the article on Frankfurt, lists the city's food specialities; with it the reader answers Frankfurt under both wordings.
The example was chosen by rule: among Qwen2.5-72B's 185 qualifying questions, we kept those in which the weaker passage lowers the log-odds in both orders and no cell is clipped, and took the one nearest the reader's mean drop and mean DiD.
For this reader the weaker passage lowers the log-odds in 117 of the 185 questions.

\paragraph{The rules for the weaker passage.}
Purity extends the argument of ``The statistic'' (below) to a reader that adds the evidence for each named answer rather than for the gold answer alone.
For such a reader, a weaker passage that names a wrong answer could lower the odds of the gold answer next to the stronger passage by promoting that answer, although alone it raises them.
Under adding in full on the gold answer's log-odds (\S\ref{sec:background}), purity is not needed.
Questions without a qualifying weaker passage were run, with the same 13 cells, in two strata outside the test: those with a candidate that failed only purity, 1 to 24 per reader, and those with one that failed only the different-article rule, 6 to 27 per reader.
They are too small to read per reader.
Their DiD estimates are below zero in 8 and in 10 of the ten readers, with intervals that exclude zero in two and in four; in the first stratum two readers have a single question and so no interval.

\paragraph{The statistic.}
In symbols, $S$ and $M$ are the stronger and the weaker supporting passage, $F$ and $F'$ the control pair, $L(a,b)$ the log-odds with $a$ in the first slot and $b$ in the second, and $\square$ the filler.
With $G(b;a)$ the change when $b$ replaces the filler beside $a$, averaged over the two orders,
\begin{equation}
\begin{aligned}
\mathrm{DiD}&=\operatorname*{mean}_{q}\big[\,G(M;S)-G(F';F)\,\big],\\
G(b;a)&=\tfrac{1}{2}\big[L(a,b)-L(a,\square)\big]\\
&\quad+\tfrac{1}{2}\big[L(b,a)-L(\square,a)\big],
\end{aligned}
\label{eq:did}
\end{equation}
where the mean runs over the reader's unknown questions for which all four passages exist.
The change $\Delta$ of Eq.~\eqref{eq:drop} is the mean of $G(M;S)$.
In the running example, $G(M;S)$ is $-$1.26 and the control pair's change $G(F';F)$ is $+$0.67, so the question's difference is $-$1.92 (computed before rounding); this reader's means are $-$1.30 for $\Delta$ and $-$1.97 for DiD.

A negative DiD cannot come from length, from position, or from any cost of a second passage that does not depend on its partner: the filler fixes length, both orders are averaged, and such a cost cancels in Eq.~\eqref{eq:did}.
Nor can it come from choosing the stronger passage as the one with the highest log-odds in the selection run: the test measures every cell afresh (``Cells'', below), the drop compares two cells of that run that both hold the stronger passage, and under adding in full a second passage whose own effect in the test is positive, as the validity checks require, raises the odds whatever the stronger passage's value.
Adding in full (\S\ref{sec:background}) cannot produce it either: each passage keeps next to the other the shift it makes beside a filler, so DiD is the weaker passage's shift minus the non-supporting passage's, which is positive; the validity checks below verify, for each reader, that its weaker passages alone raise the odds more than its non-supporting ones do.
Other rules can give a negative DiD.
Under max, the weaker passage adds nothing beside the stronger one, while a second non-supporting passage adds whatever it has beyond the first, so DiD cannot be positive.
Under Kawada and Kellis's law, each new passage discounts those before it, and discounting a strong passage lowers the odds more than discounting a weak one.
Adding with shares below one, the adding rule of the rule comparison with its coefficients left free, can too: once a second passage arrives, each passage keeps only part of its shift, which costs a strong passage more than a weak one.
The strength contrast separates max from averaging, since under max the weaker passage adds nothing however weak it is; the rule comparison separates both max and Kawada and Kellis's law from averaging (Appendix~\ref{app:per-reader}).
Adding with shares that sum to one is itself an average: $L_0$ drops out and $L=d_1L_1+d_2L_2$.
Given one share per kind of passage, the shares that adding fits for the stronger and the weaker passage sum to about one (a check added after the results; Appendix~\ref{app:per-reader}).

\paragraph{Cells.}
The test run measures every cell afresh, as a separate run from the selection.
Each qualifying unknown question gets the 13 two-slot cells of Eq.~\eqref{eq:did}: the fillers alone, $S$, $M$ and $F$ each beside a filler in both orders, $S$ with $M$ and $S$ with $F$ in both orders, and $F$ with $F'$ in both orders.
Where $M'$ exists, it adds $M'$ beside a filler, $S$ with $M'$, and $S$ beside a filler of $M'$'s length, each in both orders.
$N$ adds the same six cells.
$X$ adds $X$ beside a filler and $S$ with $X$, in both orders.
For the lists, $[S, M, N_1, \ldots, N_{k-2}]$ is compared with the same list with a filler in $M$'s place, at $k=5$ and $k=10$, in one random slot order per question.
$M$ sits in the second slot for half of a reader's questions and in the last slot for the other half.
A known question takes its strongest answer-bearing passage from its 20 highest-ranked passages and its irrelevant passage as for an unknown question.
Its conflicting passage follows the same rule as an unknown question's, but among the passages without the answer inside its 20 highest-ranked, the only passages the selection run read for a known question.
It has no weaker passage, since the reader answers it correctly closed-book.
The answer-bearing passage is paired with the other two in both orders, beside the single cells of all three.
On the $k$-curve, it is listed with $k-1$ irrelevant passages, for $k=2,5,10$, in one random slot order, against the same list with fillers in their place.
Every cell is scored and answered greedily.

\paragraph{Aliases.}
Before a reader's test run, each question's alias set is extended by judge-accepted answers.
These are the reader's distinct greedy answers with the question's role passages, under both wordings, that string matching rejects and the judge of Appendix~\ref{app:prompts} accepts.
Teacher forcing scores every alias in the extended set.

\paragraph{Roles under the extended aliases.}
The passage roles, assigned with the dataset's aliases, still hold on most questions under the extended aliases that scoring uses.
The selection run matched answers against the dataset's aliases; the extended set was built afterwards, from the reader's answers to the role passages.
Checked again against the extended aliases, on the answers of the selection run and of the closed-book pass, the conditions on those answers hold on 85\% to 94\% of each reader's qualifying questions: $S$ correct under both wordings, $M$ under at least one and pure, $F$ and $F'$ wrong under both, and the question unknown.
On these questions DiD stays below zero in every reader, between $-$2.91 and $-$1.33, with every upper bound below zero (an exploratory check added after the results; Appendix~\ref{app:posthoc}).

\paragraph{Validity checks and readings.}
A reader's DiD is read only if three validity checks pass.
The reader needs at least 100 qualifying questions.
The weaker passage alone must raise the odds over fillers: the lower 95\% bound of $E_3$ must exceed 0.5 logits (Appendix~\ref{app:per-reader}).
It must do so by more than a non-supporting passage alone: the lower bound of $E_3-E_F$ must also exceed 0.5.
The reader is averaging-type when, in addition, the upper 95\% bound of DiD is below zero.
Otherwise it would be read, in this order, as max-type, adding-type, sub-additive or indeterminate.
Max-type needs $E_1<0$ and a 90\% interval of $E_2=\tfrac12\{[L(S,M)-L(S,F)]+[L(M,S)-L(F,S)]\}$ within $\pm0.25$.
Adding-type needs $E_1>0$ and $E_1\ge E_3-0.25$.
Sub-additive needs $\mathrm{DiD}>0$ and $E_1<E_3-0.25$.
The adding signature is the pattern that adding in full predicts: next to the stronger passage, the weaker one raises the odds nearly as much as it does alone.
A reader shows it when $E_1>0$ and $E_1\ge E_3-0.25$, or when the lower 90\% bound of $E_1-(E_3-0.25)$ is at least zero.
A reader that failed a validity check would have received the reserve questions once; none did.
The checks, the readings and their thresholds are the same for every reader.

\phantomsection
\section{Per-reader results for the pair test and the rule comparison}\phantomsection\label{app:per-reader}

\begin{figure}[t]
\centering
\includegraphics[width=\columnwidth]{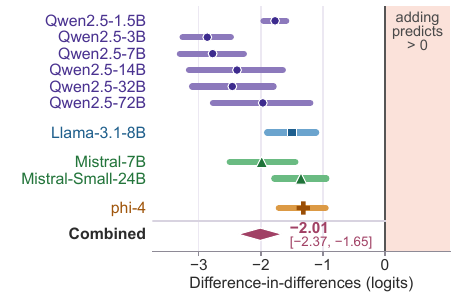}
\caption{The drop of Figure~\ref{fig:overview} in all ten readers, after subtracting the change that a second passage makes in a control pair of passages that do not lead the reader to the answer (the difference-in-differences, DiD, of \S\ref{sec:method}): in logits, with 95\% bootstrap intervals; colour and marker shape mark the model family. The diamond is the random-effects combination, with its 95\% interval in brackets. Adding in full would put DiD above zero (shaded; Appendix~\ref{app:readers}).}
\label{fig:did}
\end{figure}

\begin{table*}[t]
\centering
\scriptsize
\setlength{\tabcolsep}{3.5pt}
\begin{tabular}{@{}lrllll@{}}
\toprule
Reader & $n$ & DiD [95\% CI] & $E_1$ [95\% CI] & $E_3$ [95\% CI] & $E_F$ [95\% CI] \\
\midrule
Qwen2.5-1.5B & 664 & $-$1.77 [$-$2.01, $-$1.54] & $-$1.09 [$-$1.20, $-$0.98] & 5.84 [5.57, 6.12] & $+$2.19 [1.88, 2.51] \\
Qwen2.5-3B & 588 & $-$2.86 [$-$3.31, $-$2.43] & $-$1.03 [$-$1.23, $-$0.82] & 9.15 [8.69, 9.60] & $+$0.45 [0.05, 0.83] \\
Qwen2.5-7B & 422 & $-$2.78 [$-$3.36, $-$2.22] & $-$1.76 [$-$2.08, $-$1.46] & 9.25 [8.62, 9.88] & $-$0.45 [$-$1.02, 0.10] \\
Qwen2.5-14B & 248 & $-$2.39 [$-$3.21, $-$1.60] & $-$1.61 [$-$2.11, $-$1.13] & 8.07 [7.26, 8.92] & $-$0.40 [$-$1.08, 0.30] \\
Qwen2.5-32B & 227 & $-$2.46 [$-$3.16, $-$1.74] & $-$1.53 [$-$1.96, $-$1.12] & 6.79 [5.88, 7.77] & $-$0.16 [$-$0.93, 0.57] \\
Qwen2.5-72B & 185 & $-$1.97 [$-$2.82, $-$1.15] & $-$1.30 [$-$1.70, $-$0.91] & 8.20 [7.28, 9.10] & $-$0.43 [$-$1.14, 0.33] \\
Llama-3.1-8B & 183 & $-$1.50 [$-$1.95, $-$1.06] & $-$1.31 [$-$1.54, $-$1.08] & 3.41 [2.95, 3.86] & $+$0.78 [0.25, 1.27] \\
Mistral-7B & 225 & $-$1.99 [$-$2.55, $-$1.39] & $-$1.24 [$-$1.57, $-$0.90] & 6.48 [5.79, 7.14] & $+$0.06 [$-$0.49, 0.61] \\
Mistral-Small-24B & 150 & $-$1.35 [$-$1.84, $-$0.90] & $-$0.91 [$-$1.16, $-$0.69] & 3.26 [2.74, 3.80] & $+$0.21 [$-$0.32, 0.69] \\
phi-4 & 160 & $-$1.32 [$-$1.76, $-$0.91] & $-$0.72 [$-$1.01, $-$0.45] & 2.51 [2.00, 3.06] & $-$0.35 [$-$0.76, 0.06] \\
\midrule
Combined & & $-$2.01 [$-$2.37, $-$1.65] & & & \\
\quad $I^2$ & & 81\% & & & \\
\quad robust & & $-$2.04 [$-$2.80, $-$1.28] & & & \\
\bottomrule
\end{tabular}
\caption{The pair test per reader, in logits. DiD is the difference-in-differences and $E_1$ the drop against a length-matched filler (Table~\ref{tab:readers}). $E_3$ is the weaker supporting passage alone against fillers, and $E_F$ a non-supporting passage alone; both are validity checks. Combined: the DerSimonian--Laird random-effects estimate with its Wald interval. Robust: the unweighted mean with an interval that stays valid for any non-negative correlation between readers' errors. $I^2$: the share of the spread across readers that lies beyond sampling noise \citep{higgins2002quantifying}.}
\label{tab:app-factorial}
\end{table*}

\begin{table*}[t]
\centering
\scriptsize
\setlength{\tabcolsep}{3.5pt}
\begin{tabular}{@{}lrllll@{}}
\toprule
 & \multicolumn{3}{c}{The weaker the passage, the larger the drop} & \multicolumn{2}{c}{Order effects} \\
\cmidrule(lr){2-4}\cmidrule(l){5-6}
Reader & $n'$ & Within question [95\% CI] & Slope on the gap [95\% CI] & $O_M$ [95\% CI] & $O_F$ [95\% CI] \\
\midrule
Qwen2.5-1.5B & 496 & $-$0.89 [$-$1.06, $-$0.72] & $-$0.20 [$-$0.34, $-$0.08] & $+$0.29 [0.22, 0.37] & $+$0.58 [0.49, 0.68] \\
Qwen2.5-3B & 482 & $-$1.03 [$-$1.31, $-$0.76] & $-$0.15 [$-$0.31, 0.01] & $+$0.13 [$-$0.01, 0.27] & $+$0.39 [0.20, 0.58] \\
Qwen2.5-7B & 346 & $-$1.41 [$-$1.80, $-$1.03] & $-$0.32 [$-$0.47, $-$0.17] & $+$0.03 [$-$0.13, 0.19] & $+$0.06 [$-$0.17, 0.30] \\
Qwen2.5-14B & 190 & $-$1.44 [$-$2.02, $-$0.92] & $-$0.26 [$-$0.51, $-$0.02] & $+$0.43 [0.19, 0.68] & $+$0.29 [$-$0.02, 0.60] \\
Qwen2.5-32B & 174 & $-$1.51 [$-$2.08, $-$0.98] & $-$0.14 [$-$0.34, 0.05] & $+$0.09 [$-$0.14, 0.33] & $+$0.22 [$-$0.06, 0.52] \\
Qwen2.5-72B & 141 & $-$1.40 [$-$1.89, $-$0.89] & $-$0.37 [$-$0.61, $-$0.15] & $+$0.15 [$-$0.05, 0.35] & $+$0.24 [0.01, 0.47] \\
Llama-3.1-8B & 89 & $-$0.61 [$-$0.98, $-$0.26] & $-$0.36 [$-$0.67, $-$0.06] & $+$0.20 [0.07, 0.32] & $+$0.10 [$-$0.05, 0.24] \\
Mistral-7B & 159 & $-$1.03 [$-$1.46, $-$0.61] & $-$0.16 [$-$0.37, 0.03] & $-$0.08 [$-$0.26, 0.10] & $-$0.26 [$-$0.54, 0.01] \\
Mistral-Small-24B & 69 & $-$1.03 [$-$1.51, $-$0.58] & $-$0.64 [$-$0.99, $-$0.18] & $+$0.05 [$-$0.02, 0.12] & $+$0.11 [0.02, 0.21] \\
phi-4 & 106 & $-$1.18 [$-$1.56, $-$0.82] & $-$0.37 [$-$0.58, $-$0.13] & $+$0.19 [0.05, 0.32] & $+$0.20 [0.06, 0.34] \\
\midrule
Combined & & $-$1.10 [$-$1.27, $-$0.93] & $-$0.25 [$-$0.32, $-$0.19] & & \\
\quad $I^2$ & & 54\% & 15\% & & \\
\quad robust & & $-$1.15 [$-$1.66, $-$0.64] & $-$0.30 [$-$0.58, $-$0.01] & & \\
\bottomrule
\end{tabular}
\caption{Dose and order, per reader. Within question: DiD with the weaker of a question's two weaker passages minus DiD with the stronger of them, in logits, on the $n'$ questions that have both. Slope: the change in a question's DiD per logit of the strength gap between its two supporting passages, over all $n$ questions. $O_M$: the weaker passage's effect beside the stronger one when it comes second, minus its effect when it comes first, halved; $O_F$ the same for a non-supporting passage. Combined and robust rows as in Table~\ref{tab:app-factorial}.}
\label{tab:app-dose}
\end{table*}

\begin{table*}[t]
\centering
\scriptsize
\setlength{\tabcolsep}{3.5pt}
\begin{tabular}{@{}lrrrrrrrll@{}}
\toprule
 & & & \multicolumn{5}{c}{Cross-validated RMSE, logits} & \multicolumn{2}{c}{Known-question $k$-curve} \\
\cmidrule(lr){4-8}\cmidrule(l){9-10}
Reader & Questions & Pair cells & Adding & Averaging & K\&K & Luce & Max & Averaging $-$ K\&K [95\% CI] & Decay \\
\midrule
Qwen2.5-1.5B & 1,062 & 7,406 & 2.99 & \textbf{2.66} & 4.43 & 3.58 & 2.89 & $-$0.08 [$-$0.14, $-$0.02] & hyperbolic \\
Qwen2.5-3B & 982 & 6,646 & 5.20 & \textbf{4.91} & 6.95 & 6.25 & 5.21 & $-$0.24 [$-$0.39, $-$0.09] & hyperbolic \\
Qwen2.5-7B & 813 & 5,132 & 5.86 & \textbf{5.41} & 7.64 & 6.87 & 5.62 & $-$0.13 [$-$0.25, $-$0.02] & hyperbolic \\
Qwen2.5-14B & 642 & 3,276 & 5.93 & \textbf{5.44} & 7.61 & 6.62 & 5.79 & $-$0.30 [$-$0.48, $-$0.11] & hyperbolic \\
Qwen2.5-32B & 619 & 3,062 & 5.42 & \textbf{4.96} & 7.04 & 6.31 & 5.30 & $-$0.15 [$-$0.28, $-$0.02] & hyperbolic \\
Qwen2.5-72B & 579 & 2,718 & 5.24 & \textbf{4.75} & 6.95 & 6.02 & 5.15 & $-$0.15 [$-$0.27, $-$0.01] & hyperbolic \\
Llama-3.1-8B & 578 & 2,698 & 2.50 & \textbf{2.28} & 3.60 & 2.41 & 2.47 & $-$0.06 [$-$0.12, $-$0.01] & hyperbolic \\
Mistral-7B & 618 & 2,772 & 4.08 & \textbf{3.78} & 5.35 & 4.56 & 4.14 & $-$0.12 [$-$0.21, $-$0.03] & hyperbolic \\
Mistral-Small-24B & 543 & 2,360 & 2.24 & \textbf{1.86} & 3.41 & 1.99 & 2.02 & $-$0.03 [$-$0.07, 0.01] & tie \\
phi-4 & 553 & 2,352 & 2.51 & \textbf{2.30} & 3.20 & 2.71 & 2.67 & $-$0.10 [$-$0.24, 0.02] & tie \\
\bottomrule
\end{tabular}
\caption{The rule comparison per reader. Each rule predicts every pair cell from the single-passage cells of the same passages; the error is the root-mean-square error on the left-out questions of five-fold cross-validation, lowest in bold. Questions counts the qualifying unknown and the known questions together. Table~\ref{tab:readers} gives the interval of averaging against the runner-up. The last two columns compare the two decay shapes on the known-question $k$-curve by the same left-out error: hyperbolic, as averaging implies, or geometric, as Kawada and Kellis's law implies; tie when the interval covers zero.}
\label{tab:app-rules}
\end{table*}

\begin{table*}[t]
\centering
\scriptsize
\setlength{\tabcolsep}{3.5pt}
\begin{tabular}{@{}llrll@{}}
\toprule
 & Control pair & \multicolumn{3}{c}{The top-ranked irrelevant passage $N$ beside the stronger passage} \\
\cmidrule(lr){2-2}\cmidrule(l){3-5}
Reader & \begin{tabular}[b]{@{}l@{}}$F'$ beside $F$\\{}[95\% CI]\end{tabular} & $n$ & \begin{tabular}[b]{@{}l@{}}$N$ in the filler's\\place [95\% CI]\end{tabular} & \begin{tabular}[b]{@{}l@{}}Weaker passage\\minus $N$ [95\% CI]\end{tabular} \\
\midrule
Qwen2.5-1.5B & $+$0.68 [0.46, 0.90] & 663 & $-$2.11 [$-$2.35, $-$1.89] & $+$1.03 [0.79, 1.27] \\
Qwen2.5-3B & $+$1.84 [1.45, 2.22] & 588 & $-$3.70 [$-$4.15, $-$3.24] & $+$2.67 [2.22, 3.13] \\
Qwen2.5-7B & $+$1.02 [0.53, 1.54] & 421 & $-$3.62 [$-$4.19, $-$3.05] & $+$1.86 [1.27, 2.45] \\
Qwen2.5-14B & $+$0.77 [0.13, 1.41] & 248 & $-$3.78 [$-$4.59, $-$3.00] & $+$2.17 [1.34, 3.01] \\
Qwen2.5-32B & $+$0.93 [0.29, 1.60] & 227 & $-$3.38 [$-$4.20, $-$2.60] & $+$1.85 [1.08, 2.63] \\
Qwen2.5-72B & $+$0.67 [$-$0.03, 1.38] & 185 & $-$3.23 [$-$4.16, $-$2.36] & $+$1.93 [1.04, 2.85] \\
Llama-3.1-8B & $+$0.19 [$-$0.17, 0.56] & 183 & $-$1.93 [$-$2.36, $-$1.51] & $+$0.62 [0.21, 1.02] \\
Mistral-7B & $+$0.74 [0.22, 1.22] & 225 & $-$3.76 [$-$4.40, $-$3.16] & $+$2.51 [1.89, 3.14] \\
Mistral-Small-24B & $+$0.45 [0.05, 0.85] & 150 & $-$1.67 [$-$2.11, $-$1.25] & $+$0.76 [0.33, 1.23] \\
phi-4 & $+$0.59 [0.28, 0.92] & 160 & $-$1.45 [$-$1.88, $-$1.05] & $+$0.73 [0.30, 1.17] \\
\bottomrule
\end{tabular}
\caption{What a second passage other than the weaker one does, per reader, in logits. In every reader the second control passage raises the log-odds on average, and the top-ranked irrelevant passage lowers them more than the weaker passage does. Control pair: $G(F';F)$ of Eq.~\eqref{eq:did}, the change when $F'$ replaces the filler beside $F$, both orders, over the questions of Table~\ref{tab:app-factorial}; its intervals were added after the results. $N$ in the filler's place: the change when $N$ replaces a filler of its own length beside the stronger passage, both orders, over the $n$ questions that have $N$. Weaker passage minus $N$: $E_1$ minus that change on the same questions, each against its own filler; above zero, it places the weaker passage above $N$.}
\label{tab:app-second}
\end{table*}

Tables~\ref{tab:app-factorial}--\ref{tab:app-second}, with Table~\ref{tab:shares}, give each reader's estimates behind \S\ref{sec:averaging}.
Besides DiD and the plain drop $E_1$, which is the $\Delta$ of Eq.~\eqref{eq:drop} and the mean of $G(M;S)$ in Eq.~\eqref{eq:did}, the pair test gives two single-passage terms.
The weaker passage alone against fillers is
$E_3=\operatorname{mean}_q\tfrac12\{[L(\square,M)-L(\square,\square)]+[L(M,\square)-L(\square,\square)]\}$,
and $E_F$ is the same term for a non-supporting passage $F$.

\paragraph{The pair test.}
Every reader passes every validity check (Table~\ref{tab:app-factorial}).
The lower 95\% bound of $E_3$ lies between 2.00 and 8.69 logits, and that of $E_3-E_F$ between 2.12 and 9.04, against a threshold of 0.5.
In three readers, Qwen2.5-1.5B, Qwen2.5-3B and Llama-3.1-8B, a non-supporting passage alone still raises the log-odds of the gold answer, although the reader answered wrongly with it in the selection run.
Beside the first control passage, the second raises the log-odds on average in every reader, though on only 38\% to 63\% of a reader's questions; its interval covers zero for Qwen2.5-72B and Llama-3.1-8B (Table~\ref{tab:app-second}; these intervals were added after the results).
No reader shows the adding signature: $E_1-(E_3-0.25)$ lies between $-$10.76 and $-$2.98 logits, and its 90\% upper bound is below $-$2.4 in every reader.
Each reader's one-sided bootstrap $p$-value for DiD below zero is the smallest that 2,000 resamples can give, $1/2{,}001$.
After Holm's correction over the ten readers, each is 0.005, and 0.006 when the two readers that did not run are counted in the family with $p=1$.
Readers overlap in the questions they answer, so their errors can be correlated, which the random-effects interval ignores.
The correlation-robust interval allows for any non-negative correlation.
It is centred on the unweighted mean, its squared standard error is the variance across readers over ten plus the squared mean within-reader standard error, and it uses a $t$ quantile on 9 degrees of freedom.

\paragraph{The weaker the passage, the larger the drop.}
The within-question contrast (Table~\ref{tab:app-dose}) takes DiD with the weaker of a question's two weaker passages, $M$ and $M'$, minus DiD with the stronger of them.
Each DiD uses its own filler cells and the same control pair, which cancels in the contrast.
The slope is the least-squares slope of a question's DiD on the strength gap $L(S)-L(M)$ of the selection run, with a query-bootstrap interval.
The gap is measured in the selection run, so its noise is independent of the test cells.
The within-question contrast is below zero in every reader, with an interval that excludes zero.
The slope's interval reaches zero for Qwen2.5-3B, Qwen2.5-32B and Mistral-7B, and combined across readers the slope is $-$0.25 logits per logit of gap (95\% CI $-$0.32 to $-$0.19).
A weaker passage is coded as hedged when it holds a phrase from a fixed list, such as \emph{reportedly} or \emph{is said to}.
Hedged weaker passages are few, 2 to 19 per reader, and without them the combined slope is $-$0.24 ($-$0.30 to $-$0.18).

\paragraph{An irrelevant passage in the filler's place.}
The cells of the top-ranked irrelevant passage $N$ (Appendix~\ref{app:readers}) serve as a neutral reference.
They put $N$ in the filler's place beside the stronger passage, in both orders, against a filler of $N$'s own length.
With $R$ the reader's log-odds, $R(S{+}N)<R(S{+}M)$ is read as placing $M$ above a neutral passage.
In every reader, $N$ lowers the log-odds more than the weaker passage does, each against its own filler, and the difference excludes zero (Table~\ref{tab:app-second}).
The weaker supporting passage thus sits between a filler and a retrieved passage without the answer, the graded order that averaging gives.

\paragraph{Scale.}
Both tests of a trend with size are two-sided.
Over the ten readers, Spearman's $\rho$ between DiD and the logarithm of the nominal parameter count is 0.26, with an exact permutation $p$ of 0.47.
A mixed model of each question's DiD, with a random intercept per reader, gives a slope of $+$0.08 logits per unit of log parameters (95\% CI $-$0.26 to $+$0.42; $p=0.64$ by the Wald test, 0.65 by $t$ on 8 degrees of freedom).
With the model-card counts of Table~\ref{tab:app-readers}, $\rho$ is 0.20 ($p=0.58$) and the slope $+$0.07 ($-$0.27 to $+$0.42).
No equivalence margin was set for the slope, so the result is no detectable trend, not size invariance.

\paragraph{The rule comparison.}
Each rule predicts the log-odds $L$ of a pair cell from the two single cells of the same passages in the same slots, $L_1$ and $L_2$.
For the pairs with $M$, $M'$ and $N$, and a known question's pairs with $X$, each single cell has a filler of its partner's length.
The test ran no such cell for the stronger passage beside $F$ or $X$, for $F$ beside the stronger passage, or for a known question's answer-bearing passage beside $N$ when the question also has $X$; there the single cell is the one the test's own contrasts use, with a filler of the weaker passage's length beside the stronger passage, of $F'$'s beside $F$, and of $X$'s beside the answer-bearing passage.
On the pairs whose two single cells both have a filler of the partner's length, a check added after the results finds the same ranking: averaging first and Kawada and Kellis's law last in every reader, averaging's lead over the runner-up excluding zero in each (Table~\ref{tab:app-matched}, Figure~\ref{fig:app-robust}b).
In the comparison, $L_0$ is the closed-book value with fillers in both slots, the cell $(\square,\square)$ of Appendix~\ref{app:prompts}, which serves every pair of a question.
The pairs are, for unknown questions, the stronger passage with $M$, $F$, $M'$, $N$ and $X$ and, for known questions, the strongest answer-bearing passage with $N$ and $X$, all in both orders.
The pair $(F,F')$ is left out, since $F'$ has no single cell.
For $k$ passages read in order, Kawada and Kellis's law is $L=(1+a)^kL_0+\sum_i(1+a)^{k-i}e_i$, with evidence $e_i=L_i-(1+a)L_0$ and discount factor $1+a$; with $1+a<1$ each new passage discounts the prior and the passages before it. Max is $L=\max(L_0,L_1,\dots,L_k)$.
The five rules of \S\ref{sec:method}, each with a constant $\kappa$, take these forms for a pair:
\begin{itemize}\setlength{\itemsep}{1pt}\setlength{\parskip}{0pt}
\item adding: $L_0+d_1(L_1-L_0)+d_2(L_2-L_0)+\kappa$;
\item averaging: Eq.~\eqref{eq:averaging} plus $\kappa$, with each passage's value converted from its single cell, $\ell_i=[(w_0+w_i)L_i-w_0L_0]/w_i$, and each weight the product of a role weight and a slot weight, the stronger passage's and the first slot's being 1;
\item Kawada and Kellis's law: $(1+a)^2L_0+r[L_1-(1+a)L_0]+[L_2-(1+a)L_0]+\kappa$, which is their law at $r=1+a$, with $r$ free to allow for order;
\item Luce's rule: the same average on the probability scale, with role strengths as weights, mapped back to log-odds;
\item max: $\max(L_0,L_1,L_2)+\kappa$.
\end{itemize}
Adding and averaging are both log-linear pools \citep{genestzidek1986combining}.
The parameters are fitted by nonlinear least squares, pooling a reader's unknown and known questions.
Adding in full (\S\ref{sec:background}) has $d_1=d_2=1$ and $\kappa=0$; with its coefficients left free, the rule is adding with shares, which can give a drop and a negative DiD (Appendix~\ref{app:readers}).
Fitted, $d_1$ lies between 0.40 and 0.58 and $d_2$ between 0.39 and 0.52 in the ten readers, and their sum between 0.82 and 1.10.
For Kawada and Kellis's law, $r$ lies between 0.51 and 0.71 in every reader, far from the law's $r=1+a$.
With $r$ free, the two-slot form depends on $1+a$ only through the prior's net coefficient $(1+a)(a-r)$, so each fitted $1+a$, 1.37 to 1.61, has a mirror value below one, 0.08 to 0.28, that predicts every pair alike: the fit does not say whether the prior is amplified or discounted.
Rules are scored by root-mean-square error on the left-out questions of five-fold cross-validation with fixed folds.
The difference to the runner-up gets a paired bootstrap interval over questions, from 2,000 resamples.

\paragraph{Bounded weights.}
Without bounds, averaging contains adding in full as the limit of a large prior weight, where the converted values grow without bound and the average becomes $L_1+L_2-L_0$.
With extreme role weights it approaches max.
It could then win the comparison on left-out questions by imitating the other rules.
The comparison therefore clips the converted values to the range the log-odds can take, $|\ell_i|\le13.8$ (Appendix~\ref{app:readers}).
It also keeps every free weight of averaging and of Luce's rule, the prior's, each role's and the second slot's, between 0.1 and 10, where the stronger passage and the first slot weigh 1.
Adding, Kawada and Kellis's law and max are fitted without bounds.
The bounds were tested on simulated readers built to add in full, to average or to take the max, run through the whole pipeline.
With the bounds the comparison names each reader's rule, the adding reader as a tie between adding and Kawada and Kellis's law, which contains adding in full at $a=0$ and $r=1$.
Without them it named the adding and the max readers averaging.
The bounds are the same for every reader.
In the fits to the ten readers, the averaging rule's prior weight ended on its lower bound, a tenth of the stronger passage's weight, in every reader, and none of its other weights reached a bound.
In pairs, then, the closed-book term carries the smallest weight the bounds allow.
Luce's rule ended with at least one weight on a bound in every reader.

\paragraph{Constants and flexibility.}
The rules fit different numbers of constants: averaging 8 (the prior's weight, the second slot's, five role weights and $\kappa$), Luce's rule 7, adding and Kawada and Kellis's law 3, and max 1.
Only averaging and Luce's rule can weigh one kind of passage more than another, so the ranking can reflect how the rules are parametrised as well as how they combine evidence.
A check added after the results fitted two variants on the same pairs and folds (Table~\ref{tab:shares}): averaging with its role weights tied (3 constants) and adding with one share per kind of passage (7).
With its role weights tied, averaging predicts worse than max in eight readers and than the adding rule of Table~\ref{tab:app-rules} in seven.
Given one share per kind of passage, adding predicts about as well as averaging: the difference excludes zero only for Qwen2.5-1.5B, where averaging is ahead, and for Qwen2.5-7B, where adding is.
The shares it fits are those of an average: the stronger passage keeps 0.69 to 0.79 of its shift and the weaker 0.18 to 0.27, and the two sum to 0.91--1.00; the sum's 95\% interval contains 1 in five readers and ends just below it, at 0.949 to 0.999, in the other five.
Kawada and Kellis's law stays last against tied averaging too, by 0.73 to 1.73 logits of error.
Of the five rules, averaging predicts best in every reader, but the ranking alone does not show that these readers average: a negative DiD in every reader rules out adding in full, and adding given a share per kind of passage fits shares that sum to about one, as the weights of an average do.

\paragraph{The known-question $k$-curve.}
The $k$-curve is the change in the log-odds of the gold answer when the $k-1$ fillers of the known-question list are replaced by irrelevant passages (Appendix~\ref{app:readers}).
Averaging predicts that the weight left with the closed-book belief and the answer-bearing passage, $(w_0+w_A)/[w_0+w_A+(k-1)w_N]$, falls hyperbolically in $k$.
Kawada and Kellis's law predicts that the prior's weight, $(1+a)^k$, falls geometrically.
Both fits include a cost per added passage and are compared by left-out error, as the rules are, with a tie when the interval of the difference covers zero (Table~\ref{tab:app-rules}).
The comparison is descriptive: a known question has no weaker passage, so the curve tests how the prior's weight falls, not the pair result.
The hyperbolic form has the lower left-out error in eight readers; for Mistral-Small-24B and phi-4 the two forms tie, so there the curve does not separate averaging from their law.

\phantomsection
\section{Robustness}\phantomsection\label{app:robustness}

\begin{table}[t]
\centering
\scriptsize
\setlength{\tabcolsep}{3.5pt}
\begin{tabular}{@{}llrr@{}}
\toprule
(a) Aliases & DiD [95\% CI] & $E_3$ & Negative \\
\midrule
\multicolumn{4}{@{}l}{Llama-3.1-8B, $n = 183$} \\
\quad as scored & $-$1.50 [$-$1.95, $-$1.06] & 3.41 & 70\% \\
\quad $+$ case, period & $-$1.55 [$-$2.08, $-$1.04] & 4.48 & 29\% \\
\quad $+$ own answers & $-$1.17 [$-$1.66, $-$0.69] & 5.26 & 21\% \\
\multicolumn{4}{@{}l}{Mistral-7B, $n = 225$} \\
\quad as scored & $-$1.99 [$-$2.55, $-$1.39] & 6.48 & 40\% \\
\quad $+$ case, period & $-$2.03 [$-$2.62, $-$1.41] & 6.68 & 40\% \\
\quad $+$ own answers & $-$1.39 [$-$1.99, $-$0.78] & 8.51 & 16\% \\
\multicolumn{4}{@{}l}{Mistral-Small-24B, $n = 150$} \\
\quad as scored & $-$1.35 [$-$1.84, $-$0.90] & 3.26 & 37\% \\
\quad $+$ case, period & $-$1.42 [$-$1.91, $-$0.96] & 3.36 & 26\% \\
\quad $+$ own answers & $-$1.14 [$-$1.59, $-$0.70] & 3.98 & 18\% \\
\multicolumn{4}{@{}l}{phi-4, $n = 160$} \\
\quad as scored & $-$1.32 [$-$1.76, $-$0.91] & 2.51 & 93\% \\
\quad $+$ case, period & $-$1.59 [$-$2.13, $-$1.06] & 4.81 & 29\% \\
\quad $+$ own answers & $-$0.94 [$-$1.47, $-$0.38] & 5.71 & 16\% \\
\bottomrule
\end{tabular}

\vspace{6pt}
\begin{tabular}{@{}lrlrr@{}}
\toprule
 & & \multicolumn{2}{c}{Sampled answers} & \\
\cmidrule(lr){3-4}
(b) Reader & DiD & DiD [95\% CI] & $E_3$ & Corr. \\
\midrule
Qwen2.5-7B & $-$2.78 & $-$0.62 [$-$0.81, $-$0.45] & 4.18 & 0.68 \\
Qwen2.5-14B & $-$2.39 & $-$0.68 [$-$0.93, $-$0.43] & 3.65 & 0.59 \\
Llama-3.1-8B & $-$1.50 & $-$0.49 [$-$0.76, $-$0.22] & 3.38 & 0.39 \\
\bottomrule
\end{tabular}
\caption{Robustness checks, in logits. (a) DiD and $E_3$ with the aliases as scored, with each alias's capitalised and period-terminated forms added, and with the reader's own correct answers added as well. All three rows are recomputed from the stored probability of each alias, and the first equals Table~\ref{tab:app-factorial}. Negative: the share of questions on which the stronger passage beside a filler gives the gold answer negative log-odds. (b) DiD from the log-odds of the gold answer (Table~\ref{tab:app-factorial}), and DiD and $E_3$ from eight sampled answers per cell; Corr. is the correlation of the two DiDs over questions.}
\label{tab:app-robust}
\end{table}

\begin{table*}[t]
\centering
\scriptsize
\setlength{\tabcolsep}{3.5pt}
\begin{tabular}{@{}lrlll@{}}
\toprule
 & \multicolumn{2}{c}{Questions with no clipped cell} & \multicolumn{2}{c}{All questions, no clip} \\
\cmidrule(lr){2-3}\cmidrule(l){4-5}
Reader & Questions & DiD [95\% CI] & Floor removed & Ceiling at $1-10^{-15}$ \\
\midrule
Qwen2.5-1.5B & 557 of 664 & $-$1.59 [$-$1.85, $-$1.35] & $-$1.80 [$-$2.05, $-$1.55] & $-$1.80 [$-$2.05, $-$1.55] \\
Qwen2.5-3B & 354 of 588 & $-$2.81 [$-$3.36, $-$2.29] & $-$3.35 [$-$3.89, $-$2.83] & $-$3.32 [$-$3.85, $-$2.80] \\
Qwen2.5-7B & 202 of 422 & $-$2.82 [$-$3.63, $-$2.07] & $-$2.93 [$-$3.68, $-$2.19] & $-$3.74 [$-$4.62, $-$2.87] \\
Qwen2.5-14B & 72 of 248 & $-$1.65 [$-$2.95, $-$0.38] & $-$2.28 [$-$3.75, $-$0.89] & $-$2.24 [$-$3.69, $-$0.82] \\
Qwen2.5-32B & 102 of 227 & $-$2.33 [$-$3.24, $-$1.47] & $-$2.06 [$-$3.03, $-$1.06] & $-$2.20 [$-$3.20, $-$1.20] \\
Qwen2.5-72B & 78 of 185 & $-$2.40 [$-$3.65, $-$1.24] & $-$2.06 [$-$3.23, $-$0.90] & $-$2.40 [$-$3.79, $-$0.97] \\
Llama-3.1-8B & 141 of 183 & $-$1.28 [$-$1.73, $-$0.82] & $-$1.56 [$-$2.13, $-$1.05] & $-$1.56 [$-$2.13, $-$1.05] \\
Mistral-7B & 52 of 225 & $-$1.35 [$-$2.44, $-$0.26] & $-$2.88 [$-$4.01, $-$1.79] & $-$2.88 [$-$4.01, $-$1.79] \\
Mistral-Small-24B & 143 of 150 & $-$1.33 [$-$1.84, $-$0.86] & $-$1.34 [$-$1.82, $-$0.88] & $-$1.34 [$-$1.82, $-$0.88] \\
phi-4 & 77 of 160 & $-$1.21 [$-$1.81, $-$0.60] & $-$1.48 [$-$2.04, $-$0.94] & $-$1.48 [$-$2.04, $-$0.94] \\
\bottomrule
\end{tabular}
\caption{DiD without the clip of the log-odds, in logits: every interval lies below zero. Questions with no clipped cell: those with none of their 13 cells at the clip (Appendix~\ref{app:readers}), out of the questions of Table~\ref{tab:app-factorial}. All questions, no clip: the log-odds recomputed on every question from the stored per-alias log-probabilities, which are rounded to five decimals. Floor removed: the clip's lower bound dropped and its upper bound kept; a cell whose largest log-probability rounds to zero goes to the ceiling, which lifts some of Qwen2.5-7B's and 72B's cells from just below it and moves no reader's DiD by more than 0.05. Ceiling at $1-10^{-15}$: those cells go to 34.5 logits instead, so for Qwen2.5-7B and 72B that column is not the unclipped DiD. These checks were added after the results.}
\label{tab:app-clip}
\end{table*}

\begin{table*}[t]
\centering
\scriptsize
\setlength{\tabcolsep}{3.5pt}
\begin{tabular}{@{}lrll@{}}
\toprule
Reader & Pair rows & Averaging $-$ runner-up [95\% CI] & Runner-up \\
\midrule
Qwen2.5-1.5B & 4,442 of 7,406 & $-$0.20 [$-$0.25, $-$0.16] & max \\
Qwen2.5-3B & 4,104 of 6,646 & $-$0.27 [$-$0.36, $-$0.17] & adding \\
Qwen2.5-7B & 3,160 of 5,132 & $-$0.18 [$-$0.26, $-$0.09] & max \\
Qwen2.5-14B & 2,160 of 3,276 & $-$0.34 [$-$0.48, $-$0.19] & max \\
Qwen2.5-32B & 2,040 of 3,062 & $-$0.36 [$-$0.49, $-$0.23] & max \\
Qwen2.5-72B & 1,810 of 2,718 & $-$0.28 [$-$0.43, $-$0.13] & max \\
Llama-3.1-8B & 1,700 of 2,698 & $-$0.14 [$-$0.21, $-$0.07] & Luce \\
Mistral-7B & 2,004 of 2,772 & $-$0.32 [$-$0.43, $-$0.21] & adding \\
Mistral-Small-24B & 1,524 of 2,360 & $-$0.11 [$-$0.17, $-$0.06] & Luce \\
phi-4 & 1,638 of 2,352 & $-$0.17 [$-$0.26, $-$0.08] & adding \\
\bottomrule
\end{tabular}
\caption{The rule comparison on the length-matched pairs only: rows whose two single-passage cells both hold a filler of the partner passage's length. Root-mean-square error of averaging minus that of the runner-up, in logits, on the left-out questions of the same five folds as Table~\ref{tab:app-rules}, with a paired bootstrap interval over questions; averaging is first and Kawada and Kellis's law last in every reader. This check was added after the results.}
\label{tab:app-matched}
\end{table*}

\begin{figure*}[t]
\centering
\includegraphics[width=\textwidth]{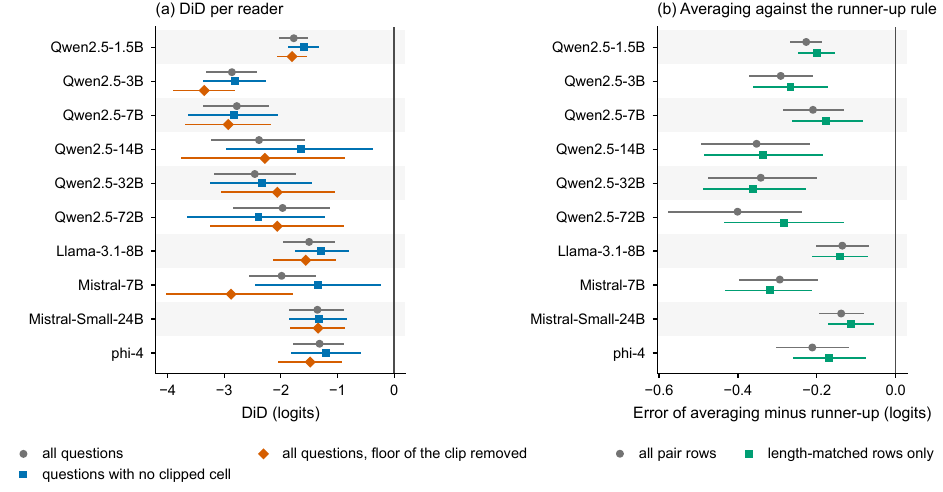}
\caption{Two checks added after the results. (a) DiD per reader, in logits, with 95\% intervals, on all questions, on the questions with no clipped cell, and on all questions with the log-odds recomputed without the clip's floor (Table~\ref{tab:app-clip}); every interval lies below zero in all three versions. (b) The left-out root-mean-square error of averaging minus that of each reader's second-best rule, in logits, on all pair rows and on the length-matched rows only (Table~\ref{tab:app-matched}); every interval lies below zero, so averaging predicts best on both.}
\label{fig:app-robust}
\end{figure*}

\paragraph{Answer form.}
Teacher forcing scores each alias as the reader's complete answer.
Some readers often answer correctly in a form the alias list lacks, such as \emph{Seven.} for the alias \emph{seven}.
The log-odds of the listed forms then understate the reader's belief, and a context that changes the form could move them without moving the answer.
Four readers depart most from the alias forms: for them, the stronger passage beside a filler gives the gold answer negative log-odds on 37\% to 93\% of questions (Table~\ref{tab:app-robust}a).
This check re-scores the 13 cells of every qualifying question of these four readers with two extended alias sets.
The primary set adds each alias with its first letter capitalised, with a final period, and with both.
The secondary set adds to it the first lines of the reader's own greedy answers in these cells that string matching accepts.
The check was added after the pair test results were in.
An upper bound of DiD below zero under the primary set would mean that the reader's reading does not depend on answer form.
Under both sets, the upper bound stays below zero in all four readers.
The primary set lowers the share of questions with negative log-odds for three of them.
Mistral-7B's answers depart from the aliases in other ways than case and a final period.
The secondary set includes answers produced in these very cells, so it raises the single-passage cells most, and its DiD is not comparable with the primary set's.

\paragraph{Clipped log-odds.}
In many questions at least one cell sits at the floor of the log-odds (Appendix~\ref{app:readers}).
On the questions with no clipped cell, DiD stays below zero in every reader, with an interval that excludes zero.
Recomputed on all questions from the stored per-alias log-probabilities, with the clip's floor removed, it stays below zero in every reader too (Table~\ref{tab:app-clip}, Figure~\ref{fig:app-robust}a).
The stored log-probabilities are rounded to five decimals, which moves cells above about 9 logits and puts a cell whose largest log-probability rounds to zero at the clip's ceiling, lifting some cells of Qwen2.5-7B and 72B that lie just below it; their DiD moves by at most 0.05. A second version puts those cells at $1-10^{-15}$ instead; every interval stays below zero, but for Qwen2.5-7B and 72B it is not the unclipped DiD.
These checks were added after the results.

\paragraph{Sampled answers only.}
A closed model returns generated text but no token probabilities.
A version of the test that needs only sampled answers is run for Qwen2.5-7B, Llama-3.1-8B and Qwen2.5-14B.
Each of the 13 cells is answered eight times at temperature 0.7.
If $x$ of the eight answers are correct, the response is $\log\frac{x+0.5}{8.5-x}$, the log-odds of $(x+0.5)/9$; DiD and $E_3$ are computed from it as from the log-odds of the gold answer.
The response lies between $-$2.83 and $+$2.83, so its DiD is on a compressed scale, and what can carry over is the sign.
It does: DiD from sampled answers is below zero in all three readers, with an interval that excludes zero, and it correlates with the teacher-forced DiD across questions at 0.39 to 0.68 (Table~\ref{tab:app-robust}b).

\paragraph{Order.}
Every contrast in DiD averages the two orders, so an effect of slot cancels from it.
Order effects are tested two-sided.
For the weaker passage,
$O_M=\tfrac12\{[L(S,M)-L(S,\square)]-[L(M,S)-L(\square,S)]\}$:
its effect beside the stronger passage when it comes second, minus its effect when it comes first, halved.
$O_F$ is the same for a non-supporting passage beside the stronger one (Table~\ref{tab:app-dose}).
In every reader the weaker passage lowers the odds in both orders, since $|O_M|<|E_1|$.
Where order matters, the added passage's effect is higher when it comes second: $O_M$ is above zero in four readers and $O_F$ in five, and neither is below zero in any reader.

\phantomsection
\section{Accuracy and longer lists}\phantomsection\label{app:reach}

\begin{table*}[t]
\centering
\scriptsize
\setlength{\tabcolsep}{3.5pt}
\begin{tabular}{@{}lllllll@{}}
\toprule
 & \multicolumn{2}{c}{Accuracy cost, two passages} & \multicolumn{4}{c}{The weaker passage in a list, logits} \\
\cmidrule(lr){2-3}\cmidrule(l){4-7}
Reader & Points [90\% CI] & Reading, $\pm$2 & 5 passages [90\% CI] & Reading, $\pm$0.5 & 10 passages [90\% CI] & Reading, $\pm$0.5 \\
\midrule
Qwen2.5-1.5B & $-$2.9 [$-$4.3, $-$1.7] & indeterminate & $+$0.54 [0.40, 0.69] & indeterminate & $+$0.98 [0.81, 1.14] & beyond \\
Qwen2.5-3B & $-$1.0 [$-$2.0, 0.0] & within & $+$1.54 [1.28, 1.83] & beyond & $+$1.69 [1.42, 1.97] & beyond \\
Qwen2.5-7B & $-$1.5 [$-$2.8, $-$0.4] & indeterminate & $+$0.87 [0.53, 1.21] & beyond & $+$1.46 [1.10, 1.80] & beyond \\
Qwen2.5-14B & $-$1.2 [$-$2.8, 0.4] & indeterminate & $+$0.68 [0.16, 1.20] & indeterminate & $+$1.04 [0.58, 1.51] & beyond \\
Qwen2.5-32B & $-$3.3 [$-$5.1, $-$1.8] & indeterminate & $+$0.26 [$-$0.06, 0.60] & indeterminate & $+$0.72 [0.39, 1.06] & indeterminate \\
Qwen2.5-72B & $-$0.8 [$-$2.2, 0.3] & indeterminate & $+$0.40 [0.02, 0.78] & indeterminate & $+$0.64 [0.22, 1.09] & indeterminate \\
Llama-3.1-8B & $-$3.6 [$-$6.8, $-$0.5] & indeterminate & $+$0.27 [0.04, 0.51] & indeterminate & $+$0.53 [0.29, 0.77] & indeterminate \\
Mistral-7B & $-$0.9 [$-$2.7, 1.1] & indeterminate & $+$1.50 [1.12, 1.93] & beyond & $+$1.65 [1.28, 2.05] & beyond \\
Mistral-Small-24B & $-$3.0 [$-$6.0, $-$0.3] & indeterminate & $+$0.15 [$-$0.06, 0.37] & within & $+$0.19 [0.07, 0.33] & within \\
phi-4 & $+$3.8 [0.9, 6.9] & indeterminate & $+$0.47 [0.21, 0.73] & indeterminate & $+$0.34 [0.11, 0.58] & indeterminate \\
\midrule
Combined & $-$1.5 [$-$2.3, $-$0.8] & indeterminate & $+$0.65 [0.42, 0.89] & indeterminate & $+$0.91 [0.62, 1.20] & beyond$^\ddagger$ \\
\bottomrule
\end{tabular}
\caption{Accuracy cost and the list effect, per reader, with the two one-sided tests. Accuracy cost: the change in greedy accuracy, scored against the extended aliases, when the weaker passage replaces a length-matched filler beside the stronger one, both orders; for Llama-3.1-8B, Mistral-7B and Mistral-Small-24B, from answers generated after one BOS token. List effect: the change in the log-odds of the gold answer when the weaker passage replaces a length-matched filler in a list that holds the stronger passage and irrelevant passages. Within: the 90\% interval lies inside the margin; beyond: it lies outside; indeterminate: it crosses an edge. The tests are per reader; the combined row is secondary, and $^\ddagger$ marks a reading that the interval robust to correlated readers does not share.}
\label{tab:app-reach}
\end{table*}

\paragraph{Accuracy.}
The accuracy cost at two passages is $\tfrac12\{[\mathrm{acc}(S,M)-\mathrm{acc}(S,\square)]+[\mathrm{acc}(M,S)-\mathrm{acc}(\square,S)]\}$, in points of greedy accuracy over the qualifying questions; an answer is correct when its first line contains, as a whole-token span, an alias of the question's set extended by judge-accepted answers (Appendix~\ref{app:readers}, ``Aliases'').
For Llama-3.1-8B, Mistral-7B and Mistral-Small-24B, whose original answers followed two BOS tokens (Appendix~\ref{app:readers}), the four cells were answered again after one BOS token, as the log-odds are scored, and their rows use these answers (an analysis added after the results; Appendix~\ref{app:posthoc}).
Scored with the answer judge as well, these answers change no reading, and beside a filler Llama-3.1-8B's stronger passage reaches the gold answer on 94.0\% of questions instead of 93.4\%.
For each reader, two one-sided tests \citep[TOST;][]{schuirmann1987comparison} against $\pm2$ points read the cost's 90\% interval (Table~\ref{tab:app-reach}): an interval inside the margin shows equivalence, one wholly beyond it a larger effect, and one across its edge is indeterminate.
The cost lies within the margin for Qwen2.5-3B, and the test is indeterminate for the other nine readers.
For phi-4 the interval lies above zero: next to the stronger passage, the weaker one raises its greedy accuracy, by 3.8 points, while it lowers the log-odds of the gold answer (Table~\ref{tab:app-factorial}).
One reason the cost is small is a ceiling.
Beside a filler, the stronger passage already leads readers to the gold answer on 93\% to 99\% of qualifying questions, so a drop of one or two logits from there seldom changes the greedy answer.
A check added after the results looks at the third of each reader's questions where the stronger passage scored lowest in the selection run.
There it still leads to the gold answer on 86.9\% to 97.5\% of them, and the pooled accuracy cost is not resolved ($-$0.8 points, 95\% interval $-$2.7 to 1.1).
Per reader in that third, the cost's 95\% interval lies below zero for Qwen2.5-32B and above zero for phi-4.

\paragraph{Lists.}
The list effect at $k$ passages is the change in the log-odds of the gold answer when the weaker passage replaces a length-matched filler in a list that holds the stronger passage and $k-2$ irrelevant passages.
For each reader, the tests use a margin of $\pm0.5$ logits.
At ten passages every reader's 90\% interval lies above zero; five lie beyond the margin, four cross it, and Mistral-Small-24B's lies within it.
At five passages, three lie beyond the margin, six cross it, and Mistral-Small-24B's again lies within it.
The combined estimate at ten passages lies beyond the margin under the random-effects interval.
It does not under the interval robust to correlated readers, and the tests are per reader, not combined.

\paragraph{An exploratory reading of the list effect.}
The reading of the list effect in \S\ref{sec:lists-ten} is exploratory.
It comes from the end-to-end lists of \S\S\ref{sec:lists}--\ref{sec:evaluation}, read for eight readers, all but the two largest Qwen readers, after the tests above.
Lists were grouped by where their answer-bearing passages sit in the top 20, and each group was cut at every $k$, so that a change with $k$ comes from the added passages, not from a change of list.
Lists whose only answer-bearing passage sits at rank 1 lose accuracy as irrelevant passages are added, but the loss per added irrelevant passage shrinks after the first two or three, as \citet{gao2026the} found for distracting text.
Lists with answer-bearing passages at ranks 1 and 2 barely lose accuracy.
Lists whose answer-bearing passages all sit at ranks 11 to 20 stay low until the first of them enters and then jump, as if the first supporting passage acted almost like a max; \citet{yeh2026how} find that one relevant document anchors the reader against added noise.
The held-out test lists and the training lists agree.
A weighted mean with the class weights fitted on pairs gives the direction of each of these effects but not its size.

\phantomsection
\section{The evaluation setup}\phantomsection\label{app:evaluation}

This appendix gives what \S\ref{sec:evaluation} rests on.
This section sets out the lists, the labels, the answer-equivalence judge, the averaging metric, its comparators and the statistics of the two decisions.
The sections after it give the results per reader (Appendix~\ref{app:eval-per-reader}), the single-scale version of the reader's own labels (Appendix~\ref{app:eval-single-scale}), the replication on UDCG's released data (Appendix~\ref{app:eval-udcg}), lists taken to 100 passages (Appendix~\ref{app:eval-depth}), checks of our scoring and data (Appendix~\ref{app:eval-checks}), and compute, release and licences (Appendix~\ref{app:eval-compute}).

\paragraph{Questions, systems and lists.}
The held-out test questions are 2,187 questions, 487 from NQ and 1,700 from TriviaQA.
The training questions, the training set of \S\ref{sec:evaluation}, are 600 of the diagnostic questions, 300 from each dataset.
Both come from the one random split of \S\ref{sec:method}, and each question keeps the 200 passages that BGE-base retrieved for it \citep{xiao2024cpack,zhang2025llmspecific}.
Eight retrieval systems re-rank these 200 candidates (Table~\ref{tab:appb-systems}), so their lists differ in order and in which passages reach the top $k$, not in which passages are available.
Each system scores a passage as the reader sees it, title and text, and ties keep the released order.
The first system is BGE-base's released order itself.
The dense retrievers, SPLADE and the cross-encoder truncate their input at 512 tokens, and E5 prefixes the question with \texttt{query:} and the passage with \texttt{passage:}.
The ColBERTv2 scores come from our re-implementation of its MaxSim, with queries of 32 tokens and passages cut at 180, which orders the candidates of 50 questions as the official package does (mean Kendall's $\tau$ 0.9997).
BM25 is the Lucene variant in \texttt{bm25s} ($k_1=1.5$, $b=0.75$), with its English stopword list and a Snowball stemmer; it takes its collection statistics from all pool passages of a dataset and scores only the question's 200.

\begin{table}[t]
\centering
\footnotesize
\setlength{\tabcolsep}{3pt}
\begin{tabular}{@{}llccc@{}}
\toprule
 & & \multicolumn{3}{c}{hit rate@$k$} \\
\cmidrule(l){3-5}
System & Scoring & $k=1$ & $k=5$ & $k=20$ \\
\midrule
BGE-base & dense & 0.67 & 0.89 & 0.96 \\
E5-base & dense & 0.71 & 0.92 & 0.97 \\
Contriever & dense & 0.60 & 0.87 & 0.96 \\
BGE-M3 & dense & 0.67 & 0.89 & 0.96 \\
ColBERTv2 & late interaction & 0.69 & 0.91 & 0.97 \\
SPLADE-v3 & learned sparse & 0.69 & 0.91 & 0.97 \\
BGE reranker & cross-encoder & 0.81 & 0.94 & 0.98 \\
BM25 & lexical & 0.54 & 0.82 & 0.94 \\
\bottomrule
\end{tabular}
\caption{The eight retrieval systems, each re-ranking the same 200 candidates per question, with the share of the 2{,}187 held-out test questions whose top $k$ holds a passage containing a gold answer. Checkpoints: BGE-base-en-v1.5, the released order \citep{xiao2024cpack}; \texttt{intfloat/e5-base-v2} \citep{wang2022text}; \texttt{facebook/contriever-msmarco} \citep{izacard2022unsupervised}; \texttt{BAAI/bge-m3} \citep{chen2024bge}; \texttt{colbert-ir/colbertv2.0} \citep{santhanam-etal-2022-colbertv2}; \texttt{naver/splade-v3} \citep{lassance2024spladev3}; \texttt{BAAI/bge-reranker-v2-m3}, built on BGE-M3. BM25 \citep{robertsonzaragoza2009the} is \texttt{bm25s} \citep{lu2024bm25s}.}
\label{tab:appb-systems}
\end{table}

Each of the ten readers answers every system's top $k$ passages for $k\in\{1,2,3,5,10,20\}$, and the question alone for $k=0$, which all systems share: 49 contexts per question and reader.
The passages appear in rank order under the deployment prompt, and answers are greedy, with at most 24 new tokens.

\paragraph{End-to-end accuracy and the judge.}
An answer is correct when a gold alias appears as a whole-token span in the normalised first line of the answer (lower case, without punctuation or articles).
Every answer this rule rejects goes to an answer-equivalence judge, Qwen2.5-14B-Instruct decoding greedily, which sees the question, the gold aliases and the answer and replies whether the answer means the same as one of the aliases.
An accepted answer counts as correct.
The judge rules only on rejected answers, so it can turn a wrong answer into a correct one but never the reverse.
End-to-end accuracy is the share of correct answers.

\paragraph{Labels.}
Three label sources describe each passage in a list.
\emph{Answer containment} marks a passage whose title or text contains a gold alias as a whole-token span, by the same rule as the scorer, and needs no reader.
\emph{Judge labels} come from the same Qwen2.5-14B-Instruct model, which grades each passage in the union of the eight systems' top-20 lists (57 passages per held-out question on average), given the question and the gold aliases.
It picks one of three grades: the passage states a gold alias as the answer (``supports the answer''), does not answer the question (``topical but does not answer''), or gives a different answer (``states a different answer'').
It too needs no reader.
Of the passages that contain the answer, 49\% are graded as supporting it.
\emph{The reader's own labels} come from reading each passage of the same union alone.
The greedy answer under the deployment prompt, scored and judged as above, is eRAG's label.
UDCG's utility is $u=1-p$ for a relevant passage and $u=-(1-p)$ otherwise, where $p$ is the first-token probability of NO-RESPONSE under UDCG's released prompt, the instruction that \citet{amiraz-etal-2025-distracting} and UDCG use.
As in Appendix~\ref{app:eval-udcg}, $p$ is read from the inference engine's top 20 log-probabilities and is 0 when the token falls outside them.
The labels were first produced under a shorter wording of our own (system turn ``Answer the question using only the given passage. If the passage does not contain the answer, reply exactly NO-RESPONSE.''); after the results every abstention probability was derived again under UDCG's prompt, and UDCG and UDCG$\theta$ are reported under it (Table~\ref{tab:appb-udcg-prompt} gives the combined comparisons and the mean $\tau$ under our first wording).
For readers up to 14B, the log-odds of the gold answer with the passage alone (\S\ref{sec:background}) is also scored, on the union of the top-10 lists.

\paragraph{The averaging metric.}
The averaging metric writes Eq.~\eqref{eq:averaging} over labels.
For a question whose closed-book log-odds are $L_0$ and a list whose passage at position $i$ has label $c_i$,
\begin{equation}
\hat L=\frac{w_0L_0+\sum_{i=1}^{k}w_i\,\ell_{c_i}}{w_0+\sum_{i=1}^{k}w_i},
\label{eq:appb-metric}
\end{equation}
with prior weight $w_0=\exp(\alpha+\beta L_0)$, passage weight $w_i=\omega_{c_i}\pi_i$ and position weight $\pi_i=\phi+(1-\phi)\rho^{\,i-1}$.
The metric at $k$ passages is the mean of $\sigma(\hat L)$ over questions, and at $k=0$ the mean of $\sigma(L_0)$.
$L_0$ is the closed-book log-odds with no passage, the mean under the two prompt wordings of Appendix~\ref{app:prompts}.
The classes are ``contains the answer'' and ``does not'' on containment, and the three grades on judge labels.
On the reader's own labels, a passage's own log-odds $L_i$ already contain the prior, so they enter as $\ell_i=[(w_0+w_i)L_i-w_0L_0]/w_i$, the value that returns $L_i$ when the passage is averaged with the prior alone.
This version takes the containment classes' weights, and its fitted position weights came out equal ($\phi=1$) in every reader.
With $\beta\neq0$ and weights that differ by class and fall with position (Table~\ref{tab:appb-constants}), the fitted metric does not meet the conditions of the lemma below, which describes averaging with equal weights.

The constants are fitted per reader in two steps, on diagnostic questions only (Table~\ref{tab:appb-constants}).
First, nonlinear least squares fits $\alpha$, $\beta$ and each class's value and weight to the log-odds of every two-passage cell of the pair test, with each passage taking its containment or judge label and the length-matched filler forming a class of its own.
Second, maximum likelihood fits the position weights to the correctness of every answer on the training questions' lists up to 20 passages, with $\sigma(\hat L)$ as the probability of a correct answer and the first-step constants held.
The constants were then frozen, and each reader's held-out lists are scored with these constants.

\begin{table*}[t]
\centering
\scriptsize
\setlength{\tabcolsep}{3.2pt}
\begin{tabular}{@{}l rrrrrr rrrrrrrrr@{}}
\toprule
 & \multicolumn{6}{c}{Containment} & \multicolumn{9}{c}{Judge labels} \\
\cmidrule(lr){2-7}\cmidrule(l){8-16}
Reader & $\alpha$ & $\beta$ & $\ell_{\text{ans}}$ & $\ell_{\text{non}}$ & $\omega_{\text{non}}$ & $\rho$ & $\alpha$ & $\beta$ & $\ell_{\text{sup}}$ & $\ell_{\text{top}}$ & $\ell_{\text{diff}}$ & $\omega_{\text{top}}$ & $\omega_{\text{diff}}$ & $\phi$ & $\rho$ \\
\midrule
Qwen2.5-1.5B & $-$1.51 & $-$0.046 & 1.49 & $-$13.82 & 0.11 & 0.80 & $-$1.43 & $-$0.021 & 2.68 & $-$1.54 & $-$6.49 & 0.27 & 0.59 & 1.00 & 1.00 \\
Qwen2.5-3B & $-$1.60 & $-$0.070 & 5.54 & $-$13.82 & 0.16 & 0.80 & $-$1.62 & $-$0.046 & 7.76 & $-$0.33 & $-$5.66 & 0.32 & 1.31 & 0.60 & 0.29 \\
Qwen2.5-7B & $-$1.81 & $-$0.105 & 7.00 & $-$13.82 & 0.13 & 0.85 & $-$1.48 & $-$0.056 & 10.60 & $-$0.03 & $-$6.37 & 0.41 & 1.30 & 0.40 & 0.54 \\
Qwen2.5-14B & $-$0.88 & $-$0.067 & 7.88 & $-$13.82 & 0.18 & 0.84 & $-$0.79 & $-$0.027 & 9.99 & 0.54 & $-$7.79 & 0.46 & 0.91 & 0.32 & 0.86 \\
Qwen2.5-32B & $-$0.64 & $-$0.057 & 9.09 & $-$13.82 & 0.14 & 0.89 & $-$0.64 & $-$0.037 & 11.80 & 1.06 & $-$6.56 & 0.67 & 1.22 & 0.00 & 0.93 \\
Qwen2.5-72B & $-$0.55 & $-$0.062 & 10.38 & $-$13.82 & 0.18 & 0.86 & $-$0.59 & $-$0.024 & 12.48 & 0.25 & $-$4.80 & 0.49 & 1.78 & 0.00 & 0.96 \\
Llama-3.1-8B & $-$1.88 & $-$0.149 & $-$0.49 & $-$9.45 & 0.18 & 0.85 & $-$1.51 & $-$0.098 & 0.43 & $-$2.99 & $-$6.29 & 0.45 & 0.99 & 1.00 & 1.00 \\
Mistral-7B & $-$0.90 & $-$0.080 & 2.32 & $-$13.82 & 0.27 & 0.78 & $-$0.73 & $-$0.029 & 3.96 & $-$5.28 & $-$8.31 & 0.57 & 2.73 & 0.00 & 0.78 \\
Mistral-Small-24B & $-$0.74 & $-$0.074 & 2.15 & $-$13.82 & 0.13 & 0.71 & $-$0.70 & $-$0.038 & 3.15 & $-$1.49 & $-$6.01 & 0.58 & 1.04 & 1.00 & 1.00 \\
phi-4 & $-$0.57 & $-$0.093 & $-$0.99 & $-$13.82 & 0.30 & 0.85 & $-$0.78 & $-$0.078 & $-$0.44 & $-$6.79 & $-$11.85 & 0.51 & 1.06 & 1.00 & 1.00 \\
\bottomrule
\end{tabular}
\caption{The averaging metric's constants, fitted per reader on the diagnostic and training questions and used unchanged on each reader's own held-out lists (Appendices~\ref{app:eval-depth} and~\ref{app:eval-checks}). The prior weight is $w_0=\exp(\alpha+\beta L_0)$; $\ell$ is a class's value in logits and $\omega$ its weight, relative to the answer-bearing class (containment) or the class ``supports the answer'' (judge labels), whose weight is 1. Position weights are $\pi_i=\phi+(1-\phi)\rho^{\,i-1}$; $\phi=0$ for containment in every reader. $-$13.82 is the floor of the log-odds scale. On the reader's own labels the metric uses the containment constants with equal position weights.}
\label{tab:appb-constants}
\end{table*}

\paragraph{Averaging at a fixed $k$.}
A list metric applies a rule for combining evidence to passage labels, with no closed-book term.
Recall@$k$ and nDCG@$k$ add, since each relevant passage among the top $k$ adds a positive term.
Hit rate@$k$ is a max, and precision@$k$ is the mean label.
UDCG is already an average: its training-free form applies the logistic function to Eq.~\eqref{eq:averaging} with no prior and equal weights, over UDCG's per-passage utilities, with those of passages outside its relevant set scaled by a constant $\gamma$ (below; \citealp{trappolini-etal-2026-redefining}).
eRAG labels each passage by the reader's output on it alone and takes the mean or the maximum \citep{salemi2024evaluating}.

With equal passage weights $w$ and one prior weight $w_0$ per reader, Eq.~\eqref{eq:averaging} for $k$ passages is $L=\frac{w_0}{w_0+kw}L_0+\frac{kw}{w_0+kw}\bar\ell$.
The first term is the same for all lists of a question, and the list's mean value $\bar\ell$ enters with a positive factor that depends only on $k$.
When a passage's value is set by its label, as in a list metric, $\bar\ell$ rises with the list's mean label.

\noindent\textbf{Lemma.} \emph{With one prior weight per reader and equal passage weights, the averaging rule orders the lists of a question at a fixed $k$ as their mean label does. Averaged over questions, its log-odds orders retrieval systems at that $k$ the same way.}

With binary labels, the mean label is precision, so at a fixed $k$ an averaging reader ranks lists as precision does.
The lemma concerns order, not value: the prior moves every list's value, but at a given $k$ by the same increasing function.
The prior can reorder lists in three cases only: across values of $k$, $k=0$ included; when weights differ by passage or question; and when probabilities, not log-odds, are averaged over questions.

\paragraph{The comparators.}
For a list of $k$ passages, \emph{hit rate@$k$} is 1 if any of them contains the answer and 0 otherwise, \emph{recall@$k$} the share of the pool's answer-bearing passages among them, and \emph{precision@$k$} the share of them that contain the answer.
\emph{nDCG@$k$} takes binary containment gains with the discount $1/\log_2(i+1)$ and divides by the ideal value for $\min(k,n)$ answer-bearing passages, where $n$ is their number in the pool.
Recall@$k$ and nDCG@$k$ are also computed on SpecUBench's positive passages, a second relevance set.
\emph{eRAG (mean)} and \emph{eRAG (max)} take the mean and the maximum of the reader's own greedy correctness over the $k$ passages \citep{salemi2024evaluating}.
\emph{UDCG}, training-free, is $\sigma\big(\frac{1}{k}\sum_{i\in R}u_i+\frac{\gamma}{k}\sum_{i\notin R}u_i\big)$ with $\gamma=1/3$, as UDCG's released code computes it, where $R$ is the set of passages the judge grades as supporting the answer, with containment where a grade is missing \citep{trappolini-etal-2026-redefining}.
\emph{UDCG$\theta$} is $\sigma\big(\sum_{i\le20}\theta^{+}_iu^{+}_i+\theta^{-}_iu^{-}_i\big)$, with 40 position weights for relevant and other passages, fitted per reader by a pairwise linear hinge-loss SVM ($C=1$) on pairs of a training question's lists, of any length up to 20, whose answers differ in correctness, at most 200 pairs per question.
The original trains one such model for each $k$; ours is one model for every $k$, which is what lets it choose $k$.
\emph{Adding}, with a share $\pi_i$ for each position ($\pi_i=1$ is adding in full), and \emph{Kawada and Kellis's law} are written over the reader's own log-odds, as $\sigma\big(L_0+\sum_i\pi_i(L_i-L_0)\big)$ and $\sigma\big((1+a)^kL_0+\sum_i(1+a)^{k-i}(L_i-(1+a)L_0)\big)$, with $\pi_i$ and $a$ fitted on the training questions.
The \emph{logistic curve} regresses correctness on $L_0$ and the number of answer-bearing passages at positions 1, 2, 3, 4--5, 6--10 and 11--20, per reader, on the training questions.
A metric without a closed-book term scores an empty list 0, so it never picks $k=0$.

\paragraph{The two decisions and their statistics.}
\emph{Ranking systems at a fixed $k$} is scored by Kendall's $\tau_b$ between the eight systems' mean metric values and their end-to-end accuracies at the same $k$, over 28 pairs; the primary comparisons are at $k=5$ and $k=20$.
For \emph{choosing $k$}, a metric picks for each system the $k$ in $\{0,1,2,3,5,10,20\}$ with its highest mean value, ties going to the smaller $k$.
A metric's regret is the end-to-end accuracy at the system's best $k$ minus that at the $k$ the metric picks, in points, averaged over the eight systems.
Intervals come from a paired bootstrap over questions, 2,000 resamples, with one resample shared by all metrics and readers.
A version of the averaging metric is superior to a comparator on a decision when the Holm-adjusted one-sided $p$-value is below 0.025 and the difference is at least 0.05 in $\tau$ or 0.5 points in regret.
The Holm family is the nine comparators of one version, decision and reader: precision@$k$, hit rate@$k$, both eRAGs, UDCG, UDCG$\theta$, adding, Kawada and Kellis's law and the logistic curve.
Recall@$k$ and nDCG@$k$ enter no test.
These rules are the same for every reader.

\phantomsection
\section{Results per reader at a fixed $k$ and in choosing $k$}\phantomsection\label{app:eval-per-reader}

Table~\ref{tab:appb-per-reader} gives every metric's $\tau$ at $k=5$ and $k=20$ and its regret for each of the ten readers, and Table~\ref{tab:appb-tau-k} gives the mean $\tau$ over the readers at every $k$, five rows of which Figure~\ref{fig:evaluation}b plots.
Table~\ref{tab:appb-pooled} combines the readers.
Recall@$k$, which the tests left out, ranks the systems worse than the averaging metric on containment or judge labels at $k=5$ in every reader, by 0.07 to 0.36 in $\tau$.

\begin{table*}[p]
\centering
\scriptsize
\setlength{\tabcolsep}{4pt}
\begin{tabular}{@{}lrrrrrrrrrr@{}}
\toprule
 & \begin{tabular}[b]{@{}c@{}}Qwen2.5\\1.5B\end{tabular} & \begin{tabular}[b]{@{}c@{}}Qwen2.5\\3B\end{tabular} & \begin{tabular}[b]{@{}c@{}}Qwen2.5\\7B\end{tabular} & \begin{tabular}[b]{@{}c@{}}Qwen2.5\\14B\end{tabular} & \begin{tabular}[b]{@{}c@{}}Qwen2.5\\32B\end{tabular} & \begin{tabular}[b]{@{}c@{}}Qwen2.5\\72B\end{tabular} & \begin{tabular}[b]{@{}c@{}}Llama-3.1\\8B\end{tabular} & \begin{tabular}[b]{@{}c@{}}Mistral\\7B\end{tabular} & \begin{tabular}[b]{@{}c@{}}Mistral-Small\\24B\end{tabular} & \begin{tabular}[b]{@{}c@{}}phi-4\\14B\end{tabular} \\
\midrule
\multicolumn{11}{@{}l}{\textit{Kendall's $\tau$ at $k=5$}} \\
\midrule
hit rate@$k$ & 0.98 & 0.98 & 0.91 & 0.93 & 0.91 & 0.86 & 0.98 & 1.00 & 0.98 & 0.93 \\
recall@$k$ & 0.62 & 0.62 & 0.76 & 0.57 & 0.69 & 0.50 & 0.62 & 0.64 & 0.69 & 0.57 \\
precision@$k$ & 0.84 & 0.84 & 0.76 & 0.79 & 0.76 & 0.71 & 0.84 & 0.86 & 0.84 & 0.79 \\
nDCG@$k$ & 0.91 & 0.91 & 0.84 & 0.86 & 0.84 & 0.79 & 0.91 & 0.93 & 0.91 & 0.86 \\
\addlinespace[2pt]
eRAG (mean) & 0.98 & 0.76 & 0.91 & 0.79 & 0.84 & 0.79 & 0.76 & 0.86 & 0.84 & 0.79 \\
eRAG (max) & 1.00 & 0.98 & 0.89 & 0.86 & 1.00 & 0.69 & 0.98 & 0.91 & 0.89 & 0.89 \\
UDCG & 0.84 & 0.84 & 0.76 & 0.79 & 0.76 & 0.64 & 0.84 & 0.79 & 0.84 & 0.86 \\
UDCG$\theta$ & 0.84 & 0.84 & 0.69 & 0.79 & 0.76 & 0.71 & 0.84 & 0.79 & 0.76 & 0.86 \\
\addlinespace[2pt]
adding, own labels & 0.91 & 0.91 & 0.76 & 0.64 & 0.98 & 0.79 & 0.62 & 0.86 & 0.98 & 0.71 \\
Kawada and Kellis, own labels & 0.47 & 0.62 & 0.84 & 0.57 & 0.55 & 0.50 & 0.40 & 0.64 & 0.69 & 0.64 \\
logistic curve & 0.98 & 0.98 & 0.91 & 0.93 & 0.91 & 0.86 & 0.98 & 1.00 & 0.98 & 0.93 \\
\addlinespace[2pt]
$\mathrm{Avg}_{\text{cont}}$ & 0.84 & 0.98 & 0.84 & 0.86 & 0.91 & 0.86 & 0.84 & 0.86 & 0.84 & 0.79 \\
$\mathrm{Avg}_{\text{judge}}$ & 0.84 & 0.98 & 0.84 & 0.86 & 0.91 & 0.79 & 0.84 & 0.79 & 0.76 & 0.79 \\
$\mathrm{Avg}_{\text{own}}$ & 0.84 & 0.98 & 0.84 & 0.79 & 0.91 & 0.79 & 0.40 & 0.71 & 0.98 & 0.79 \\
\midrule
\multicolumn{11}{@{}l}{\textit{Kendall's $\tau$ at $k=20$}} \\
\midrule
hit rate@$k$ & 0.79 & 0.86 & 0.71 & 0.86 & 0.79 & 0.84 & 0.64 & 0.86 & 0.79 & 0.62 \\
recall@$k$ & 0.64 & 0.57 & 0.71 & 0.71 & 0.50 & 0.55 & 0.64 & 0.57 & 0.50 & 0.33 \\
precision@$k$ & 0.64 & 0.57 & 0.71 & 0.71 & 0.50 & 0.55 & 0.64 & 0.57 & 0.50 & 0.33 \\
nDCG@$k$ & 0.79 & 0.71 & 0.86 & 0.86 & 0.64 & 0.69 & 0.79 & 0.71 & 0.64 & 0.47 \\
\addlinespace[2pt]
eRAG (mean) & 0.64 & 0.71 & 0.64 & 0.71 & 0.71 & 0.62 & 0.50 & 0.57 & 0.50 & 0.55 \\
eRAG (max) & 0.79 & 0.91 & 0.76 & 1.00 & 0.79 & 0.67 & 0.69 & 0.84 & 0.47 & 0.23 \\
UDCG & 0.57 & 0.57 & 0.71 & 0.57 & 0.50 & 0.40 & 0.86 & 0.57 & 0.21 & 0.33 \\
UDCG$\theta$ & 0.57 & 0.64 & 0.86 & 0.64 & 0.71 & 0.47 & 0.86 & 0.64 & 0.36 & 0.55 \\
\addlinespace[2pt]
adding, own labels & 0.64 & 0.71 & 0.79 & 0.64 & 0.93 & 0.62 & 0.29 & 0.36 & 0.64 & 0.25 \\
Kawada and Kellis, own labels & $-$0.21 & $-$0.21 & $-$0.14 & 0.00 & 0.43 & 0.40 & $-$0.14 & $-$0.07 & 0.43 & 0.18 \\
logistic curve & 0.57 & 0.71 & 0.64 & 0.71 & 0.86 & 0.69 & 0.71 & 0.71 & 0.64 & 0.69 \\
\addlinespace[2pt]
$\mathrm{Avg}_{\text{cont}}$ & 0.57 & 0.71 & 0.79 & 0.71 & 0.79 & 0.62 & 0.71 & 0.64 & 0.43 & 0.40 \\
$\mathrm{Avg}_{\text{judge}}$ & 0.71 & 0.79 & 0.79 & 0.79 & 0.86 & 0.76 & 0.50 & 0.64 & 0.43 & 0.18 \\
$\mathrm{Avg}_{\text{own}}$ & $-$0.07 & 0.14 & $-$0.14 & $-$0.21 & 0.43 & 0.47 & $-$0.21 & $-$0.07 & 0.71 & 0.25 \\
\midrule
\multicolumn{11}{@{}l}{\textit{Regret (points)}} \\
\midrule
hit rate@$k$ & 0.20 & 0.14 & 0.00 & 0.00 & 0.00 & 0.00 & 0.11 & 0.25 & 0.01 & 0.09 \\
recall@$k$ & 0.20 & 0.14 & 0.00 & 0.00 & 0.00 & 0.00 & 0.11 & 0.25 & 0.01 & 0.09 \\
precision@$k$ & 10.79 & 11.43 & 12.15 & 9.37 & 8.58 & 8.26 & 9.68 & 8.70 & 8.56 & 7.32 \\
nDCG@$k$ & 10.79 & 11.43 & 12.15 & 9.37 & 8.58 & 8.26 & 9.68 & 8.70 & 8.56 & 7.32 \\
\addlinespace[2pt]
eRAG (mean) & 10.79 & 11.43 & 12.15 & 9.37 & 8.58 & 8.26 & 9.68 & 8.70 & 8.56 & 7.32 \\
eRAG (max) & 0.20 & 0.14 & 0.00 & 0.00 & 0.00 & 0.00 & 0.11 & 0.25 & 0.01 & 0.09 \\
UDCG & 10.79 & 11.43 & 12.15 & 9.37 & 8.58 & 8.26 & 9.68 & 8.70 & 8.56 & 7.32 \\
UDCG$\theta$ & 1.21 & 0.48 & 0.00 & 0.00 & 0.00 & 0.00 & 0.25 & 0.24 & 0.65 & 0.47 \\
\addlinespace[2pt]
adding, own labels & 0.20 & 3.76 & 10.06 & 9.37 & 0.50 & 8.26 & 0.11 & 9.21 & 0.65 & 0.09 \\
Kawada and Kellis, own labels & 0.20 & 9.22 & 9.99 & 9.37 & 8.58 & 8.26 & 0.11 & 0.25 & 7.93 & 0.09 \\
logistic curve & 1.21 & 0.48 & 0.67 & 0.85 & 0.50 & 0.70 & 0.71 & 0.44 & 0.65 & 0.47 \\
\addlinespace[2pt]
$\mathrm{Avg}_{\text{cont}}$ & 3.81 & 3.11 & 2.42 & 2.66 & 0.66 & 1.51 & 8.89 & 8.90 & 5.98 & 12.67 \\
$\mathrm{Avg}_{\text{judge}}$ & 2.15 & 0.19 & 0.03 & 0.00 & 0.00 & 0.05 & 7.26 & 6.54 & 5.54 & 7.71 \\
$\mathrm{Avg}_{\text{own}}$ & 0.20 & 1.23 & 0.00 & 0.00 & 5.52 & 5.57 & 0.11 & 0.25 & 0.89 & 0.09 \\
\bottomrule
\end{tabular}
\caption{Each metric's result for each reader on the 2{,}187 held-out test questions. Kendall's $\tau$ compares the metric's ordering of the eight retrieval systems with their end-to-end accuracy at a fixed $k$; regret is the accuracy lost, in points, at the $k$ the metric picks from $\{0,1,2,3,5,10,20\}$ against the best one, averaged over the eight systems. $\mathrm{Avg}_{\text{cont}}$, $\mathrm{Avg}_{\text{judge}}$ and $\mathrm{Avg}_{\text{own}}$ are the averaging metric on containment, judge labels and the reader's own labels. UDCG and UDCG$\theta$ use the abstention probabilities under UDCG's released prompt, re-derived after the results (Table~\ref{tab:appb-udcg-prompt} gives the combined comparisons and the mean $\tau$ under our first wording).}
\label{tab:appb-per-reader}
\end{table*}

\begin{table*}[t]
\centering
\scriptsize
\setlength{\tabcolsep}{6pt}
\begin{tabular}{@{}lrrrrrr@{}}
\toprule
Metric & $k=1$ & $k=2$ & $k=3$ & $k=5$ & $k=10$ & $k=20$ \\
\midrule
hit rate@$k$ & 0.81 & 0.91 & 0.94 & 0.95 & 0.91 & 0.77 \\
recall@$k$ & 0.81 & 0.88 & 0.94 & 0.63 & 0.64 & 0.57 \\
precision@$k$ & 0.81 & 0.82 & 0.86 & 0.80 & 0.64 & 0.57 \\
nDCG@$k$ & 0.81 & 0.84 & 0.94 & 0.87 & 0.72 & 0.72 \\
\addlinespace[2pt]
eRAG (mean) & 0.96 & 0.92 & 0.84 & 0.83 & 0.77 & 0.62 \\
eRAG (max) & 0.96 & 0.88 & 0.84 & 0.91 & 0.81 & 0.71 \\
UDCG & 0.60 & 0.75 & 0.79 & 0.79 & 0.74 & 0.53 \\
UDCG$\theta$ & 0.62 & 0.76 & 0.78 & 0.79 & 0.75 & 0.63 \\
\addlinespace[2pt]
adding, own labels & 0.81 & 0.89 & 0.81 & 0.82 & 0.76 & 0.59 \\
Kawada and Kellis, own labels & 0.81 & 0.75 & 0.68 & 0.59 & 0.53 & 0.07 \\
logistic curve & 0.81 & 0.90 & 0.94 & 0.95 & 0.84 & 0.70 \\
\addlinespace[2pt]
$\mathrm{Avg}_{\text{cont}}$ & 0.80 & 0.83 & 0.87 & 0.86 & 0.77 & 0.64 \\
$\mathrm{Avg}_{\text{judge}}$ & 0.65 & 0.84 & 0.88 & 0.84 & 0.83 & 0.64 \\
$\mathrm{Avg}_{\text{own}}$ & 0.81 & 0.87 & 0.85 & 0.80 & 0.70 & 0.13 \\
\bottomrule
\end{tabular}
\caption{Kendall's $\tau$ between each metric's ordering of the eight retrieval systems and their end-to-end accuracy, at every $k$, as the mean over the ten readers on the held-out questions. The tests of Table~\ref{tab:appb-pooled} were run at $k=5$ and $k=20$; the other columns are point estimates. Figure~\ref{fig:evaluation}b plots five of the rows. UDCG and UDCG$\theta$ use the abstention probabilities under UDCG's released prompt, re-derived after the results (Table~\ref{tab:appb-udcg-prompt}).}
\label{tab:appb-tau-k}
\end{table*}

\paragraph{Combining the readers.}
For each version of the averaging metric, decision and comparator, DerSimonian--Laird random-effects meta-analysis \citep{dersimonian1986meta} combines the ten readers' differences.
A reader's standard error is the width of its bootstrap 95\% interval divided by 3.92.
Twenty of the 810 per-reader intervals have zero width and take the smallest positive standard error of the same decision.
The combined verdict applies the per-reader rule to the combined difference, with Holm over the nine comparators of one version and decision.

\paragraph{Robustness marks.}
The ten readers answer the same questions about the same systems with the same labels, so their sampling errors are correlated, while the random-effects interval assumes they are independent.
A combined verdict therefore counts as robust (no \ddag\ in Table~\ref{tab:appb-pooled}) only when five readings agree.
The first is the verdict with Holm, and the second the per-reader rule applied to the Wald 95\% interval without Holm.
The third applies the rule to the Hartung--Knapp--Sidik--Jonkman (HKSJ) interval \citep{hartung2001refined}, which multiplies the random-effects variance by the weighted spread of the readers' estimates around the combined value, if that spread exceeds 1, and uses a $t$ quantile with 9 degrees of freedom.
The fourth applies it to the equal-weight mean of the ten differences with a $t$ interval built from their spread alone.
The fifth applies it to a correlation-robust interval around the same mean, with variance $s^2/10+\bar\sigma^{2}$, where $s$ is the standard deviation of the ten differences and $\bar\sigma$ their mean standard error.
This last interval holds for any non-negative correlation between the readers' errors, since its second term is the variance of a sampling error that all readers share.
Of the 81 verdicts, 52 are robust.

\begin{table*}[t]
\centering
\scriptsize
\setlength{\tabcolsep}{2.6pt}
\begin{tabular}{@{}lrccrccrcc@{}}
\toprule
 & \multicolumn{3}{c}{$\mathrm{Avg}_{\text{cont}}$} & \multicolumn{3}{c}{$\mathrm{Avg}_{\text{judge}}$} & \multicolumn{3}{c}{$\mathrm{Avg}_{\text{own}}$} \\
\cmidrule(lr){2-4}\cmidrule(lr){5-7}\cmidrule(l){8-10}
Comparator & Difference [95\% CI] & & S/I/n & Difference [95\% CI] & & S/I/n & Difference [95\% CI] & & S/I/n \\
\midrule
\multicolumn{10}{@{}l}{\textit{Kendall's $\tau$ at $k=5$}} \\
\midrule
precision@$k$ & $+$0.05 [$-$0.00, $+$0.10] & $\cdot$\ddag & 0/0/10 & $+$0.02 [$-$0.03, $+$0.07] & $\cdot$ & 0/0/10 & $+$0.04 [$-$0.04, $+$0.13] & $\cdot$ & 0/0/10 \\
hit rate@$k$ & $-$0.07 [$-$0.12, $-$0.02] & I\ddag & 0/0/10 & $-$0.09 [$-$0.14, $-$0.05] & I\ddag & 0/0/10 & $-$0.11 [$-$0.19, $-$0.02] & $\cdot$\ddag & 0/1/9 \\
eRAG (mean) & $+$0.03 [$-$0.05, $+$0.11] & $\cdot$ & 0/0/10 & $+$0.01 [$-$0.06, $+$0.09] & $\cdot$ & 0/0/10 & $-$0.02 [$-$0.11, $+$0.08] & $\cdot$ & 0/1/9 \\
eRAG (max) & $-$0.05 [$-$0.13, $+$0.03] & $\cdot$ & 0/0/10 & $-$0.07 [$-$0.14, $+$0.01] & $\cdot$\ddag & 0/0/10 & $-$0.08 [$-$0.16, $+$0.01] & $\cdot$ & 0/0/10 \\
UDCG & $+$0.06 [$+$0.01, $+$0.11] & $\cdot$\ddag & 0/0/10 & $+$0.02 [$-$0.03, $+$0.07] & $\cdot$ & 0/0/10 & $+$0.05 [$-$0.03, $+$0.14] & $\cdot$ & 0/0/10 \\
UDCG$\theta$ & $+$0.07 [$+$0.02, $+$0.11] & S\ddag & 0/0/10 & $+$0.02 [$-$0.01, $+$0.06] & $\cdot$ & 0/0/10 & $+$0.06 [$-$0.03, $+$0.14] & $\cdot$ & 0/0/10 \\
adding, own labels & $+$0.04 [$-$0.04, $+$0.11] & $\cdot$ & 0/0/10 & $+$0.04 [$-$0.04, $+$0.11] & $\cdot$ & 0/0/10 & $-$0.00 [$-$0.09, $+$0.08] & $\cdot$ & 0/0/10 \\
Kawada and Kellis, own labels & $+$0.28 [$+$0.18, $+$0.37] & S\ddag & 0/0/10 & $+$0.25 [$+$0.15, $+$0.34] & S\ddag & 0/0/10 & $+$0.23 [$+$0.14, $+$0.32] & S\ddag & 0/0/10 \\
logistic curve & $-$0.08 [$-$0.13, $-$0.04] & I\ddag & 0/0/10 & $-$0.09 [$-$0.14, $-$0.04] & I\ddag & 0/0/10 & $-$0.10 [$-$0.19, $-$0.02] & $\cdot$\ddag & 0/1/9 \\
\midrule
\multicolumn{10}{@{}l}{\textit{Kendall's $\tau$ at $k=20$}} \\
\midrule
precision@$k$ & $+$0.06 [$-$0.02, $+$0.14] & $\cdot$ & 0/0/10 & $+$0.04 [$-$0.06, $+$0.14] & $\cdot$ & 0/0/10 & $-$0.40 [$-$0.66, $-$0.14] & I\ddag & 0/3/7 \\
hit rate@$k$ & $-$0.13 [$-$0.22, $-$0.04] & I\ddag & 0/0/10 & $-$0.13 [$-$0.23, $-$0.02] & $\cdot$\ddag & 0/1/9 & $-$0.62 [$-$0.87, $-$0.37] & I & 0/5/5 \\
eRAG (mean) & $+$0.03 [$-$0.07, $+$0.13] & $\cdot$ & 0/0/10 & $+$0.04 [$-$0.05, $+$0.13] & $\cdot$ & 0/0/10 & $-$0.48 [$-$0.74, $-$0.21] & I\ddag & 0/2/8 \\
eRAG (max) & $-$0.08 [$-$0.18, $+$0.02] & $\cdot$ & 0/0/10 & $-$0.07 [$-$0.17, $+$0.02] & $\cdot$ & 0/0/10 & $-$0.57 [$-$0.90, $-$0.25] & I\ddag & 0/4/6 \\
UDCG & $+$0.08 [$+$0.00, $+$0.15] & $\cdot$\ddag & 0/0/10 & $+$0.09 [$-$0.03, $+$0.22] & $\cdot$ & 0/0/10 & $-$0.39 [$-$0.72, $-$0.06] & I\ddag & 0/3/7 \\
UDCG$\theta$ & $+$0.02 [$-$0.05, $+$0.08] & $\cdot$ & 0/0/10 & $+$0.00 [$-$0.12, $+$0.12] & $\cdot$ & 0/0/10 & $-$0.49 [$-$0.82, $-$0.16] & I\ddag & 0/3/7 \\
adding, own labels & $-$0.01 [$-$0.11, $+$0.09] & $\cdot$ & 0/0/10 & $+$0.05 [$-$0.06, $+$0.16] & $\cdot$ & 0/0/10 & $-$0.47 [$-$0.71, $-$0.23] & I\ddag & 0/5/5 \\
Kawada and Kellis, own labels & $+$0.57 [$+$0.35, $+$0.80] & S\ddag & 1/0/9 & $+$0.58 [$+$0.34, $+$0.82] & S\ddag & 2/0/8 & $+$0.06 [$-$0.04, $+$0.16] & $\cdot$ & 0/0/10 \\
logistic curve & $-$0.06 [$-$0.14, $+$0.03] & $\cdot$ & 0/0/10 & $-$0.04 [$-$0.17, $+$0.09] & $\cdot$ & 0/1/9 & $-$0.56 [$-$0.79, $-$0.33] & I & 0/6/4 \\
\midrule
\multicolumn{10}{@{}l}{\textit{Regret (points)}} \\
\midrule
precision@$k$ & $+$4.65 [$+$2.44, $+$6.86] & S & 7/1/2 & $+$6.53 [$+$3.75, $+$9.31] & S & 9/0/1 & $+$8.08 [$+$5.79, $+$10.36] & S & 10/0/0 \\
hit rate@$k$ & $-$4.65 [$-$6.35, $-$2.95] & I & 0/10/0 & $-$2.65 [$-$3.50, $-$1.80] & I & 0/5/5 & $-$1.25 [$-$1.94, $-$0.56] & I\ddag & 0/4/6 \\
eRAG (mean) & $+$4.65 [$+$2.44, $+$6.86] & S & 7/1/2 & $+$6.53 [$+$3.76, $+$9.30] & S & 9/0/1 & $+$8.08 [$+$5.80, $+$10.35] & S & 10/0/0 \\
eRAG (max) & $-$4.65 [$-$6.35, $-$2.95] & I & 0/10/0 & $-$2.65 [$-$3.50, $-$1.80] & I & 0/5/5 & $-$1.25 [$-$1.94, $-$0.56] & I\ddag & 0/4/6 \\
UDCG & $+$4.65 [$+$2.44, $+$6.86] & S & 7/1/2 & $+$6.53 [$+$3.75, $+$9.31] & S & 9/0/1 & $+$8.08 [$+$5.79, $+$10.36] & S & 10/0/0 \\
UDCG$\theta$ & $-$4.38 [$-$5.99, $-$2.78] & I & 0/10/0 & $-$2.38 [$-$3.16, $-$1.60] & I & 0/5/5 & $-$1.04 [$-$1.80, $-$0.28] & $\cdot$\ddag & 0/3/7 \\
adding, own labels & $-$0.77 [$-$4.19, $+$2.64] & $\cdot$ & 3/4/3 & $+$1.20 [$-$2.22, $+$4.62] & $\cdot$ & 6/4/0 & $+$2.22 [$+$1.03, $+$3.41] & S\ddag & 4/1/5 \\
Kawada and Kellis, own labels & $+$0.42 [$-$3.77, $+$4.60] & $\cdot$ & 6/4/0 & $+$2.42 [$-$2.03, $+$6.87] & $\cdot$ & 6/4/0 & $+$3.64 [$+$2.46, $+$4.82] & S & 6/0/4 \\
logistic curve & $-$4.04 [$-$5.70, $-$2.38] & I & 0/9/1 & $-$2.19 [$-$3.45, $-$0.93] & I\ddag & 4/5/1 & $-$0.72 [$-$1.87, $+$0.44] & $\cdot$ & 3/3/4 \\
\bottomrule
\end{tabular}
\caption{The versions of the averaging metric against each comparator, combined over the ten readers by random-effects meta-analysis: the difference with its 95\% Wald interval, positive favouring the averaging metric ($\Delta\tau$, or the comparator's regret minus the averaging metric's, in points). S and I mark a superior or inferior verdict (Holm over the nine comparators, one-sided 0.025, margins 0.05 in $\tau$ and 0.5 points), and $\cdot$ neither. \ddag\ marks a verdict that is not robust: without Holm, or on the HKSJ, equal-weight or correlation-robust interval, it reads differently (52 of 81 are robust). S/I/n counts the readers whose own comparison is superior (Holm over the nine comparators, as above), inferior (a 95\% interval below zero and a difference beyond the margin, without Holm) or neither. UDCG and UDCG$\theta$ use the abstention probabilities under UDCG's released prompt, re-derived after the results; Table~\ref{tab:appb-udcg-prompt} gives their rows under our first wording.}
\label{tab:appb-pooled}
\end{table*}

\begin{table*}[t]
\centering
\scriptsize
\setlength{\tabcolsep}{3pt}
\begin{tabular}{@{}ll rc rc@{}}
\toprule
 & & \multicolumn{2}{c}{Our first wording} & \multicolumn{2}{c}{UDCG's prompt} \\
\cmidrule(lr){3-4}\cmidrule(l){5-6}
Version & Comparator & Difference [95\% CI] & & Difference [95\% CI] & \\
\midrule
\multicolumn{6}{@{}l}{\textit{Kendall's $\tau$ at $k=5$}} \\
\midrule
$\mathrm{Avg}_{\text{cont}}$ & UDCG & $+$0.07 [$+$0.02, $+$0.12] & S\ddag & $+$0.06 [$+$0.01, $+$0.11] & $\cdot$\ddag \\
$\mathrm{Avg}_{\text{cont}}$ & UDCG$\theta$ & $+$0.06 [$+$0.01, $+$0.11] & $\cdot$\ddag & $+$0.07 [$+$0.02, $+$0.11] & S\ddag \\
$\mathrm{Avg}_{\text{judge}}$ & UDCG & $+$0.02 [$-$0.01, $+$0.05] & $\cdot$\ddag & $+$0.02 [$-$0.03, $+$0.07] & $\cdot$ \\
$\mathrm{Avg}_{\text{judge}}$ & UDCG$\theta$ & $+$0.02 [$-$0.03, $+$0.06] & $\cdot$ & $+$0.02 [$-$0.01, $+$0.06] & $\cdot$ \\
$\mathrm{Avg}_{\text{own}}$ & UDCG & $+$0.07 [$-$0.02, $+$0.15] & $\cdot$ & $+$0.05 [$-$0.03, $+$0.14] & $\cdot$ \\
$\mathrm{Avg}_{\text{own}}$ & UDCG$\theta$ & $+$0.05 [$-$0.04, $+$0.14] & $\cdot$ & $+$0.06 [$-$0.03, $+$0.14] & $\cdot$ \\
\midrule
\multicolumn{6}{@{}l}{\textit{Kendall's $\tau$ at $k=20$}} \\
\midrule
$\mathrm{Avg}_{\text{cont}}$ & UDCG & $+$0.12 [$+$0.04, $+$0.21] & S\ddag & $+$0.08 [$+$0.00, $+$0.15] & $\cdot$\ddag \\
$\mathrm{Avg}_{\text{cont}}$ & UDCG$\theta$ & $+$0.01 [$-$0.06, $+$0.07] & $\cdot$ & $+$0.02 [$-$0.05, $+$0.08] & $\cdot$ \\
$\mathrm{Avg}_{\text{judge}}$ & UDCG & $+$0.14 [$-$0.00, $+$0.27] & $\cdot$ & $+$0.09 [$-$0.03, $+$0.22] & $\cdot$ \\
$\mathrm{Avg}_{\text{judge}}$ & UDCG$\theta$ & $-$0.00 [$-$0.13, $+$0.13] & $\cdot$ & $+$0.00 [$-$0.12, $+$0.12] & $\cdot$ \\
$\mathrm{Avg}_{\text{own}}$ & UDCG & $-$0.34 [$-$0.66, $-$0.01] & $\cdot$\ddag & $-$0.39 [$-$0.72, $-$0.06] & I\ddag \\
$\mathrm{Avg}_{\text{own}}$ & UDCG$\theta$ & $-$0.50 [$-$0.84, $-$0.16] & I\ddag & $-$0.49 [$-$0.82, $-$0.16] & I\ddag \\
\midrule
\multicolumn{6}{@{}l}{\textit{Regret (points)}} \\
\midrule
$\mathrm{Avg}_{\text{cont}}$ & UDCG & $+$4.65 [$+$2.44, $+$6.86] & S & $+$4.65 [$+$2.44, $+$6.86] & S \\
$\mathrm{Avg}_{\text{cont}}$ & UDCG$\theta$ & $-$4.44 [$-$6.02, $-$2.85] & I & $-$4.38 [$-$5.99, $-$2.78] & I \\
$\mathrm{Avg}_{\text{judge}}$ & UDCG & $+$6.53 [$+$3.75, $+$9.31] & S & $+$6.53 [$+$3.75, $+$9.31] & S \\
$\mathrm{Avg}_{\text{judge}}$ & UDCG$\theta$ & $-$2.46 [$-$3.26, $-$1.66] & I & $-$2.38 [$-$3.16, $-$1.60] & I \\
$\mathrm{Avg}_{\text{own}}$ & UDCG & $+$8.08 [$+$5.79, $+$10.36] & S & $+$8.08 [$+$5.79, $+$10.36] & S \\
$\mathrm{Avg}_{\text{own}}$ & UDCG$\theta$ & $-$1.08 [$-$1.90, $-$0.26] & $\cdot$\ddag & $-$1.04 [$-$1.80, $-$0.28] & $\cdot$\ddag \\
\midrule
\multicolumn{6}{@{}l}{\textit{Mean Kendall's $\tau$ over the ten readers at $k=1$, 2, 3, 5, 10, 20}} \\
\midrule
\multicolumn{2}{@{}l}{UDCG} & \multicolumn{2}{l}{0.57, 0.74, 0.79, 0.78, 0.74, 0.49} & \multicolumn{2}{l}{0.60, 0.75, 0.79, 0.79, 0.74, 0.53} \\
\multicolumn{2}{@{}l}{UDCG$\theta$} & \multicolumn{2}{l}{0.57, 0.74, 0.78, 0.79, 0.76, 0.64} & \multicolumn{2}{l}{0.62, 0.76, 0.78, 0.79, 0.75, 0.63} \\
\bottomrule
\end{tabular}
\caption{UDCG and UDCG$\theta$ under two abstention prompts: our first wording, a shorter version of UDCG's instruction under which the labels were first produced, and UDCG's released prompt, under which the abstention probabilities were derived again after the results. Difference: the averaging metric minus the comparator, combined over the ten readers, with verdicts and \ddag\ as in Table~\ref{tab:appb-pooled}. Every other metric's per-reader values, and every other verdict, are the same under both prompts; combined again under UDCG's prompt, six regret differences of other comparators move by at most 0.03, and Table~\ref{tab:appb-pooled} gives them as first computed. Besides the prompt, the two runs differ only in the GPU and number format assigned to some readers' runs (Qwen2.5-3B ran on an A40 in bf16, then on a Quadro RTX 6000 in fp16). The other tables give the values under UDCG's prompt.}
\label{tab:appb-udcg-prompt}
\end{table*}

\paragraph{What the combined comparisons show.}
At a fixed $k$, hit rate@5 orders the systems better than the averaging metric on containment or judge labels, by 0.07 and 0.09 in $\tau$.
Both verdicts are inferior under Holm but not robust: their correlation-robust intervals, [$-$0.28, $+$0.11] and [$-$0.30, $+$0.08], include zero.
Against precision@$k$, the combined differences favour the averaging metric on containment and judge labels, by 0.02 to 0.06 in $\tau$, without meeting the rule for superiority, and their 95\% intervals reach 0.10 at $k=5$ and 0.14 at $k=20$.
So when \S\ref{sec:fixed-depth} reads relevance labels as enough to rank systems, ``enough'' means, for precision, that it was not beaten, not that it was shown equal: gains of that size are not excluded.
The averaging metric's superior verdicts at a fixed $k$ are over Kawada and Kellis's law written as a metric and, for the containment version at $k=5$, over UDCG$\theta$; none is robust. Against UDCG the containment version's intervals stay above zero at $k=5$ and $k=20$, but neither difference is resolved after Holm, where with our first wording of the abstention prompt both were superior (Table~\ref{tab:appb-udcg-prompt}). At $k=20$, for example, the correlation-robust interval for the containment version against Kawada and Kellis's law is [$-$0.05, $+$1.19].

In choosing $k$, a metric does well if it can stop at a long list.
On the held-out lists, the mean accuracy over the eight systems rises at every step from 0 to 20 passages for all ten readers; per reader and system, the best $k$ is 20 in 64 of the 80 cells, 10 in 14 and 5 in 2, and stopping at 20 costs at most 0.87 points.
Precision@$k$, eRAG (mean) and UDCG average a per-passage score over the $k$ passages, with no term for what the reader knows without them; since the systems rank first the passages most likely to be relevant, that average is highest at $k=1$, and all three stop at one passage for every system and reader.
Every version of the averaging metric is superior to them, with 4.6, 6.5 and 8.1 points less regret on containment, judge and own labels, robustly for all three.
nDCG@$k$, which enters no test, also stops at one passage, and the averaging metric's regret is lower than nDCG@$k$'s on average over the ten readers: 5.06, 2.95 and 1.39 points on containment, judge and own labels, against 9.48; reader by reader, the containment version's is higher in Mistral-7B (8.90 against 8.70) and phi-4 (12.67 against 7.32), and the judge version's in phi-4 (7.71 against 7.32).
Combined across readers, the metrics that can stop at a long list choose $k$ better: every version is inferior to hit rate@$k$ and eRAG (max), robustly on containment and judge labels, and the containment and judge versions are also inferior to UDCG$\theta$ and to the logistic curve, the judge version to the logistic curve not robustly (its regret is the lower of the two in five of the ten readers); on own labels that comparison is not resolved.
Recall@$k$, which enters no test, picks the same $k$ as hit rate@$k$.

\phantomsection
\section{The reader's own labels on a single scale}\phantomsection\label{app:eval-single-scale}

On the reader's own labels, the averaging metric's ranking at $k=20$ collapses in six of the seven readers up to 14B: its $\tau$ lies between $-$0.21 and 0.14, against 0.57 to 0.79 on containment (Table~\ref{tab:appb-per-reader}).
The cause is two scales mixed in one list.
Own log-odds were scored only for passages in some system's top 10.
Every other passage of a top-20 list takes, instead, the logit of its judged greedy answer, smoothed toward the reader's mean correctness on passages of the same containment class.
Scored passages without the answer average $-$7.4 to $-$10.3 logits, depending on the reader, while these substitutes lie between $-$2.7 and $+$3.1.
At $k=20$, 45\% of the passages in the training questions' lists carry a substitute, so a list scores higher the more unscored irrelevant passages it holds.
Readers above 14B have no scored own log-odds, so their own labels are all substitutes and on one scale.

The single-scale version keeps the frozen constants and changes one thing: a passage without a scored value takes the mean scored log-odds of the same reader's passages in its containment class, computed on the training questions.
Nothing is refitted and no held-out quantity enters it.
It was added after the held-out lists of Qwen2.5-3B, Qwen2.5-7B and Llama-3.1-8B had been read, so for these three readers it is post hoc.
The collapse is read as coming from the scale mix for a reader if the single-scale $\tau$ at $k=20$ is positive and within 0.2 of the better of containment and judge labels.

\begin{table}[t]
\centering
\scriptsize
\setlength{\tabcolsep}{2.1pt}
\begin{tabular}{@{}lrrrrrr@{}}
\toprule
 & \multicolumn{4}{c}{$\tau$ at $k=20$} & \multicolumn{2}{c}{Regret, own} \\
\cmidrule(lr){2-5}\cmidrule(l){6-7}
 & & & \multicolumn{2}{c}{Own labels} & & \\
\cmidrule(lr){4-5}
Reader & Cont. & Judge & 2 scales & 1 scale & 2 scales & 1 scale \\
\midrule
Qwen2.5-1.5B & 0.57 & 0.71 & $-$0.07 & 0.64 & 0.20 & 4.73 \\
Mistral-7B & 0.64 & 0.64 & $-$0.07 & 0.50 & 0.25 & 9.21 \\
Qwen2.5-14B & 0.71 & 0.79 & $-$0.21 & 0.79 & 0.00 & 4.68 \\
phi-4 & 0.40 & 0.18 & 0.25 & 0.18 & 0.09 & 0.47 \\
\addlinespace[2pt]
Qwen2.5-3B & 0.71 & 0.79 & 0.14 & 0.64 & 1.23 & 3.89 \\
Qwen2.5-7B & 0.79 & 0.79 & $-$0.14 & 0.57 & 0.00 & 3.80 \\
Llama-3.1-8B & 0.71 & 0.50 & $-$0.21 & 0.64 & 0.11 & 1.42 \\
\bottomrule
\end{tabular}
\caption{The averaging metric on the reader's own labels with one scale beside the original version with two, for the seven readers up to 14B, whose own labels mix the two; Cont.\ and Judge are the averaging metric on containment and judge labels. For the three readers below the space, the single-scale version was added after their held-out lists had been read. Regret in points.}
\label{tab:appb-single-scale}
\end{table}

Table~\ref{tab:appb-single-scale} gives the result.
Of the other four readers up to 14B, the single scale restores the ranking in three: Qwen2.5-1.5B, Mistral-7B and Qwen2.5-14B, with $\tau$ at 0.64, 0.50 and 0.79.
phi-4 lies just outside the band, at 0.18 against 0.40, and its own-label version had not collapsed (0.25).
Post hoc, the single scale restores Qwen2.5-3B and Llama-3.1-8B and leaves Qwen2.5-7B just outside the band (0.57 against 0.79).

The single scale also raises the own-label version's regret in all seven readers: from 0.0--1.2 points to 1.4--9.2 in the six readers other than phi-4, and from 0.09 to 0.47 in phi-4.
Its near-zero regret therefore came partly from the scale mix.
Combined across the ten readers, with the original version for the three above 14B, the single-scale version is inferior at $k=20$ only to hit rate@$k$, eRAG (max) and adding, none of them robustly.
In choosing $k$ it is superior to precision@$k$, eRAG (mean) and UDCG (by 5.5 points) and to Kawada and Kellis's law (3.8), and inferior to hit rate@$k$ and eRAG (max) ($-$3.86), to UDCG$\theta$ ($-$3.60) and to the logistic curve ($-$3.25), all robustly.

\phantomsection
\section{The replication on UDCG's released data}\phantomsection\label{app:eval-udcg}

This section gives the protocol of the replication in \S\ref{sec:fixed-depth}, how it departs from the original, and its full results.

\paragraph{Data and readers.}
UDCG's release holds 1,000 questions from each of NQ, TriviaQA and PopQA \citep{mallen-etal-2023-trust}, each with 25 retrieved passages, a relevance label per passage, and each reader's abstention probability per passage, from which UDCG's utility is computed \citep{trappolini-etal-2026-redefining}.
We use the three readers the release shares with ours: Qwen2.5-7B, Llama-3.1-8B and Mistral-7B.
The primary question set drops the release's questions that are also among our questions outside the held-out test set, since those fixed or could have fixed the averaging metric's constants: 195 NQ questions, 203 TriviaQA questions and 1 PopQA question.
That leaves 805, 797 and 999.
All 3,000 questions form a secondary set.
The averaging metric uses each reader's frozen constants, with nothing refitted.

\paragraph{Contexts and outcomes.}
As in UDCG's protocol, each question gets ten contexts of five passages drawn from its 25: five hold at least one relevant passage and five hold none.
The contexts are drawn uniformly within each type, are distinct, and use one seed per question.
A question without a relevant passage, or with fewer than six irrelevant ones, cannot be balanced; it leaves the protocol and is counted (104 NQ, 87 TriviaQA and 244 PopQA questions of the 1,000 each).
Each context runs under two prompts, with greedy decoding and at most 24 new tokens.
The first is UDCG's: its system text and its layout for one passage are verbatim from the release (commit \texttt{daeee3b}), and since the release formats one passage only, five passages follow the original paper's Figure~4, a line \texttt{Documents:} and then one passage per line.
The second is our deployment prompt.
Under UDCG's prompt an answer takes one of three outcome levels.
It is correct (2) when it is graded correct and the context holds a relevant passage, and abstains (1) when its first line begins with NO-RESPONSE or one of the grader's abstention phrases.
Otherwise it is wrong (0), including a correct answer from a context without a relevant passage, which the original calls partially correct.
Under the deployment prompt the outcome is correct or not.

\paragraph{The statistic.}
Within a question, we take the Spearman correlation between a metric's scores of the ten contexts and their outcome levels, with average ranks for ties.
A question whose outcomes do not vary, or whose scores under a metric do not, has no correlation for that metric; it is excluded from that metric's mean and counted.
A cell (metric, reader, dataset, prompt) takes the mean correlation over the test questions that have one, so two metrics' means can run over different questions.
Comparisons resample the test questions 2,000 times, with one resample shared by all metrics, and compare the two means in each resample, each over its own questions.
Holm runs over each reader's twelve comparisons: three datasets, and the averaging metric on containment and on own labels, each against UDCG and UDCG$\theta$.
The averaging metric on containment has a correlation for fewer questions than UDCG and UDCG$\theta$ in every cell, since its scores are more often the same for all ten contexts.
Leaving those questions out, rather than counting them as ranking nothing, favours it in these comparisons; recomputed after the results on the questions that both metrics share, 3 of the 108 verdicts change and none reverses (two in Table~\ref{tab:appb-udcg-rho}, the third under the reading of ``Robustness checks'' below).
The metrics are UDCG (training-free, $\gamma=1/3$, from the released utilities); UDCG$\theta$; the averaging metric on containment; and the averaging metric on the reader's own log-odds, scored here for all 25 passages and so on one scale.
UDCG$\theta$ is a pairwise linear hinge-loss SVM over the contexts of a question, trained on a seeded half of NQ's primary questions (402) and tested on the other half and on all of TriviaQA and PopQA.
Its regularisation constant is chosen from $\{0.001,0.01,0.1,1\}$ by five-fold cross-validation within the training half.
The averaging metric on the release's relevance labels (with the containment constants) and precision@5 on containment are reported without a test; nDCG@5 on those labels, with the ideal taken over all relevant passages among the 25, enters a secondary comparison with UDCG, reported without Holm.
Every metric is evaluated on UDCG$\theta$'s test questions, 403 NQ, 797 TriviaQA and 999 PopQA questions, of which its mean covers those that could be balanced and have a correlation for it.

\paragraph{How the replication departs from the original.}
It departs in five ways.
The grader is our scorer, with the Qwen2.5-14B-Instruct judge on rejected answers, not Gemini 2.0 Flash.
The answers are our own generations, with at most 24 new tokens.
The layout of UDCG's prompt for five passages is ours, built from the original paper's Figure~4.
Passages sit in released rank order inside a context, and ties in the correlation take average ranks; the original states neither.
Beside these, UDCG$\theta$'s regularisation is chosen by cross-validation, where the original used SVMrank's defaults, so that the comparator is not handicapped.

\begin{table*}[t]
\centering
\scriptsize
\setlength{\tabcolsep}{3.4pt}
\begin{tabular}{@{}llrrrrrrrrr@{}}
\toprule
Reader & Dataset & $n$ & UDCG & UDCG$\theta$ & $\mathrm{Avg}_{\text{cont}}$ & $\mathrm{Avg}_{\text{own}}$ & $\mathrm{Avg}_{\text{rel}}$ & nDCG@5 & prec.@5 & nDCG@5 $-$ UDCG [95\% CI] \\
\midrule
\multicolumn{11}{@{}l}{\textit{UDCG's prompt; correct $>$ abstain $>$ wrong}} \\
\midrule
Qwen2.5-7B & NQ & 403 & 0.571 & 0.570 & 0.468$^{-\,-}$ & 0.421$^{-\,-}$ & 0.596 & 0.597 & 0.458 & $+$0.026 [$+$0.006, $+$0.046] \\
Qwen2.5-7B & TriviaQA & 797 & 0.708 & 0.704 & 0.541$^{-\,-}$ & 0.460$^{-\,-}$ & 0.732 & 0.731 & 0.529 & $+$0.024 [$+$0.014, $+$0.034] \\
Qwen2.5-7B & PopQA & 999 & 0.562 & 0.573 & 0.500$^{-\,-}$ & 0.472$^{-\,-}$ & 0.593 & 0.593 & 0.471 & $+$0.031 [$+$0.020, $+$0.043] \\
Llama-3.1-8B & NQ & 403 & 0.629 & 0.638 & 0.517$^{-\,-}$ & 0.320$^{-\,-}$ & 0.659 & 0.660 & 0.516 & $+$0.031 [$+$0.018, $+$0.046] \\
Llama-3.1-8B & TriviaQA & 797 & 0.738 & 0.740 & 0.573$^{-\,-}$ & 0.048$^{-\,-}$ & 0.780 & 0.779 & 0.559 & $+$0.041 [$+$0.034, $+$0.049] \\
Llama-3.1-8B & PopQA & 999 & 0.637 & 0.650 & 0.572$^{-\,-}$ & 0.420$^{-\,-}$ & 0.678 & 0.679 & 0.550 & $+$0.041 [$+$0.030, $+$0.052] \\
Mistral-7B & NQ & 403 & 0.670 & 0.675 & 0.561$^{-\,-}$ & 0.469$^{-\,-}$ & 0.711 & 0.711 & 0.559 & $+$0.041 [$+$0.029, $+$0.054] \\
Mistral-7B & TriviaQA & 797 & 0.757 & 0.755 & 0.583$^{-\,-}$ & 0.408$^{-\,-}$ & 0.803 & 0.803 & 0.565 & $+$0.046 [$+$0.039, $+$0.053] \\
Mistral-7B & PopQA & 999 & 0.551 & 0.564 & 0.484$^{-\,-}$ & 0.427$^{-\,-}$ & 0.600 & 0.600 & 0.457 & $+$0.049 [$+$0.038, $+$0.060] \\
\midrule
\multicolumn{11}{@{}l}{\textit{Deployment prompt; correct $>$ wrong}} \\
\midrule
Qwen2.5-7B & NQ & 403 & 0.537 & 0.551 & 0.585$^{+\,\cdot}$$^{\dagger}$ & 0.562$^{\cdot\,\cdot}$ & 0.621 & 0.622 & 0.587 & $+$0.085 [$+$0.064, $+$0.106] \\
Qwen2.5-7B & TriviaQA & 797 & 0.499 & 0.507 & 0.554$^{+\,+}$ & 0.565$^{+\,+}$ & 0.570 & 0.570 & 0.552 & $+$0.072 [$+$0.057, $+$0.087] \\
Qwen2.5-7B & PopQA & 999 & 0.628 & 0.645 & 0.652$^{\cdot\,\cdot}$ & 0.685$^{+\,+}$ & 0.715 & 0.715 & 0.634 & $+$0.087 [$+$0.074, $+$0.099] \\
Llama-3.1-8B & NQ & 403 & 0.505 & 0.543 & 0.527$^{\cdot\,\cdot}$ & 0.400$^{-\,-}$ & 0.569 & 0.569 & 0.530 & $+$0.064 [$+$0.047, $+$0.083] \\
Llama-3.1-8B & TriviaQA & 797 & 0.452 & 0.498 & 0.520$^{+\,\cdot}$ & 0.304$^{-\,-}$ & 0.530 & 0.530 & 0.518 & $+$0.078 [$+$0.064, $+$0.092] \\
Llama-3.1-8B & PopQA & 999 & 0.620 & 0.645 & 0.652$^{+\,\cdot}$ & 0.595$^{\cdot\,-}$ & 0.710 & 0.710 & 0.634 & $+$0.090 [$+$0.080, $+$0.101] \\
Mistral-7B & NQ & 403 & 0.515 & 0.548 & 0.540$^{\cdot\,\cdot}$ & 0.507$^{\cdot\,\cdot}$$^{\dagger}$ & 0.576 & 0.577 & 0.541 & $+$0.061 [$+$0.046, $+$0.077] \\
Mistral-7B & TriviaQA & 797 & 0.480 & 0.535 & 0.520$^{+\,\cdot}$ & 0.474$^{\cdot\,-}$ & 0.552 & 0.552 & 0.520 & $+$0.072 [$+$0.059, $+$0.085] \\
Mistral-7B & PopQA & 999 & 0.609 & 0.640 & 0.645$^{+\,\cdot}$ & 0.621$^{\cdot\,\cdot}$ & 0.700 & 0.700 & 0.623 & $+$0.091 [$+$0.080, $+$0.103] \\
\bottomrule
\end{tabular}
\caption{Within-question agreement on UDCG's released data: the mean over test questions of the Spearman correlation between a metric's scores of a question's ten 5-passage contexts and the reader's outcome on them. $n$ is the number of test questions; each mean runs over those that could be balanced and on which that metric's scores and the outcomes vary, a subset that differs by metric. Superscripts on the averaging metric give its verdict against UDCG and against UDCG$\theta$ ($+$ superior, $-$ inferior, $\cdot$ neither; Holm over each reader's twelve comparisons). $\mathrm{Avg}_{\text{rel}}$ is the averaging metric on the release's relevance labels, and prec.@5 is precision@5 on containment. Recomputed on the questions both metrics share, after the results, the verdicts marked $^{\dagger}$ change: Qwen2.5-7B on NQ, containment against UDCG (from superior to neither); Mistral-7B on NQ, own labels against UDCG$\theta$ (from neither to inferior); every other verdict is unchanged.}
\label{tab:appb-udcg-rho}
\end{table*}

\paragraph{Results.}
Table~\ref{tab:appb-udcg-rho} gives every cell.
Under UDCG's prompt, nDCG@5 on the release's relevance labels exceeds UDCG in all nine cells, by 0.024 to 0.049, and every 95\% interval excludes zero.
The averaging metric over the same labels differs from nDCG@5 by at most 0.0012.
The averaging metric on containment or on own labels is inferior to both UDCG and UDCG$\theta$ in all nine cells, also on the questions both metrics share.
Under the deployment prompt, the averaging metric on containment is superior to UDCG in six cells, five on the questions both metrics share, and to UDCG$\theta$ in one, with the other cells not resolved.
On own labels it is superior to either comparator in two cells, and inferior to UDCG in two and to UDCG$\theta$ in four, five on the shared questions.

\paragraph{Robustness checks.}
When a correct answer from a context without a relevant passage counts as correct, nDCG@5's lead over UDCG grows to 0.035--0.066 and excludes zero in all nine cells.
Under that reading, the averaging metric on containment is no longer inferior to UDCG or UDCG$\theta$ in any cell, except to UDCG$\theta$ in one cell on the questions both metrics share (Qwen2.5-7B on PopQA).
The own-label version stays inferior to UDCG in five cells and to UDCG$\theta$ in six.
On all 3,000 questions, nDCG@5's lead is 0.020--0.049 and excludes zero in all nine cells, and every verdict under UDCG's prompt is unchanged.

\paragraph{The released utilities.}
Our own first-token probabilities of NO-RESPONSE under UDCG's prompt reproduce the released ones: Spearman correlation 0.86--0.96 per reader and dataset, mean absolute difference 0.05--0.09, and means within 0.03.
Ours come from the inference engine's top 20 log-probabilities, with 0 when the token falls outside them, while the release used the full softmax.
The metrics use the released values.

\begin{table*}[t]
\centering
\scriptsize
\setlength{\tabcolsep}{3.3pt}
\begin{tabular}{@{}llrrrrrrrccccc@{}}
\toprule
 & & \multicolumn{7}{c}{End-to-end accuracy (\%) at $k$} & \multicolumn{5}{c}{$k$ picked / regret (points)} \\
\cmidrule(lr){3-9}\cmidrule(l){10-14}
Reader & Dataset & 0 & 1 & 2 & 3 & 5 & 10 & 20 & UDCG, prec. & $\mathrm{Avg}_{\text{cont}}$ & $\mathrm{Avg}_{\text{own}}$ & $\mathrm{Avg}_{\text{rel}}$ & nDCG@$k$ \\
\midrule
Qwen2.5-7B & NQ & 28.3 & 51.9 & 54.1 & 57.1 & 60.3 & \textbf{63.0} & 61.5 & 1 / 11.2 & 5 / 2.7 & 3 / 6.0 & 5 / 2.7 & 20 / 1.5 \\
Qwen2.5-7B & TriviaQA & 61.9 & 75.4 & 82.6 & 83.2 & 84.3 & 86.6 & \textbf{86.8} & 1 / 11.4 & 5 / 2.5 & 2 / 4.3 & 3 / 3.6 & 20 / 0.0 \\
Qwen2.5-7B & PopQA & 20.0 & 47.9 & 53.0 & 53.3 & \textbf{53.7} & 53.3 & 53.4 & 1 / 5.7 & 2 / 0.7 & 3 / 0.4 & 2 / 0.7 & 20 / 0.3 \\
Llama-3.1-8B & NQ & 42.4 & 55.1 & 58.3 & 60.0 & 64.3 & 65.3 & \textbf{66.3} & 1 / 11.2 & 1 / 11.2 & 5 / 2.0 & 1 / 11.2 & 20 / 0.0 \\
Llama-3.1-8B & TriviaQA & 75.2 & 81.9 & 83.3 & 84.7 & 85.9 & 88.1 & \textbf{90.2} & 1 / 8.3 & 1 / 8.3 & 5 / 4.3 & 1 / 8.3 & 20 / 0.0 \\
Llama-3.1-8B & PopQA & 27.7 & 48.4 & 55.4 & 55.0 & 55.6 & \textbf{57.3} & 54.3 & 1 / 8.8 & 1 / 8.8 & 1 / 8.8 & 1 / 8.8 & 20 / 3.0 \\
Mistral-7B & NQ & 43.7 & 54.8 & 57.8 & 60.0 & 62.8 & 64.0 & \textbf{66.0} & 1 / 11.2 & 3 / 6.0 & 1 / 11.2 & 3 / 6.0 & 20 / 0.0 \\
Mistral-7B & TriviaQA & 75.5 & 81.8 & 84.4 & 85.6 & 86.1 & 88.0 & \textbf{88.7} & 1 / 6.9 & 1 / 6.9 & 0 / 13.2 & 0 / 13.2 & 20 / 0.0 \\
Mistral-7B & PopQA & 28.7 & 49.1 & 55.1 & 54.9 & \textbf{55.5} & 54.5 & 54.4 & 1 / 6.3 & 1 / 6.3 & 1 / 6.3 & 1 / 6.3 & 20 / 1.1 \\
\bottomrule
\end{tabular}
\caption{The sweep over $k$ on UDCG's released data under the deployment prompt, passages in released order, on the test questions. Each metric picks the $k$ with its highest mean score (ties to the smaller $k$); its regret is the accuracy at the best $k$ (bold) minus at its pick. UDCG and precision@$k$ pick alike.}
\label{tab:appb-udcg-sweep}
\end{table*}

\paragraph{The sweep over $k$.}
Under the deployment prompt, each reader also answers the top $k$ of the 25 passages in released order, $k\in\{0,1,2,3,5,10,20\}$, on the test questions (Table~\ref{tab:appb-udcg-sweep}).
UDCG$\theta$ is left out: here, as in the original, it is trained for one $k$, five passages, so its scores are not comparable across values of $k$.
Accuracy rises to $k=20$ on TriviaQA for all three readers, and on NQ for Llama-3.1-8B and Mistral-7B.
For Qwen2.5-7B on NQ it peaks at $k=10$, 1.5 points above $k=20$.
On PopQA it flattens or turns down after 5 to 10 passages; Llama-3.1-8B, for one, answers 57.3\% correctly at $k=10$ and 54.3\% at $k=20$.
UDCG and precision@$k$ always pick $k=1$, with regret 5.7 to 11.4 points.
The averaging metric picks 1 to 5 passages on containment (regret 0.7 to 11.2), 0 to 5 on own labels (0.4 to 13.2) and 0 to 5 on the release's relevance labels (0.7 to 13.2), while nDCG@$k$ always picks 20 (0.0 to 3.0).
Where accuracy turns down, on PopQA, the averaging metric still stops too early for Llama-3.1-8B and Mistral-7B, with regret 8.8 and 6.3 points against nDCG@$k$'s 3.0 and 1.1.

\phantomsection
\section{Lists taken to 100 passages}\phantomsection\label{app:eval-depth}

This section gives the design of the lists of \S\ref{sec:depth-composition} and the tests of \S\ref{sec:depth-falls}; the coverage, repeat-run and answer-length checks; the full results with the first answers, cut at 24 new tokens; the composition test of \S\ref{sec:depth-composition}, added after the training questions' longer lists had shown the pattern; and the results with every held-out answer regenerated with room to finish, which \S\ref{sec:depth-composition} and \S\ref{sec:depth-falls} report.
It ends with the two readers taken to 100 passages after the results.

\paragraph{Readers and lists.}
The lists to 100 passages were built for three readers first, Qwen2.5-3B, 7B and 14B.
When these lists were set up, six readers had fitted constants; of them, these are the three whose judge-label version does not already stop at 10 passages or fewer.
After the results the same lists were built for Qwen2.5-32B and 72B, the two Qwen readers above 14B.
The eight systems' lists were cut at 30, 50 and 100 passages on the training and held-out questions, with the deployment prompt and greedy decoding.
Every $k$ up to 20 was generated again under the same settings (the repeat run), so that the statistics of the lists to 100 passages use their own answers at every $k$.
Every passage in the union of the top-100 lists received a containment label, a judge label, and the reader's greedy answer and abstention probability.
Own log-odds were not extended, so the own-label version, adding and Kawada and Kellis's law stay at $k\le20$.
The first three readers' jobs ran on one pinned GPU and data type, an NVIDIA A100 80GB PCIe in bfloat16, with prompts of up to 24,576 tokens (the longest held 21,362) and at most 24 new tokens (64 in the regeneration below).
Qwen2.5-32B and 72B answered with room for 64 tokens from the start; Qwen2.5-32B's jobs ran on NVIDIA A40 cards, and Qwen2.5-72B's answers on A100s and its passage labels on A40s, all in bfloat16.
Beyond rank 20 the averaging metric's frozen position weights are evaluated without refitting.
On containment they give rank 21 a weight of 0.01 to 0.04 and rank 50 none, so that version is flat beyond 20 by construction.
UDCG$\theta$ and the logistic curve have 20 positions, so they cannot pick a $k$ beyond 20.

\paragraph{The test on the training questions.}
One test per reader on all 600 training questions asked whether accuracy falls as $k$ grows.
Accuracy at 20 passages minus at 100, averaged over the eight systems, had to be at least 1.0 point, with the lower bound of its paired-bootstrap one-sided 90\% interval above zero (2,000 resamples).
The test has three outcomes.
If a reader passes, it forms the primary family, in which the averaging metric on judge labels is tested for superiority.
A reader that fails while another passes is reported as showing no system-mean drop of 1.0 point up to 100 passages, and is tested for non-inferiority.
If no reader passes, each reader's drop is reported only as an upper bound, and no claim about choosing $k$ is made.
At a true drop of zero the test passes about 8\% of the time per reader, so a pass selects a reader, and the held-out drop is the evidence.

\paragraph{Comparisons and their readings.}
On the held-out questions, regret on the grid $\{0,1,2,3,5,10,20,30,50,100\}$ is compared through $\Delta$, the comparator's regret minus that of the averaging metric on judge labels, so that a positive $\Delta$ favours the averaging metric.
A paired bootstrap over questions gives the intervals, 2,000 resamples shared by all metrics and readers.
The comparators are hit rate@$k$, recall@$k$ and eRAG (max), which never fall as $k$ grows.
Superior means a Holm-adjusted one-sided $p$ below 0.025 and $\Delta\ge0.5$ points, and inferior is the mirror.
Test (a) asks for superiority to all three; test (b), run only if (a) holds, asks for superiority to a fixed $k$ of 20 at one-sided 0.025.
The readings are assigned in order.
The reading is adverse if the averaging metric is inferior to any of the three or to a fixed $k$ of 20, and the claim about choosing $k$ is then dropped for that reader.
A win with (a) alone is read as avoiding the longest list where accuracy falls, as a fixed $k$ of 20 does; a win with (a) and (b) as choosing $k$ per system better than a fixed $k$.
Anything else is not resolved, and no tie or equivalence is asserted.
For a reader that failed the test on the training questions, non-inferior means that against each of the three the lower 95\% bound of $\Delta$ is at least $-$0.5 points.
Every reading states the held-out drop from 20 to 100 passages with its interval, and the drop counts as replicated when the lower bound is above zero.
No gain may be attributed to the closed-book term, which holds 2.5\% to 8\% of the weight at 20 passages.
The containment version is reported without a claim, since its choice is fixed by construction.
Two reference rules enter the same bootstrap: fixed\textsubscript{20} picks 20 passages for every system, and fixed\textsubscript{train} picks, for every system, the $k$ that maximises the training questions' mean accuracy, recorded with the test's outcome (10, 50 and 30 passages for the first three readers, 100 for Qwen2.5-32B and 72B).

\paragraph{Two refits.}
After the test on the training questions, two sets of weights were refitted on the training questions' longer lists; no other constant was.
UDCG$\theta$ was refitted with 100 positions per relevance class by the same fitter ($C=1$, at most 200 pairs per question).
With the utilities under UDCG's prompt the solver stopped at its cap of 200,000 iterations without meeting its tolerance for the first three readers and converged for Qwen2.5-32B and 72B (under our first wording it stopped for Qwen2.5-3B, 7B and 32B); where it stopped, its last iterate was used, with the fitter's settings unchanged and no further refit.
The judge-label version's position weights $(\phi,\rho)$ were refitted by the same likelihood to 100 passages, with the other constants held; they moved from (0.60, 0.29), (0.40, 0.54) and (0.32, 0.86) to (0.34, 0.63), (0.26, 0.61) and (0.20, 0.88).
For Qwen2.5-32B and 72B they moved from (0, 0.93) and (0, 0.96) to (0.11, 0.86) and (0.14, 0.91).
Fitted again after the results on training answers regenerated with room to finish, the first three readers' weights barely move, to (0.32, 0.66), (0.24, 0.64) and (0.20, 0.89), and every held-out verdict stays the same.

\paragraph{Coverage, repeat-run and answer-length checks.}
Every question, system and $k$ has an answer (159,651 contexts per reader), and every listed passage (382,081 per reader) has its containment label, judge label, greedy answer and abstention probability.
Every answer the scorer rejects has a verdict from the judge, and every result came from the GPU and data type pinned for its reader.
The one held-out passage whose judge reply had not parsed (Appendix~\ref{app:eval-checks}) was graded again, and the reply parsed.
For the first three readers, the repeat run's answers up to 20 passages agree with the earlier ones on 98.9\% to 99.8\% of questions and systems per $k$ (99.0\% to 99.7\% on the training questions).
On the held-out questions the accuracy difference lies within 0.2 points, with every 95\% interval including zero.
On the training questions it lies within 0.5 points, and three intervals exclude zero, each with the repeat run's answers ahead: for Qwen2.5-3B at 20 passages by 0.29 points and for Qwen2.5-7B at 1 and 20 by 0.44 and 0.40, or by 0.25, 0.15 and 0.17 without the scoring gap of Appendix~\ref{app:eval-checks}.
The share of answers whose generation runs to the 24-token limit, counted by re-tokenising them, is at most 2.7\% up to 50 passages, and 3.7\%, 24.4\% and 12.2\% at 100 passages for Qwen2.5-3B, 7B and 14B (8.0\%, 36.2\% and 18.5\% on the training questions); counting only answers whose scored first line runs to the limit, as Table~\ref{tab:appb-answer-limit} does, the shares at 100 passages are 3.5\%, 23.1\% and 11.4\%.
For Qwen2.5-3B, whose accuracy falls, the drop on the training questions already clears the test at 50 passages (2.10 points, lower bound 1.12), where 2.0\% of answers reach the limit.

\begin{table*}[t]
\centering
\scriptsize
\setlength{\tabcolsep}{4pt}
\begin{tabular}{@{}lccc@{}}
\toprule
 & Qwen2.5-3B & Qwen2.5-7B & Qwen2.5-14B \\
\midrule
\multicolumn{4}{@{}l}{\textit{Training questions (600)}} \\
\midrule
Accuracy drop, 20 to 100 [90\% lower bound] & 2.65 [1.54] & 0.79 [$-$0.52] & $-$0.31 [$-$1.21] \\
Accuracy drop, 20 to 50 [90\% lower bound] & 2.10 [1.12] & $-$0.88 [$-$1.60] & $-$0.48 [$-$1.15] \\
Passed the test for a fall & yes & no & no \\
Best fixed $k$ (fixed\textsubscript{train}) & 10 & 50 & 30 \\
\midrule
\multicolumn{4}{@{}l}{\textit{Held-out test questions (2{,}187)}} \\
\midrule
Accuracy drop, 20 to 100 [95\% CI] & 2.80 [1.90, 3.66] & 0.57 [$-$0.20, 1.34] & 0.21 [$-$0.43, 0.89] \\
Accuracy drop, 20 to 50 [95\% CI] & 0.86 [0.19, 1.51] & $-$0.74 [$-$1.18, $-$0.29] & $-$0.19 [$-$0.62, 0.22] \\
\addlinespace[2pt]
\multicolumn{4}{@{}l}{Gain in regret, points [95\% CI]} \\
\quad $\mathrm{Avg}_{\text{judge}}$ over hit rate, recall, eRAG (max) & $+$2.75 [$+$1.79, $+$3.66] & $+$0.85 [$+$0.11, $+$1.62] & $+$0.49 [$-$0.23, $+$1.10] \\
\quad $\mathrm{Avg}_{\text{judge}}$ over fixed\textsubscript{20} & $-$0.05 [$-$0.50, $+$0.40] & $+$0.28 [$+$0.05, $+$0.50] & $+$0.28 [$-$0.04, $+$0.50] \\
\quad $\mathrm{Avg}_{\text{judge}}$ over fixed\textsubscript{train} & $+$0.29 [$+$0.04, $+$0.53] & $-$0.46 [$-$0.92, $+$0.03] & $+$0.05 [$-$0.30, $+$0.17] \\
\quad UDCG$\theta$ refitted to 100 over hit rate, recall, eRAG (max) & $+$2.46 [$+$1.49, $+$3.38] & $+$1.31 [$+$0.58, $+$2.00] & $+$0.40 [$-$0.12, $+$0.95] \\
\quad UDCG$\theta$ refitted to 100 over fixed\textsubscript{20} & $-$0.34 [$-$0.85, $+$0.23] & $+$0.74 [$+$0.29, $+$1.18] & $+$0.19 [$-$0.23, $+$0.62] \\
\quad $\mathrm{Avg}_{\text{judge}}$, position weights refitted, over frozen & $+$0.07 [$-$0.11, $+$0.35] & $+$0.10 [$-$0.14, $+$0.30] & $-$0.08 [$-$0.19, $+$0.25] \\
\quad $\mathrm{Avg}_{\text{cont}}$ over hit rate, recall, eRAG (max) & $-$0.14 [$-$1.66, $+$1.13] & $-$1.78 [$-$2.83, $-$0.63] & $-$2.42 [$-$3.38, $-$1.36] \\
\quad $\mathrm{Avg}_{\text{cont}}$ over fixed\textsubscript{20} & $-$2.94 [$-$4.24, $-$1.89] & $-$2.35 [$-$3.19, $-$1.44] & $-$2.63 [$-$3.43, $-$1.70] \\
\addlinespace[2pt]
\multicolumn{4}{@{}l}{Regret, points} \\
\quad $\mathrm{Avg}_{\text{judge}}$ & 0.27 & 0.54 & 0.09 \\
\quad $\mathrm{Avg}_{\text{cont}}$ & 3.17 & 3.17 & 3.00 \\
\quad hit rate, recall, eRAG (max) & 3.03 & 1.39 & 0.58 \\
\quad precision, eRAG (mean), UDCG & 11.51 & 12.95 & 9.80 \\
\quad nDCG & 7.82 & 8.69 & 6.40 \\
\quad UDCG$\theta$, 20 positions & 0.57 & 0.82 & 0.37 \\
\quad logistic curve, 20 positions & 0.57 & 1.38 & 1.20 \\
\quad fixed\textsubscript{20} & 0.23 & 0.82 & 0.37 \\
\quad fixed\textsubscript{train} & 0.57 & 0.07 & 0.14 \\
\addlinespace[2pt]
\multicolumn{4}{@{}l}{Systems whose picked $k$ is within one step of the best (of 8)} \\
\quad $\mathrm{Avg}_{\text{judge}}$ & 7 & 3 & 8 \\
\quad hit rate, recall, eRAG (max) & 0 & 5 & 2 \\
\addlinespace[2pt]
\multicolumn{4}{@{}l}{Change in accuracy from 20 to 100, by answer-bearing passages in the top 20, points [95\% CI]} \\
\quad none (680 lists) & $+$8.1 [$+$3.8, $+$12.6] & $+$10.0 [$+$6.1, $+$14.2] & $+$12.8 [$+$8.0, $+$17.6] \\
\quad one (1{,}345) & $-$3.9 [$-$7.8, $+$0.3] & $-$1.9 [$-$5.8, $+$2.1] & $-$5.4 [$-$9.4, $-$1.6] \\
\quad two or more (15{,}471) & $-$3.2 [$-$4.1, $-$2.3] & $-$0.9 [$-$1.7, $-$0.2] & $-$0.3 [$-$1.0, $+$0.3] \\
Composition contrast, points [95\% CI] & $+$11.3 [$+$6.8, $+$16.0] & $+$10.9 [$+$7.1, $+$15.2] & $+$13.1 [$+$8.3, $+$18.0] \\
Reading of the comparisons & avoids the longest list & non-inferior & non-inferior \\
\bottomrule
\end{tabular}
\caption{Lists taken to 100 passages, per reader, on the grid $k\in\{0,1,2,3,5,10,20,30,50,100\}$. Drops are end-to-end accuracy at 20 passages minus at 50 or 100, in points, averaged over the eight systems. A gain is the other metric's regret minus the named one's, positive favouring the named one. Hit rate, recall and eRAG (max) pick 100 passages for every system and reader, so their regrets coincide; UDCG$\theta$ and the logistic curve have 20 positions and stop at 20. fixed\textsubscript{20} picks 20 passages and fixed\textsubscript{train} the best $k$ on the training questions. The composition contrast is the change from 20 to 100 in lists whose top 20 hold no answer-bearing passage minus that in lists whose top 20 hold two or more. Answers here stop after 24 new tokens; Table~\ref{tab:appb-answer-limit} gives the main rows with the answers regenerated with room to finish, which leaves Qwen2.5-3B's results in place and turns Qwen2.5-7B's and 14B's into a rise to 100 passages. UDCG$\theta$ refitted to 100 uses the abstention probabilities under UDCG's released prompt.}
\label{tab:appb-depth100}
\end{table*}

\paragraph{Results.}
Table~\ref{tab:appb-depth100} gives the full results with the first answers.
Only Qwen2.5-3B passed the test on the training questions, with a drop of 2.65 points (lower bound 1.54), and its drop replicates on the held-out questions: 2.80 points (95\% CI 1.90 to 3.66).
A check on the scorer alone, without the judge, gives the same outcome for all three readers.
For Qwen2.5-3B, the averaging metric on judge labels is superior to the three metrics that never fall ($\Delta=2.75$, Holm-adjusted $p=0.0015$) and not resolved against a fixed $k$ of 20 ($-$0.05): test (a) holds alone.
UDCG$\theta$ refitted to 100 positions is also superior to the three ($\Delta=2.46$), from the fit that stopped at the solver's cap.
As a secondary check, the judge-label version's chosen $k$ lies within one step of the end-to-end best for seven of the eight systems, against none for the three.
For Qwen2.5-7B and 14B, whose drops do not replicate, the judge-label version is non-inferior to the three on these answers, and Qwen2.5-7B's best $k$ is 30 or 50 passages for every system.
Both come from answers cut at the length limit: with the answers regenerated with room to finish, accuracy keeps rising to 100 passages for both readers, and the judge-label version is inferior to the three (below).
Qwen2.5-7B is more accurate at 50 passages than at 20, by 0.74 points (0.29 to 1.18), and by 0.79 (0.33 to 1.23) with the regenerated answers.
The refitted position weights do not beat the frozen ones in any of the three readers: $\Delta$ lies within 0.1 points and every interval spans zero.
The containment version stops at 2 to 10 passages, and its regret exceeds that of a fixed $k$ of 20 by 2.3 to 2.9 points in all three readers.

\paragraph{The composition test.}
The test of \S\ref{sec:depth-composition} was added after the training questions' longer lists had shown the pattern: from 20 to 100 passages, lists whose top 20 held no answer-bearing passage gained 7.9, 8.6 and 10.9 points for Qwen2.5-3B, 7B and 14B, and lists that held two or more lost accuracy.
The strata come from reader-free containment in each list's top 20: no answer-bearing passage (680 lists), one (1,345) and two or more (15,471).
The primary contrast, per reader, is the change in end-to-end accuracy from 20 to 100 passages in lists with none minus that in lists with two or more.
Its interval comes from a bootstrap over questions that resamples all eight systems of a question together (2,000 resamples), with Holm over the three readers at one-sided 0.025.
The three outcomes are: the contrast is positive in all three readers, with a gain in lists with none and a loss in lists with two or more; it is positive in some readers only, and any claim is limited to them; or it is positive in none, and no list-level claim is made.
The contrast is positive in all three readers (Table~\ref{tab:appb-depth100}; Holm-adjusted $p=0.0015$, the smallest the bootstrap can give).
Lists with no answer-bearing passage gain accuracy in all three readers, and lists with two or more lose it in Qwen2.5-3B and 7B; for Qwen2.5-14B that change is not distinguishable from zero.
With the answers as first generated, the loss half of the first outcome therefore holds in two of the three readers; with every answer regenerated with room to finish, it holds in Qwen2.5-3B alone, and Qwen2.5-7B and 14B gain a little in those lists (below).
The contrast by itself would also be positive under adding, since lists that already hold the answer have less accuracy left to gain than lists that do not.
Nor does the loss in lists that hold the answer separate them: adding in full predicts it too wherever a passage without the answer lowers the odds when read alone, and at 100 passages the loss is also what a cost of context length would give, which this comparison, unlike the pair test, does not hold fixed.

\paragraph{Answers cut at the length limit.}
Answers stop after 24 new tokens and only their first line is scored (Appendix~\ref{app:prompts}), so an answer cut at the limit is scored as it stands and can count as wrong although the reader was naming the right answer.
At 100 passages many of Qwen2.5-7B's and 14B's answers are sentences that reach the limit, more often in lists whose top 20 hold no or one answer-bearing passage than in lists with two or more (Table~\ref{tab:appb-answer-limit}).
After the results we regenerated every held-out answer of the three readers, at every $k$, with room for 64 new tokens and everything else unchanged, the judge grading the new first lines the scorer rejects.
Qwen2.5-7B's and 14B's answers were regenerated first; once their results had shown that the limit made their plateau, Qwen2.5-3B's were regenerated as well.
At 100 passages only 0.4\%, 4.1\% and 2.1\% of the new first lines are still cut, and 0.2\% of Qwen2.5-32B's and 72B's.

\begin{figure*}[t]
\centering
\includegraphics[width=\textwidth]{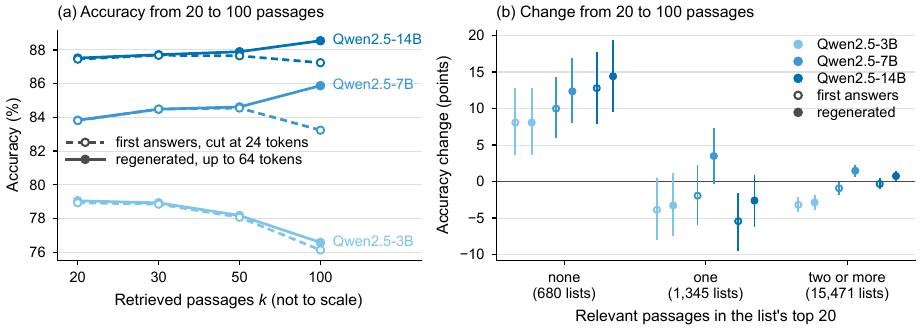}
\caption{The first three readers taken to 100 passages, with their first answers, cut at 24 new tokens, and with every answer regenerated after the results, at every $k$, with room for 64 tokens. (a) End-to-end accuracy from 20 to 100 passages, averaged over the eight retrieval systems; the horizontal axis is not to scale; below 20 passages, not drawn, the two answer sets differ by at most 0.2 points. (b) The change in accuracy from 20 to 100 passages by the number of relevant passages in a list's top 20 (one list per system and question), with 95\% intervals from a bootstrap over questions.}
\label{fig:appb-depth-regen}
\end{figure*}

\paragraph{Answers with room to finish.}
For Qwen2.5-3B every result holds: its drop from 20 to 100 passages (2.47 points, 1.57 to 3.30), its loss in lists that already hold two or more answer-bearing passages, and the averaging metric's gain over the three metrics that never fall (2.41), still not resolved against a fixed $k$ of 20 ($-$0.06, $-$0.50 to 0.39).
UDCG$\theta$ refitted to 100 positions stays superior to the three (2.14, 1.18 to 3.07); it stops at 10 passages for every system under either prompt's utilities, so the value is the same under both.
For Qwen2.5-7B and 14B the plateau at 100 passages came from the limit (Figure~\ref{fig:appb-depth-regen}): their accuracy rises from 20 to 100 passages by 2.05 and 1.03 points, the best $k$ is 100 passages for all eight systems of Qwen2.5-7B and seven of Qwen2.5-14B's, and the judge-label version, which still stops at 10 to 30 passages, is inferior to the three ($-$1.78 and $-$0.74).
These two readings are post hoc: the test on the training questions was not run again, and the two still do not pass it.
Lists that already hold two or more answer-bearing passages gain a little for them (1.47 and 0.76 points), where the first answers had shown a loss for Qwen2.5-7B and no resolved change for 14B.
The composition contrast and the gain in lists with no answer-bearing passage stay positive in all three readers.
Table~\ref{tab:appb-answer-limit} also gives each result with the lists set aside whose answer reaches the limit, the check first run, which pointed the same way but could not tell the readers from the limit.
The two readers added after the results, Qwen2.5-32B and 72B, had room for 64 new tokens from the start.
Both fail the test on the training questions, with drops of $-$0.38 and $-$1.42 points (lower bounds $-$1.17 and $-$2.25; Table~\ref{tab:appb-depth-x}).
On the held-out questions Qwen2.5-32B's accuracy shows no change from 20 to 100 passages (0.33 points higher at 100, $-$0.19 to 0.81), and the judge-label version, which picks 50 or 100 passages, is non-inferior to the three ($\Delta=0.07$, $-$0.38 to 0.29).
Qwen2.5-72B's accuracy rises by 0.64 points (0.14 to 1.14), and the judge-label version, which stops at 10 to 30 passages, is inferior to the three ($-$0.65, $-$1.27 to $-$0.17).
For both, the composition contrast is positive (10.9 points, Holm-adjusted $p=0.001$ over the two), and lists with two or more answer-bearing passages show no change.

\begin{table*}[t]
\centering
\scriptsize
\setlength{\tabcolsep}{4pt}
\begin{tabular}{@{}lcc@{}}
\toprule
 & Qwen2.5-32B & Qwen2.5-72B \\
\midrule
\multicolumn{3}{@{}l}{\textit{Training questions (600)}} \\
\midrule
Accuracy drop, 20 to 100 [90\% lower bound] & $-$0.38 [$-$1.17] & $-$1.42 [$-$2.25] \\
Accuracy drop, 20 to 50 [90\% lower bound] & 0.02 [$-$0.58] & $-$1.21 [$-$1.83] \\
Passed the test for a fall & no & no \\
Best fixed $k$ (fixed\textsubscript{train}) & 100 & 100 \\
\midrule
\multicolumn{3}{@{}l}{\textit{Held-out test questions (2{,}187)}} \\
\midrule
Accuracy drop, 20 to 100 [95\% CI] & $-$0.33 [$-$0.81, 0.19] & $-$0.64 [$-$1.14, $-$0.14] \\
Accuracy drop, 20 to 50 [95\% CI] & $-$0.06 [$-$0.46, 0.34] & $-$0.43 [$-$0.78, $-$0.09] \\
\addlinespace[2pt]
\multicolumn{3}{@{}l}{Gain in regret, points [95\% CI]} \\
\quad $\mathrm{Avg}_{\text{judge}}$ over the three & $+$0.07 [$-$0.38, $+$0.29] & $-$0.65 [$-$1.27, $-$0.17] \\
\quad $\mathrm{Avg}_{\text{judge}}$ over fixed\textsubscript{20} & $+$0.40 [$-$0.16, $+$0.77] & $-$0.01 [$-$0.42, $+$0.13] \\
\quad UDCG$\theta$ refitted to 100 over the three & $+$0.11 [$-$0.08, $+$0.29] & $-$0.09 [$-$0.28, $+$0.13] \\
\quad $\mathrm{Avg}_{\text{judge}}$, weights refitted, over frozen & $-$0.22 [$-$0.41, $+$0.13] & $+$0.06 [$-$0.05, $+$0.44] \\
\quad $\mathrm{Avg}_{\text{cont}}$ over the three & $-$1.10 [$-$1.97, $-$0.38] & $-$2.13 [$-$3.26, $-$1.57] \\
\quad $\mathrm{Avg}_{\text{cont}}$ over fixed\textsubscript{20} & $-$0.77 [$-$1.49, $-$0.22] & $-$1.49 [$-$2.50, $-$1.13] \\
\addlinespace[2pt]
\multicolumn{3}{@{}l}{Regret, points} \\
\quad $\mathrm{Avg}_{\text{judge}}$ & 0.27 & 0.75 \\
\quad $\mathrm{Avg}_{\text{cont}}$ & 1.44 & 2.23 \\
\quad hit rate, recall, eRAG (max) & 0.34 & 0.11 \\
\quad fixed\textsubscript{20} & 0.67 & 0.75 \\
\addlinespace[2pt]
\multicolumn{3}{@{}l}{Systems whose picked $k$ is within one step of the best (of 8)} \\
\quad $\mathrm{Avg}_{\text{judge}}$ & 6 & 2 \\
\quad hit rate, recall, eRAG (max) & 5 & 6 \\
\addlinespace[2pt]
\multicolumn{3}{@{}l}{Change from 20 to 100, by answer-bearing passages in the top 20 [95\% CI]} \\
\quad none (680 lists) & $+$10.9 [$+$6.7, $+$15.3] & $+$11.0 [$+$7.0, $+$15.4] \\
\quad one (1{,}345) & $-$0.6 [$-$3.8, $+$2.5] & $+$1.2 [$-$2.0, $+$4.3] \\
\quad two or more (15{,}471) & $-$0.1 [$-$0.5, $+$0.4] & $+$0.1 [$-$0.3, $+$0.5] \\
Composition contrast [95\% CI] & $+$10.9 [$+$6.8, $+$15.4] & $+$10.9 [$+$6.9, $+$15.3] \\
Reading of the comparisons & non-inferior & stops too early (inferior) \\
\bottomrule
\end{tabular}
\caption{The two readers taken to 100 passages after the results, with room for 64 new tokens from the start, in the layout of Table~\ref{tab:appb-depth100}: drops are accuracy at 20 passages minus at 50 or 100, in points, averaged over the eight systems; a gain is the other metric's regret minus the named one's. The three are hit rate, recall and eRAG (max), which pick 100 passages for every system. UDCG$\theta$ uses the abstention probabilities under UDCG's prompt; the composition contrast's Holm correction is over these two readers.}
\label{tab:appb-depth-x}
\end{table*}

\begin{table*}[t]
\centering
\scriptsize
\setlength{\tabcolsep}{4pt}
\begin{tabular}{@{}lccc@{}}
\toprule
 & Qwen2.5-3B & Qwen2.5-7B & Qwen2.5-14B \\
\midrule
\multicolumn{4}{@{}l}{\textit{Answers at 100 passages that reach the limit (\%), by answer-bearing passages in the top 20}} \\
\midrule
\quad none & 9.3 & 46.5 & 28.5 \\
\quad one & 12.3 & 45.3 & 24.1 \\
\quad two or more & 2.4 & 20.2 & 9.6 \\
\quad all lists, regenerated (64-token limit) & 0.4 & 4.1 & 2.1 \\
\midrule
\multicolumn{4}{@{}l}{\textit{Change in accuracy from 20 to 100 passages, points [95\% CI]}} \\
\midrule
\quad none, all lists & $+$8.09 [$+$3.81, $+$12.64] & $+$10.00 [$+$6.12, $+$14.24] & $+$12.79 [$+$8.04, $+$17.59] \\
\quad none, set aside & $+$7.03 [$+$2.59, $+$11.55] & $+$12.12 [$+$6.94, $+$18.18] & $+$15.09 [$+$9.87, $+$21.67] \\
\quad none, regenerated & $+$8.09 [$+$3.71, $+$12.69] & $+$12.35 [$+$8.19, $+$16.82] & $+$14.41 [$+$9.67, $+$19.28] \\
\addlinespace[1pt]
\quad one, all lists & $-$3.87 [$-$7.83, $+$0.30] & $-$1.93 [$-$5.85, $+$2.14] & $-$5.43 [$-$9.37, $-$1.63] \\
\quad one, set aside & $-$3.71 [$-$8.10, $+$0.40] & $+$2.60 [$-$1.46, $+$6.27] & $-$1.31 [$-$4.46, $+$2.00] \\
\quad one, regenerated & $-$3.27 [$-$7.29, $+$1.09] & $+$3.49 [$-$0.21, $+$7.24] & $-$2.60 [$-$6.07, $+$0.74] \\
\addlinespace[1pt]
\quad two or more, all lists & $-$3.19 [$-$4.09, $-$2.25] & $-$0.92 [$-$1.66, $-$0.16] & $-$0.33 [$-$0.95, $+$0.30] \\
\quad two or more, set aside & $-$2.91 [$-$3.74, $-$2.02] & $+$0.35 [$-$0.26, $+$0.96] & $+$0.38 [$-$0.13, $+$0.89] \\
\quad two or more, regenerated & $-$2.86 [$-$3.75, $-$1.99] & $+$1.47 [$+$0.81, $+$2.13] & $+$0.76 [$+$0.15, $+$1.35] \\
\addlinespace[2pt]
Composition contrast, all lists & $+$11.27 [$+$6.82, $+$15.97] & $+$10.92 [$+$7.09, $+$15.23] & $+$13.12 [$+$8.30, $+$17.96] \\
Composition contrast, set aside & $+$9.94 [$+$5.40, $+$14.52] & $+$11.77 [$+$6.39, $+$17.77] & $+$14.71 [$+$9.45, $+$21.37] \\
Composition contrast, regenerated & $+$10.95 [$+$6.49, $+$15.56] & $+$10.88 [$+$6.68, $+$15.48] & $+$13.66 [$+$8.87, $+$18.62] \\
\midrule
\multicolumn{4}{@{}l}{\textit{Drop in accuracy from 20 passages, mean over the eight systems, points [95\% CI]}} \\
\midrule
\quad to 50, all lists & $+$0.86 [$+$0.19, $+$1.51] & $-$0.74 [$-$1.18, $-$0.29] & $-$0.19 [$-$0.62, $+$0.22] \\
\quad to 50, set aside & $+$0.84 [$+$0.19, $+$1.48] & $-$0.75 [$-$1.19, $-$0.30] & $-$0.26 [$-$0.65, $+$0.12] \\
\quad to 50, regenerated & $+$0.87 [$+$0.21, $+$1.51] & $-$0.79 [$-$1.23, $-$0.33] & $-$0.38 [$-$0.79, $+$0.03] \\
\addlinespace[1pt]
\quad to 100, all lists & $+$2.80 [$+$1.90, $+$3.66] & $+$0.57 [$-$0.20, $+$1.34] & $+$0.21 [$-$0.43, $+$0.89] \\
\quad to 100, set aside & $+$2.61 [$+$1.73, $+$3.44] & $-$0.79 [$-$1.40, $-$0.15] & $-$0.73 [$-$1.25, $-$0.18] \\
\quad to 100, regenerated & $+$2.47 [$+$1.57, $+$3.30] & $-$2.05 [$-$2.76, $-$1.38] & $-$1.03 [$-$1.65, $-$0.38] \\
\midrule
\multicolumn{4}{@{}l}{\textit{Gain in regret of $\mathrm{Avg}_{\text{judge}}$ over hit rate, recall and eRAG (max), points}} \\
\midrule
\quad all lists & $+$2.75 & $+$0.85 & $+$0.49 \\
\quad lists under the limit at every $k$ & $+$2.53 & $-$0.72 & $-$0.56 \\
\quad regenerated [95\% CI] & $+$2.41 [$+$1.47, $+$3.29] & $-$1.78 [$-$2.49, $-$1.06] & $-$0.74 [$-$1.43, $-$0.20] \\
\bottomrule
\end{tabular}
\caption{The 24-token answer limit at 100 passages, for the first three readers taken there. An answer reaches the limit when its first line, the part that is scored, runs to 24 tokens. The main results of Table~\ref{tab:appb-depth100} are given on all lists; in the row below each, with the lists set aside whose answer reaches the limit at 20 passages or at the longer depth; and in the third, with every answer regenerated with room to finish, a limit of 64 tokens. Changes are accuracy at 100 passages minus at 20, and drops the reverse. The last block gives hit rate's regret minus the judge-label averaging metric's, at the $k$ each picks on all lists, with accuracy and the best $k$ recomputed, in its second row, on the lists whose answers stay under the limit at every $k$; its first two rows have no intervals. All of these checks were added after the results.}
\label{tab:appb-answer-limit}
\end{table*}

\phantomsection
\section{Scoring and data checks}\phantomsection\label{app:eval-checks}

Two faults in our own procedure were found after some held-out lists had been analysed, and one grade did not parse.
The first changes no verdict in a worst-case refit; the second leaves the pair test and every held-out number as they were, and its effect on the fitted constants was not tested.
We did not refit any constant to correct them, since a refit after held-out lists had been read would be tuning.

\paragraph{Answers matched only by an extended alias.}
For the pair test, the aliases of each diagnostic question were extended with answer strings the judge had accepted in the single-passage runs that assigned the passage roles (\S\ref{sec:method}).
1,947 questions have extended aliases, 415 of them training questions and none a held-out test question.
When the training questions' end-to-end answers were collected for the judge, an answer that matched only an extended alias counted as already accepted and was not sent.
Scoring, however, used the dataset's aliases plus the judge's verdicts, so such an answer was scored wrong.
This affected 0.03\% to 0.31\% of each reader's end-to-end answers on the training questions (10 to 104 of 33,600), all in one direction, and 8 to 75 of 33,467 own-label answers, in seven readers.
The held-out answers were unaffected: every held-out file is byte for byte what the analysis read.
The judge then ruled on the 103 answers left unjudged and accepted 78 of them.
A sensitivity check refitted the worst case, Llama-3.1-8B, on the corrected training data.
Every class constant and position weight stayed the same except containment's $\rho$, which moved from 0.8506 to 0.8542; the logistic curve's coefficients moved by at most 0.015 and UDCG$\theta$'s weights, with the utilities of our first wording, by at most 0.22.
On all held-out questions, every $\tau$ and regret stayed the same except UDCG$\theta$'s $\tau$ at $k=20$, which changed by $-$0.07 through one pair of systems, and no verdict changed.
Mistral-Small-24B, Qwen2.5-32B and Qwen2.5-72B were fitted with the corrected scoring from the start.

\paragraph{The first closed-book file.}
The file of closed-book values $L_0$ that the fits of Qwen2.5-1.5B, 3B, 7B and 14B, Llama-3.1-8B and Mistral-7B read was built before all closed-book scoring had arrived.
It held $L_0$ for only part of each reader's questions, a part set by the order in which scoring jobs finished, not by any outcome.
A complete rebuild gives identical values on every question the first file held, and identical lists of known and unknown questions, so the pair test is unaffected.
For these six readers, what was fitted on the training questions, the averaging metric's position weights and the constants of adding, Kawada and Kellis's law and the logistic curve, was fitted on the training questions that had a closed-book value at the time, 398 to 600 of the 600 per reader (66\% to 100\%); the averaging metric's class constants were fitted on the pair-test cells of the diagnostic questions that had one. All were kept as fitted.
The other four readers were fitted from the complete file, and every reported held-out number uses all 2,187 questions.

\paragraph{One unparsed grade.}
One held-out passage's judge reply parsed to no grade.
In the lists up to 20 passages it took the grade implied by containment, at 4 list positions per reader, and in the lists to 100 passages it was graded again.

\phantomsection
\section{Compute, release and licences}\phantomsection\label{app:eval-compute}

The readers come from the Qwen2.5 \citep{qwen2024qwen25}, Llama~3.1 \citep{grattafiori2024the}, Mistral~7B \citep{jiang2023mistral}, Mistral Small~3 \citep{mistralai2025mistral} and phi-4 \citep{abdin2024phi4} releases (Table~\ref{tab:app-readers}), and Qwen2.5-14B-Instruct is also the judge.
They ran in vLLM 0.9.2 \citep{kwon2023efficient} for generation and in Transformers 4.53.3 \citep{wolf-etal-2020-transformers} for scoring the log-odds of the gold answer, on four kinds of GPU: NVIDIA Quadro RTX 6000 and RTX 8000 in float16, and NVIDIA A40 and A100 80GB PCIe in bfloat16.
Readers up to 14B used one GPU, Mistral-Small-24B and Qwen2.5-32B two, and Qwen2.5-72B four (two A100s for its answers to 100 passages).
The retrieval systems use the checkpoints of Table~\ref{tab:appb-systems} and, for BM25, \texttt{bm25s} \citep{lu2024bm25s}.
Table~\ref{tab:appb-compute} gives the GPU-hours by part of the study and their total, counted as each run's recorded time for loading the model, generating and scoring.

\begin{table}[t]
\centering
\scriptsize
\setlength{\tabcolsep}{3pt}
\begin{tabular}{@{}lrrrrr@{}}
\toprule
Part & RTX 6000 & RTX 8000 & A40 & A100 & Total \\
\midrule
Pilots & 1 & 2 & 8 & -- & 11 \\
Closed-book pass & 3 & 10 & 46 & -- & 59 \\
Pair test & 25 & 30 & 200 & -- & 255 \\
Lists to 20 passages & 52 & 92 & 331 & 1 & 476 \\
Replication on UDCG's data & 42 & 1 & 6 & -- & 49 \\
Lists to 100 passages & -- & -- & 331 & 139 & 469 \\
\midrule
Total & 121 & 135 & 922 & 140 & 1318 \\
\bottomrule
\end{tabular}
\caption{GPU-hours by part of the study and card: the recorded model-loading, generation and scoring time of every run that wrote a result, times the GPUs it held. Queueing, failed runs and the retrieval systems' re-ranking are not counted. Each cell and each total is rounded from the unrounded hours, so a total need not equal the sum of the cells shown.}
\label{tab:appb-compute}
\end{table}

\paragraph{Release.}
The code, prompts, labels and per-question results will be released upon publication.
They comprise the question split; each reader's closed-book and selection-run answers and log-odds, its passage roles and its extended aliases; the log-probability of every alias in every cell of the pair test and of the lists of five and ten passages, with the greedy and sampled answers; the retrieval systems' rankings; the containment and judge labels and each reader's own labels; every end-to-end answer, up to 100 passages, with its correctness and the judge's verdicts; the averaging metric's frozen constants; the contexts, answers and scores of the replication on UDCG's data; and the scripts that compute every table.
SpecUBench is the Hugging Face dataset \texttt{Trustworthy-\allowbreak Information-\allowbreak Access/\allowbreak SpecUBench}; the release will list its files' checksums, the revision of every model, judge and retriever, the package versions and every seed.
The release will also hold, for each reader, the token ids of every prompt as encoded for scoring and as encoded for generation, where generation added a second BOS token for three readers (Appendix~\ref{app:readers}).

\paragraph{Licences and intended use.}
NQ is distributed under CC BY-SA 3.0, TriviaQA under Apache 2.0 and PopQA under the MIT licence; SpecUBench's pools are under Apache 2.0 and UDCG's release under the MIT licence.
Of the readers, Qwen2.5-1.5B, 7B, 14B and 32B, Mistral-7B and Mistral-Small-24B are under Apache 2.0 and phi-4 under the MIT licence; Qwen2.5-3B is under the Qwen Research License, which allows research and evaluation use only, Qwen2.5-72B under the Qwen License, and Llama-3.1-8B under the Llama 3.1 Community License with its acceptable use policy.
Our use, running these models on these datasets for research, is consistent with these terms.
The release is meant for research on retrieval evaluation and on how readers combine evidence, and what it carries from these datasets and models stays under their terms.

\phantomsection
\section{Analyses added after the results}\phantomsection\label{app:posthoc}

Table~\ref{tab:posthoc} lists every analysis in this paper that was added after the main results: what it checks, why it was added, where it is reported, and whether its definition came before its result.
Nine of them answer questions raised in review.
Of these, the intervals on the share sums are reported in Table~\ref{tab:shares} and Appendix~\ref{app:per-reader}, and the accuracy from answers generated with one BOS token in Appendix~\ref{app:reach}; the paragraphs below give the other seven.
Each of the seven was defined in writing before it was computed, and two of them, the test of fixed shares and the roles under the extended aliases, were designed after other results had been read and are exploratory.
Unless a paragraph says otherwise, an analysis uses each reader's qualifying questions (Table~\ref{tab:readers}) and the log-odds of the test run, and its intervals are 95\% bootstrap intervals over the reader's questions from 2,000 resamples.

\begin{table*}[tp]
\centering
\scriptsize
\setlength{\tabcolsep}{3pt}
\begin{tabular}{@{}p{0.31\textwidth}p{0.30\textwidth}p{0.20\textwidth}p{0.14\textwidth}@{}}
\toprule
What it checks & Why it was added & Where it is reported & Status \\
\midrule
\multicolumn{4}{@{}l}{\textit{The pair test}} \\
\raggedright Lists that hold two supporting passages from different articles & \raggedright Review: how often such pairs occur in retrieved lists & \raggedright \S\ref{sec:intro}; Table~\ref{tab:posthoc-lists} & \raggedright defined first \tabularnewline\addlinespace[1pt]
\raggedright Placeholder text and an off-topic passage in the filler's place & \raggedright Review: another neutral filler; a natural irrelevant passage & \raggedright \S\ref{sec:averaging}; Table~\ref{tab:posthoc-controls} & \raggedright defined first \tabularnewline\addlinespace[1pt]
\raggedright A weight for the filler in the averaging rule; the filler's length & \raggedright Review: the filler's own weight & \raggedright \S\ref{sec:averaging}; Table~\ref{tab:posthoc-filler} & \raggedright defined first \tabularnewline\addlinespace[1pt]
\raggedright Averaging with its role weights tied; adding with one share per kind of passage & \raggedright Averaging fits more constants than the other rules & \raggedright Table~\ref{tab:shares}; Appendix~\ref{app:per-reader} & \raggedright computed first \tabularnewline\addlinespace[1pt]
\raggedright Intervals on the sum of the stronger and the weaker passage's shares & \raggedright Review: the uncertainty of that sum & \raggedright Table~\ref{tab:shares}; Appendix~\ref{app:per-reader} & \raggedright defined first \tabularnewline\addlinespace[1pt]
\raggedright Each question's predicted against its observed change; a gradient-boosted regressor & \raggedright Review: the rules' fit to single questions & \raggedright \S\ref{sec:averaging}; Table~\ref{tab:posthoc-fit} & \raggedright defined first \tabularnewline\addlinespace[1pt]
\raggedright Fixed shares beside placeholder and off-topic text & \raggedright Review: whether adding with fitted shares differs from averaging & \raggedright Table~\ref{tab:shares}; Table~\ref{tab:posthoc-fixed} & \raggedright exploratory \tabularnewline\addlinespace[1pt]
\raggedright Roles and DiD from answers generated with one BOS token, three readers & \raggedright Review: generation used two BOS tokens for three readers & \raggedright Appendix~\ref{app:readers}; Table~\ref{tab:posthoc-roles} & \raggedright defined first \tabularnewline\addlinespace[1pt]
\raggedright Accuracy from answers generated with one BOS token, three readers & \raggedright Review: the same & \raggedright Appendix~\ref{app:reach} & \raggedright defined first \tabularnewline\addlinespace[1pt]
\raggedright The roles under the extended aliases, ten readers & \raggedright Review: which questions qualify under the aliases used in scoring & \raggedright Appendix~\ref{app:readers}; Table~\ref{tab:posthoc-roles} & \raggedright exploratory \tabularnewline\addlinespace[1pt]
\raggedright Intervals on the control pair's change & \raggedright Whether the control's rise is resolved in each reader & \raggedright Table~\ref{tab:app-second} & \raggedright computed first \tabularnewline\addlinespace[1pt]
\raggedright The rule comparison on the length-matched pairs only & \raggedright Some single cells hold a filler of another passage's length & \raggedright Table~\ref{tab:app-matched}; Figure~\ref{fig:app-robust}b & \raggedright computed first \tabularnewline\addlinespace[1pt]
\raggedright DiD on the questions with no clipped cell, and with the clip removed & \raggedright The clip binds on at least one cell of many questions & \raggedright Table~\ref{tab:app-clip}; Figure~\ref{fig:app-robust}a & \raggedright computed first \tabularnewline\addlinespace[1pt]
\raggedright Aliases with capitalised and period-terminated forms, and with the reader's own answers & \raggedright Some readers answer in forms the aliases lack & \raggedright Table~\ref{tab:app-robust}a & \raggedright defined first \tabularnewline\addlinespace[1pt]
\raggedright The accuracy cost where the stronger passage is weakest & \raggedright The cost is held down by a ceiling & \raggedright Appendix~\ref{app:reach} & \raggedright defined first \tabularnewline
\midrule
\multicolumn{4}{@{}l}{\textit{Longer lists and retrieval evaluation}} \\
\raggedright Averaging's reading of the list effect, on the end-to-end lists & \raggedright The weaker passage raises the odds in lists of ten & \raggedright \S\ref{sec:lists-ten}; Appendix~\ref{app:reach} & \raggedright exploratory \tabularnewline\addlinespace[1pt]
\raggedright The change from 20 to 100 passages by the relevant passages in the top 20 & \raggedright A pattern seen on the training questions' lists & \raggedright \S\ref{sec:depth-composition}; Appendix~\ref{app:eval-depth} & \raggedright defined first \tabularnewline\addlinespace[1pt]
\raggedright Every held-out answer of three readers regenerated with room for 64 tokens & \raggedright Many answers at 100 passages reached the 24-token limit & \raggedright \S\S\ref{sec:depth-composition}, \ref{sec:depth-falls}; Appendix~\ref{app:eval-depth} & \raggedright defined first; exploratory for Qwen2.5-7B and 14B \tabularnewline\addlinespace[1pt]
\raggedright The results without the lists whose answer reaches that limit & \raggedright The same limit & \raggedright Table~\ref{tab:appb-answer-limit} & \raggedright computed first \tabularnewline\addlinespace[1pt]
\raggedright Qwen2.5-32B and 72B taken to 100 passages & \raggedright The result on choosing $k$ rested on one reader of three & \raggedright \S\ref{sec:depth-falls}; Table~\ref{tab:appb-depth-x} & \raggedright defined first \tabularnewline\addlinespace[1pt]
\raggedright Position weights refitted on regenerated training answers & \raggedright The first refit used answers cut at the limit & \raggedright Appendix~\ref{app:eval-depth} & \raggedright defined first \tabularnewline\addlinespace[1pt]
\raggedright UDCG's abstention probabilities derived again under its released prompt & \raggedright The labels had used a shorter wording of that prompt & \raggedright Figure~\ref{fig:evaluation}b; Table~\ref{tab:appb-udcg-prompt} & \raggedright defined first \tabularnewline\addlinespace[1pt]
\raggedright The own-label averaging metric on a single scale & \raggedright Its ranking at $k=20$ collapsed & \raggedright Appendix~\ref{app:eval-single-scale} & \raggedright defined first; exploratory for three readers \tabularnewline\addlinespace[1pt]
\raggedright The replication's comparisons on the questions both metrics share & \raggedright The two means ran over different questions & \raggedright Appendix~\ref{app:eval-udcg} & \raggedright defined first \tabularnewline\addlinespace[1pt]
\raggedright A refit of the worst-affected reader; a rebuilt closed-book file & \raggedright Two faults found after some held-out lists had been read & \raggedright Appendix~\ref{app:eval-checks} & \raggedright computed first \tabularnewline
\bottomrule
\end{tabular}
\caption{Every analysis added after the main results, by the part of the paper that reports it. Review: added in answer to a question raised in review. Status: defined first, its definition and how each of its outcomes would be read were written down before it was computed; computed first, it was computed before any reading was set, and is reported in full; exploratory, designed after results it bears on had been read, so that it suggests rather than tests.}
\label{tab:posthoc}
\end{table*}

\paragraph{Two supporting passages in one retrieved list.}
In about half of the top-10 lists for questions that a reader cannot answer alone, two passages from different articles each lead the reader to the gold answer, with log-odds that differ by at least 1.5 logits (seven readers up to 14B; Table~\ref{tab:posthoc-lists}).
For each reader, the count runs over the held-out questions that it cannot answer closed-book (Appendix~\ref{app:readers}) and over the eight retrieval systems' lists for them, one list per question and system.
A top-$k$ list counts when at least two of its passages come from different articles and each leads the reader to the gold answer when read alone, by the reader's own label: its greedy answer to the passage under the deployment prompt, scored and judged (Appendix~\ref{app:evaluation}).
Such lists make up 37.5\% to 51.2\% of a reader's lists at $k=5$, 50.6\% to 64.9\% at $k=10$ and 61.4\% to 74.4\% at $k=20$, with means over the ten readers of 44.7\%, 58.3\% and 68.4\%.
For the seven readers whose log-odds with each passage alone were scored on the top-10 lists, a top-10 list also counts under the pair test's gap rule when two such passages have log-odds alone that differ by at least 1.5 logits; 41.4\% to 54.5\% of top-10 lists do (mean 47.7\%).
Both passages of such a pair must lead to the answer, as in the pair test.
The count is looser than the pair test's selection, which reads each passage under two wordings, and it counts lists, not drops: whether the weaker passage then lowers the odds depends on the rest of the list (\S\ref{sec:lists-ten}).

\begin{table}[t]
\centering
\scriptsize
\setlength{\tabcolsep}{3pt}
\begin{tabular}{@{}lrrrrr@{}}
\toprule
 & & \multicolumn{3}{c}{Top $k$} & Gap rule, \\
\cmidrule(lr){3-5}
Reader & Questions & 5 & 10 & 20 & top 10 \\
\midrule
Qwen2.5-1.5B & 1{,}378 & 51.2\% & 64.9\% & 74.4\% & 54.5\% \\
Qwen2.5-3B & 1{,}254 & 49.1\% & 63.0\% & 72.8\% & 53.8\% \\
Qwen2.5-7B & 1{,}044 & 48.3\% & 61.7\% & 71.2\% & 49.2\% \\
Qwen2.5-14B & 767 & 46.5\% & 60.4\% & 70.0\% & 44.6\% \\
Qwen2.5-32B & 737 & 45.7\% & 59.3\% & 69.1\% & -- \\
Qwen2.5-72B & 541 & 41.1\% & 55.1\% & 65.6\% & -- \\
Llama-3.1-8B & 626 & 40.4\% & 54.2\% & 64.2\% & 41.4\% \\
Mistral-7B & 688 & 43.5\% & 57.0\% & 67.6\% & 46.6\% \\
Mistral-Small-24B & 528 & 37.5\% & 50.6\% & 61.4\% & -- \\
phi-4 & 664 & 44.1\% & 56.8\% & 67.3\% & 43.5\% \\
\midrule
Mean & & 44.7\% & 58.3\% & 68.4\% & 47.7\% \\
\bottomrule
\end{tabular}
\caption{How often a retrieved list holds two passages from different articles that each lead the reader to the gold answer alone: the share of the eight systems' top-$k$ lists, one per system and question, over the held-out questions that the reader cannot answer closed-book (Questions). Gap rule: two such passages among the top 10 whose log-odds alone differ by at least 1.5 logits, for the seven readers whose log-odds alone were scored on the top-10 lists. Mean: unweighted, over the readers in each column.}
\label{tab:posthoc-lists}
\end{table}

\paragraph{Other controls in the filler's place.}
The drop does not come from the filler's text: with placeholder text or an off-topic passage in the filler's place, the weaker passage still lowers the log-odds beside the stronger one in every reader, and DiD stays below zero (Table~\ref{tab:posthoc-controls}).
For each qualifying question we rebuilt the seven cells that hold a filler with a control $C$ in its place, cut to the same token counts by the filler's procedure (Appendix~\ref{app:prompts}), and scored them as the test's cells were scored.
Placeholder text is the standard Lorem ipsum paragraph.
The off-topic passage is drawn at random, once per question and the same in every reader, from the 200 passages retrieved for another diagnostic question, among those that hold none of the question's extended aliases and whose title differs from the titles of all the question's passages in the test.
$\Delta$ and DiD are those of Eqs.~\eqref{eq:drop} and~\eqref{eq:did} with $C$ in the filler's place, and $G(C;S)$ of Eq.~\eqref{eq:did} measures how far $C$ moves the stronger passage from where the filler leaves it.
With placeholder text, $\Delta$ lies between $-$1.84 and $-$0.92 and DiD between $-$2.75 and $-$1.36, every interval below zero, while the weaker passage alone still raises the log-odds against it, with lower bounds of at least 2.74 logits; the reading set in advance, that the drop does not depend on the filler's text, holds in every reader.
Placeholder text and the filler leave the stronger passage within 0.12 logits of each other in nine readers; in phi-4 placeholder text leaves it 1.12 logits higher, so that the drop measured against placeholder text is the larger one there ($-$1.84 against $-$0.72).

With the off-topic passage, $\Delta$ lies between $-$1.63 and $-$0.61 and DiD between $-$2.42 and $-$1.08, every interval below zero.
The off-topic passage moves the stronger passage by at most 0.42 logits.
In seven readers the interval of $G(C;S)$ lies within half a logit, the reading set in advance for text that acts like the filler; in Qwen2.5-3B, Qwen2.5-32B and Mistral-7B it reaches below $-$0.5 (lower bounds $-$0.56 to $-$0.62), and in no reader does it lie wholly below.
The question's top-ranked irrelevant passage, by contrast, pulls the stronger passage down by 1.45 to 3.78 logits (Table~\ref{tab:app-second}).
Cut by the filler's procedure, an off-topic passage shorter than its cell's token count repeats from its beginning; 44\% to 54\% of the off-topic texts cut for a reader do so, by a median of 10 to 17 tokens, and the shortest passage filled 5\% of its cell.
The rule on titles was read in its widest sense, leaving out the titles of $S$, $M$, $F$, $F'$, $M'$, $N$, $X$ and the eight irrelevant passages of the lists.
Cells of the test that were scored again beside the new cells, from the same model revisions, equal the test's values exactly, so the two sets combine without drift.

\begin{table*}[tp]
\centering
\scriptsize
\setlength{\tabcolsep}{3.5pt}
\begin{tabular}{@{}lrllll@{}}
\toprule
Reader & $n$ & $\Delta$ [95\% CI] & DiD [95\% CI] & $M$ alone [95\% CI] & $G(C;S)$ [95\% CI] \\
\midrule
\multicolumn{6}{@{}l}{\textit{Placeholder text in the filler's place}} \\
Qwen2.5-1.5B & 664 & $-$1.20 [$-$1.32, $-$1.09] & $-$1.80 [$-$2.04, $-$1.56] & $+$5.37 [5.09, 5.67] & $+$0.12 [0.08, 0.15] \\
Qwen2.5-3B & 588 & $-$0.92 [$-$1.13, $-$0.72] & $-$2.72 [$-$3.17, $-$2.28] & $+$11.99 [11.50, 12.45] & $-$0.11 [$-$0.19, $-$0.02] \\
Qwen2.5-7B & 422 & $-$1.84 [$-$2.16, $-$1.53] & $-$2.69 [$-$3.30, $-$2.08] & $+$9.06 [8.41, 9.72] & $+$0.08 [$-$0.01, 0.17] \\
Qwen2.5-14B & 248 & $-$1.68 [$-$2.16, $-$1.20] & $-$2.36 [$-$3.20, $-$1.57] & $+$9.09 [8.26, 9.96] & $+$0.07 [$-$0.07, 0.22] \\
Qwen2.5-32B & 227 & $-$1.55 [$-$1.97, $-$1.13] & $-$2.75 [$-$3.46, $-$2.05] & $+$7.60 [6.66, 8.50] & $+$0.02 [$-$0.10, 0.14] \\
Qwen2.5-72B & 185 & $-$1.39 [$-$1.79, $-$1.00] & $-$2.09 [$-$2.93, $-$1.25] & $+$8.98 [8.02, 9.95] & $+$0.09 [$-$0.03, 0.20] \\
Llama-3.1-8B & 183 & $-$1.37 [$-$1.60, $-$1.15] & $-$1.61 [$-$2.05, $-$1.16] & $+$3.57 [3.09, 4.03] & $+$0.06 [$-$0.00, 0.13] \\
Mistral-7B & 225 & $-$1.22 [$-$1.54, $-$0.89] & $-$1.98 [$-$2.57, $-$1.38] & $+$6.76 [6.09, 7.39] & $-$0.02 [$-$0.14, 0.08] \\
Mistral-Small-24B & 150 & $-$0.94 [$-$1.20, $-$0.71] & $-$1.36 [$-$1.84, $-$0.90] & $+$3.81 [3.26, 4.35] & $+$0.03 [$-$0.01, 0.06] \\
phi-4 & 160 & $-$1.84 [$-$2.14, $-$1.55] & $-$1.83 [$-$2.25, $-$1.42] & $+$3.28 [2.74, 3.86] & $+$1.12 [0.99, 1.24] \\
\midrule
\multicolumn{6}{@{}l}{\textit{An off-topic passage in the filler's place}} \\
Qwen2.5-1.5B & 664 & $-$0.87 [$-$1.01, $-$0.73] & $-$1.60 [$-$1.85, $-$1.35] & $+$5.10 [4.78, 5.40] & $-$0.22 [$-$0.31, $-$0.15] \\
Qwen2.5-3B & 588 & $-$0.61 [$-$0.83, $-$0.39] & $-$2.16 [$-$2.62, $-$1.70] & $+$11.05 [10.52, 11.55] & $-$0.42 [$-$0.56, $-$0.28] \\
Qwen2.5-7B & 422 & $-$1.63 [$-$1.94, $-$1.32] & $-$2.42 [$-$3.02, $-$1.82] & $+$9.35 [8.74, 10.02] & $-$0.13 [$-$0.25, $-$0.00] \\
Qwen2.5-14B & 248 & $-$1.36 [$-$1.86, $-$0.87] & $-$1.94 [$-$2.72, $-$1.13] & $+$8.71 [7.84, 9.57] & $-$0.25 [$-$0.50, $-$0.01] \\
Qwen2.5-32B & 227 & $-$1.14 [$-$1.58, $-$0.73] & $-$1.80 [$-$2.52, $-$1.12] & $+$7.87 [6.95, 8.75] & $-$0.39 [$-$0.62, $-$0.17] \\
Qwen2.5-72B & 185 & $-$1.35 [$-$1.75, $-$0.92] & $-$1.73 [$-$2.55, $-$0.89] & $+$9.69 [8.75, 10.62] & $+$0.04 [$-$0.16, 0.23] \\
Llama-3.1-8B & 183 & $-$1.15 [$-$1.40, $-$0.91] & $-$1.21 [$-$1.66, $-$0.76] & $+$3.68 [3.15, 4.22] & $-$0.16 [$-$0.28, $-$0.04] \\
Mistral-7B & 225 & $-$0.84 [$-$1.15, $-$0.50] & $-$1.33 [$-$1.94, $-$0.68] & $+$7.33 [6.65, 8.00] & $-$0.41 [$-$0.60, $-$0.21] \\
Mistral-Small-24B & 150 & $-$0.81 [$-$1.07, $-$0.59] & $-$1.08 [$-$1.54, $-$0.64] & $+$3.72 [3.19, 4.26] & $-$0.09 [$-$0.16, $-$0.04] \\
phi-4 & 160 & $-$0.91 [$-$1.19, $-$0.65] & $-$1.21 [$-$1.67, $-$0.79] & $+$3.20 [2.64, 3.74] & $+$0.18 [0.02, 0.33] \\
\bottomrule
\end{tabular}
\caption{The pair test with a control $C$ in the filler's place, in logits: placeholder text, and a passage drawn from another question's retrieved passages. $\Delta$ and DiD as in Table~\ref{tab:readers}, each measured against the control. $M$ alone: the weaker passage against the control in both slots. $G(C;S)$: the change when the control replaces the filler beside the stronger passage, both at the weaker passage's length.}
\label{tab:posthoc-controls}
\end{table*}

\paragraph{The filler's weight.}
The filler weighs almost nothing in the averaging rule (Table~\ref{tab:posthoc-filler}).
We gave the averaging rule of Appendix~\ref{app:per-reader} a weight $w_\square$ for the filler, free between 0 and 10 on the scale on which the stronger passage weighs 1.
A filler pulls the log-odds toward the two-filler cell $L_0$, so a single cell becomes $(w_0L_0+w_\square L_0+w_i\ell_i)/(w_0+w_\square+w_i)$, with $\ell_i$ converted to match; pair cells hold no filler and keep their form, and with $w_\square=0$ the rule is the averaging rule of Appendix~\ref{app:per-reader}.
Each fit started from the averaging rule's starting values and from its fitted solution, and kept the better of the two.
Fitted to all pairs, $w_\square$ is zero in nine readers, with an upper bound of at most 0.024, and 0.016 in phi-4, with an upper bound of 0.067; beside it, the role weights of the weaker and the irrelevant passage, on the same scale, are 0.37 to 0.96 and 0.24 to 0.50.
The cross-validated error is unchanged: the same to the third decimal in nine readers, and higher by 0.002 logits in phi-4 (95\% CI $-$0.002 to $+$0.006).
A filler that weighed as much as the weaker passage would predict the pairs worse in every reader: with its weight tied to the weaker passage's role weight (and no slot weight, which the filler does not have), the error rises by 0.10 to 0.22 logits, every interval above zero, and the fit pushes the shared weight to its lower bound, a tenth of the stronger passage's.
Whatever weight the filler had would pull the reference cell $(S,\square)$ toward $L_0$, so it could shrink a drop but not create one.

\paragraph{The filler's length.}
In most readers the filler's length does not move the stronger passage's log-odds.
Within each question and slot, we regressed the stronger passage's single cell on the token count of the filler beside it, over the cells whose filler has the length of $M$, $M'$ or $N$ (Appendix~\ref{app:readers}).
The slope's interval lies within $\pm$0.25 logits per 100 tokens, the band set in advance for no pull with length, in four readers; Llama-3.1-8B shows a pull of $-$0.70 logits per 100 tokens (95\% CI $-$0.90 to $-$0.50), and the other five readers are indeterminate (Table~\ref{tab:posthoc-filler}).
A slope on length cannot tell a weight of the filler from a cost of length.
The pair test compares cells of equal length, in which a cost of length cancels, and the fit above bounds the filler's weight.
The test ran no cells beside a filler of the conflicting passage's length, so none enter.

\begin{table*}[tp]
\centering
\scriptsize
\setlength{\tabcolsep}{3.5pt}
\begin{tabular}{@{}llrllll@{}}
\toprule
 & \multicolumn{2}{c}{Filler's weight, free} & \multicolumn{2}{c}{Role weight in the same fit} & Filler weighs as $M$ & Filler's length \\
\cmidrule(lr){2-3}\cmidrule(lr){4-5}\cmidrule(lr){6-6}\cmidrule(l){7-7}
Reader & $w_\square$ [95\% CI] & At zero & \begin{tabular}[b]{@{}l@{}}Weaker passage\\{}[95\% CI]\end{tabular} & \begin{tabular}[b]{@{}l@{}}Irrelevant passage\\{}[95\% CI]\end{tabular} & \begin{tabular}[b]{@{}l@{}}RMSE change\\{}[95\% CI]\end{tabular} & \begin{tabular}[b]{@{}l@{}}Slope per 100 tokens\\{}[95\% CI]\end{tabular} \\
\midrule
Qwen2.5-1.5B & 0.000 [0.000, 0.000] & 100\% & 0.50 [0.41, 0.61] & 0.24 [0.20, 0.30] & $+$0.170 [0.143, 0.198] & $-$0.10 [$-$0.16, $-$0.03] \\
Qwen2.5-3B & 0.000 [0.000, 0.000] & 100\% & 0.45 [0.35, 0.57] & 0.33 [0.27, 0.39] & $+$0.116 [0.086, 0.146] & $+$0.07 [$-$0.08, 0.24] \\
Qwen2.5-7B & 0.000 [0.000, 0.000] & 100\% & 0.42 [0.31, 0.55] & 0.28 [0.21, 0.35] & $+$0.121 [0.086, 0.157] & $-$0.04 [$-$0.17, 0.08] \\
Qwen2.5-14B & 0.000 [0.000, 0.000] & 99\% & 0.40 [0.28, 0.54] & 0.34 [0.25, 0.47] & $+$0.148 [0.099, 0.196] & $-$0.27 [$-$0.80, 0.16] \\
Qwen2.5-32B & 0.000 [0.000, 0.003] & 94\% & 0.48 [0.35, 0.66] & 0.40 [0.28, 0.55] & $+$0.177 [0.113, 0.244] & $+$0.04 [$-$0.35, 0.43] \\
Qwen2.5-72B & 0.000 [0.000, 0.024] & 87\% & 0.40 [0.28, 0.56] & 0.35 [0.25, 0.47] & $+$0.104 [0.056, 0.145] & $+$0.15 [$-$0.25, 0.81] \\
Llama-3.1-8B & 0.000 [0.000, 0.000] & 100\% & 0.96 [0.72, 1.26] & 0.42 [0.31, 0.57] & $+$0.223 [0.163, 0.287] & $-$0.70 [$-$0.90, $-$0.50] \\
Mistral-7B & 0.000 [0.000, 0.000] & 100\% & 0.37 [0.25, 0.53] & 0.50 [0.38, 0.65] & $+$0.126 [0.082, 0.168] & $+$0.17 [$-$0.05, 0.38] \\
Mistral-Small-24B & 0.000 [0.000, 0.000] & 100\% & 0.74 [0.47, 1.11] & 0.30 [0.19, 0.44] & $+$0.159 [0.111, 0.206] & $+$0.02 [$-$0.04, 0.08] \\
phi-4 & 0.016 [0.000, 0.067] & 22\% & 0.68 [0.50, 0.94] & 0.38 [0.27, 0.53] & $+$0.171 [0.118, 0.226] & $-$0.19 [$-$0.42, 0.03] \\
\bottomrule
\end{tabular}
\caption{The filler in the averaging rule, per reader. $w_\square$: the filler's fitted weight, on the scale on which the stronger passage weighs 1, with the share of bootstrap resamples in which it is zero. Role weights: the weaker and the irrelevant passage's weights in the same fit, on the same scale, not shares of an effect as in Table~\ref{tab:shares}. Filler weighs as $M$: the change in cross-validated RMSE, in logits, when the filler's weight is tied to the weaker passage's, against averaging without a filler weight. Filler's length: the slope of the stronger passage's single cell on the length of the filler beside it, in logits per 100 tokens.}
\label{tab:posthoc-filler}
\end{table*}

\paragraph{Fit question by question.}
Averaging predicts each reader's mean change to within 0.32 logits and part of how the change varies between questions (Table~\ref{tab:posthoc-fit}).
For each rule, the cross-validated predictions behind Tables~\ref{tab:app-rules} and~\ref{tab:shares} for the cells $(S,M)$ and $(M,S)$, with the observed single cells, give each question's predicted change, $\tfrac12\{[\hat L(S,M)-L(S,\square)]+[\hat L(M,S)-L(\square,S)]\}$ with $\hat L$ the prediction.
Four measures compare it with the observed change: the share of questions on which the two have the same sign, their Pearson correlation, the root-mean-square error of their difference, and the calibration slope, the observed change regressed on the predicted one.
Adding in full has no constants; the change it predicts is the weaker passage's own effect beside a filler.
Averaging's predictions correlate 0.24 to 0.55 with the observed changes, with an error of 1.39 to 3.65 logits and calibration slopes of 0.55 to 0.92; adding with one share per kind of passage does about as well, and adding in full gets the sign wrong on most questions and does not track the changes (Table~\ref{tab:posthoc-fit}, lower block).
The share with the same sign says little by itself: 63\% to 85\% of questions show a drop, so a rule that predicted a drop on every question would reach that share, and averaging falls below it in seven readers; this reference was added after the analysis had been run.
For the second weaker passage and for the irrelevant passage beside the stronger one, averaging's predicted changes correlate 0.26 to 0.65 and 0.24 to 0.43 with the observed ones, and those of adding with one share per kind of passage 0.29 to 0.62 and 0.27 to 0.44.
Beside the irrelevant passage, Kawada and Kellis's law correlates more than averaging in every reader, 0.31 to 0.49, but with a larger error in every reader.

A flexible regressor given the same inputs predicts the pairs no better than averaging.
It is scikit-learn's HistGradientBoostingRegressor with its default settings, given the rules' inputs ($L_0$, both single cells and the kind of passage in each slot) and scored on the same folds.
Its cross-validated error on the pair cells, 2.01 to 5.71 logits, is higher than averaging's in every reader, and the difference excludes zero in seven.
For scale, the pair cells vary with a standard deviation of 3.32 to 7.84 logits, and on the questions with no clipped cell averaging's error, without refitting, is 1.52 to 3.41.

\begin{table*}[tp]
\centering
\scriptsize
\setlength{\tabcolsep}{1.8pt}
\begin{tabular}{@{}lrrrrrlllrrl@{}}
\toprule
 & & \multicolumn{2}{c}{Mean change} & \multicolumn{5}{c}{Each question's change, predicted against observed} & \multicolumn{3}{c}{Pair cells, cross-validated RMSE} \\
\cmidrule(lr){3-4}\cmidrule(lr){5-9}\cmidrule(l){10-12}
Reader & $n$ & Predicted & Observed & Drops & Same sign & $r$ [95\% CI] & RMSE [95\% CI] & Slope & Averaging & Regressor & Difference [95\% CI] \\
\midrule
Qwen2.5-1.5B & 664 & $-$0.91 & $-$1.09 & 79\% & 77\% & 0.42 [0.34, 0.49] & 1.45 [1.34, 1.57] & 0.68 & 2.66 & 2.72 & $-$0.05 [$-$0.09, $-$0.01] \\
Qwen2.5-3B & 588 & $-$0.91 & $-$1.03 & 70\% & 67\% & 0.32 [0.23, 0.40] & 2.32 [2.09, 2.57] & 0.60 & 4.91 & 4.93 & $-$0.02 [$-$0.08, 0.06] \\
Qwen2.5-7B & 422 & $-$1.47 & $-$1.76 & 77\% & 73\% & 0.33 [0.20, 0.46] & 3.19 [2.72, 3.65] & 0.74 & 5.41 & 5.60 & $-$0.20 [$-$0.30, $-$0.09] \\
Qwen2.5-14B & 248 & $-$1.47 & $-$1.61 & 73\% & 71\% & 0.38 [0.26, 0.50] & 3.65 [3.09, 4.22] & 0.88 & 5.44 & 5.71 & $-$0.27 [$-$0.45, $-$0.10] \\
Qwen2.5-32B & 227 & $-$1.49 & $-$1.53 & 74\% & 67\% & 0.39 [0.25, 0.49] & 3.02 [2.69, 3.35] & 0.76 & 4.96 & 5.11 & $-$0.15 [$-$0.32, 0.02] \\
Qwen2.5-72B & 185 & $-$0.99 & $-$1.30 & 63\% & 70\% & 0.29 [0.13, 0.43] & 2.60 [2.23, 3.02] & 0.55 & 4.75 & 5.02 & $-$0.27 [$-$0.46, $-$0.10] \\
Llama-3.1-8B & 183 & $-$1.09 & $-$1.31 & 85\% & 84\% & 0.42 [0.21, 0.59] & 1.48 [1.25, 1.73] & 0.74 & 2.28 & 2.44 & $-$0.16 [$-$0.23, $-$0.09] \\
Mistral-7B & 225 & $-$1.05 & $-$1.24 & 70\% & 70\% & 0.24 [0.10, 0.37] & 2.58 [2.22, 2.93] & 0.59 & 3.78 & 3.89 & $-$0.11 [$-$0.21, $-$0.02] \\
Mistral-Small-24B & 150 & $-$0.95 & $-$0.91 & 85\% & 81\% & 0.27 [0.08, 0.44] & 1.39 [1.10, 1.68] & 0.56 & 1.86 & 2.01 & $-$0.16 [$-$0.23, $-$0.08] \\
phi-4 & 160 & $-$0.65 & $-$0.72 & 68\% & 71\% & 0.55 [0.43, 0.66] & 1.48 [1.26, 1.72] & 0.92 & 2.30 & 2.37 & $-$0.07 [$-$0.15, 0.01] \\
\midrule
\multicolumn{12}{@{}l}{\textit{Each rule, range over the ten readers}} \\
\multicolumn{5}{@{}l}{Adding (3)} & 47\%--67\% & 0.24--0.55 & 1.54--3.94 & 0.26--0.73 & & & \\
\multicolumn{5}{@{}l}{Averaging (8)} & 67\%--84\% & 0.24--0.55 & 1.39--3.65 & 0.55--0.92 & & & \\
\multicolumn{5}{@{}l}{Kawada and Kellis's law (3)} & 29\%--50\% & 0.06--0.37 & 2.64--6.84 & 0.05--0.39 & & & \\
\multicolumn{5}{@{}l}{Luce's rule (7)} & 40\%--87\% & 0.05--0.28 & 1.46--5.68 & 0.03--0.51 & & & \\
\multicolumn{5}{@{}l}{Max (1)} & 63\%--84\% & 0.00--0.30 & 1.47--3.97 & 0.01--1.27 & & & \\
\multicolumn{5}{@{}l}{Averaging, weights tied (3)} & 42\%--58\% & 0.15--0.53 & 1.77--4.18 & 0.15--0.72 & & & \\
\multicolumn{5}{@{}l}{Adding, one share per kind (7)} & 65\%--85\% & 0.26--0.53 & 1.34--3.60 & 0.58--1.37 & & & \\
\multicolumn{5}{@{}l}{Adding in full (0)} & 23\%--42\% & $-$0.03--0.17 & 4.90--13.00 & $-$0.01--0.07 & & & \\
\bottomrule
\end{tabular}
\caption{Each question's change, predicted from the single cells against the observed one, for the weaker passage beside the stronger, in logits. Upper block, averaging per reader: the mean predicted and observed change; the share of questions with an observed drop and the share on which prediction and observation have the same sign; their correlation, the root-mean-square error of their difference and the calibration slope; and, on all pair cells, the cross-validated RMSE of averaging and of a gradient-boosted regressor, with their difference. Lower block: each rule's range over the ten readers, with its number of constants. Predictions are cross-validated, except those of adding in full, which has no constants.}
\label{tab:posthoc-fit}
\end{table*}

\paragraph{An exploratory test of fixed shares.}
Beside the two controls above, the stronger passage loses far less than fixed shares predict, so its share of its shift depends on its partner, as in an average (Table~\ref{tab:posthoc-fixed}).
The test is exploratory, designed after the controls above and Table~\ref{tab:app-second} had been read.
Fitted to all pairs, adding with one share per kind of passage keeps a share $d_S$ of the stronger passage's shift beside any partner (Table~\ref{tab:shares}, ``Stronger'').
When a control $C$ replaces the filler, the rule therefore predicts a change of $\kappa/2+[L(C,C)-L_0]/2-(1-d_S)(\bar S-L_0)$ in the stronger passage's log-odds, where $\bar S=\tfrac12[L(S,\square)+L(\square,S)]$, $\kappa$ is the rule's constant, and $C$'s own contribution is read from the cell with $C$ in both slots.
The controls never entered the fit, so the prediction is out of sample.
The test compares it with the observed change $G(C;S)$ by their mean difference over the qualifying questions, positive when the stronger passage loses less than fixed shares predict, and secondarily by the slope of the observed change on $\bar S-L_0$ across questions, which fixed shares put at $-(1-d_S)$; each interval refits $d_S$ and $\kappa$ on the resample.
For the off-topic passage, fixed shares predict a loss of 1.29 to 4.37 logits, the observed change lies between $-$0.42 and $+$0.18, and observed minus predicted lies between $+$1.41 and $+$4.15, every interval above zero.
For placeholder text, fixed shares predict $-$4.83 to $-$0.99 against an observed $-$0.11 to $+$1.12, and observed minus predicted lies between $+$1.78 and $+$4.72, again every interval above zero.
Across questions the observed change barely moves with the stronger passage's shift: its slope is $-$0.068 to $-$0.003 for the off-topic passage and $-$0.019 to $+$0.006 for placeholder text, against $-$0.311 to $-$0.205 under fixed shares, flatter in every reader for both controls, although noise in the cell $(S,\square)$, which enters the change and the shift with opposite signs, biases the slope toward the fixed-share value.
The stronger passage thus keeps nearly all of its shift beside the controls and 0.69 to 0.79 of it beside the retrieved partners of the fit, as an average's share would and a fixed share cannot.
The test fits no weight of the averaging rule to the controls, since no cell of a control beside a filler was scored; averaging enters only as the prediction that a partner without weight leaves the stronger passage where it is.

The test has two limits.
First, $C$'s own contribution comes from a cell that holds $C$ at the stronger passage's token count in its first slot, while the cells beside $S$ hold it at the weaker passage's, so the estimate assumes that this contribution does not depend on length; with the contribution set to zero, observed minus predicted still lies between $+$1.22 and $+$3.36 for the off-topic passage and between $+$1.60 and $+$3.54 for placeholder text.
Second, the result would also follow if a reader set aside text that it recognises as off-topic and added the rest with fixed shares.
Beside the top-ranked irrelevant passage, however, a retrieved passage without the answer that is part of the fit, the stronger passage loses 1.45 to 3.78 logits (Table~\ref{tab:app-second}), so its share differs between partners there too; the test shows that the share depends on the partner, and no more.
On the questions with no clipped cell among the six cells used, observed minus predicted lies between $+$1.24 and $+$3.80 for the off-topic passage and between $+$1.65 and $+$3.69 for placeholder text, with slopes flatter than fixed shares predict in every reader.
This variant and the one that sets $C$'s own contribution to zero were added after the test, and every interval stays above zero in both.
The observed changes were checked against those of the controls above by their means; both come from the same formula and cells.

\begin{table*}[tp]
\centering
\scriptsize
\setlength{\tabcolsep}{2.6pt}
\begin{tabular}{@{}lrrllrrll@{}}
\toprule
 & & & \multicolumn{2}{c}{Off-topic passage} & \multicolumn{4}{c}{Placeholder text} \\
\cmidrule(lr){4-5}\cmidrule(l){6-9}
Reader & $d_S$ & \begin{tabular}[b]{@{}r@{}}Fixed-share\\slope\end{tabular} & \begin{tabular}[b]{@{}l@{}}Observed $-$\\predicted [95\% CI]\end{tabular} & Slope [95\% CI] & Observed & Predicted & \begin{tabular}[b]{@{}l@{}}Observed $-$\\predicted [95\% CI]\end{tabular} & Slope [95\% CI] \\
\midrule
Qwen2.5-1.5B & 0.79 & $-$0.205 & $+$1.41 [1.19, 1.64] & $-$0.025 [$-$0.052, $-$0.001] & $+$0.12 & $-$1.66 & $+$1.78 [1.58, 2.00] & $+$0.001 [$-$0.009, 0.011] \\
Qwen2.5-3B & 0.74 & $-$0.258 & $+$3.95 [3.56, 4.34] & $-$0.008 [$-$0.035, 0.019] & $-$0.11 & $-$4.83 & $+$4.72 [4.34, 5.11] & $-$0.008 [$-$0.025, 0.009] \\
Qwen2.5-7B & 0.79 & $-$0.213 & $+$3.25 [2.80, 3.72] & $-$0.025 [$-$0.057, 0.003] & $+$0.08 & $-$3.15 & $+$3.23 [2.77, 3.71] & $-$0.019 [$-$0.040, $-$0.000] \\
Qwen2.5-14B & 0.75 & $-$0.248 & $+$3.59 [2.94, 4.29] & $-$0.033 [$-$0.072, 0.003] & $+$0.07 & $-$3.93 & $+$4.00 [3.39, 4.65] & $-$0.012 [$-$0.044, 0.016] \\
Qwen2.5-32B & 0.71 & $-$0.287 & $+$3.70 [3.06, 4.39] & $-$0.007 [$-$0.034, 0.020] & $+$0.02 & $-$3.99 & $+$4.00 [3.37, 4.70] & $-$0.011 [$-$0.029, 0.006] \\
Qwen2.5-72B & 0.74 & $-$0.263 & $+$4.15 [3.41, 4.92] & $-$0.020 [$-$0.049, 0.006] & $+$0.09 & $-$3.84 & $+$3.92 [3.21, 4.69] & $+$0.002 [$-$0.014, 0.018] \\
Llama-3.1-8B & 0.69 & $-$0.311 & $+$1.76 [1.41, 2.12] & $-$0.003 [$-$0.033, 0.027] & $+$0.06 & $-$1.87 & $+$1.93 [1.61, 2.24] & $-$0.011 [$-$0.029, 0.006] \\
Mistral-7B & 0.71 & $-$0.293 & $+$3.16 [2.71, 3.62] & $-$0.068 [$-$0.106, $-$0.031] & $-$0.02 & $-$3.28 & $+$3.25 [2.83, 3.68] & $-$0.009 [$-$0.030, 0.009] \\
Mistral-Small-24B & 0.73 & $-$0.267 & $+$1.64 [1.30, 2.02] & $-$0.004 [$-$0.025, 0.013] & $+$0.03 & $-$1.82 & $+$1.86 [1.52, 2.25] & $+$0.006 [$-$0.003, 0.016] \\
phi-4 & 0.76 & $-$0.241 & $+$1.47 [1.20, 1.73] & $-$0.051 [$-$0.080, $-$0.023] & $+$1.12 & $-$0.99 & $+$2.11 [1.82, 2.42] & $-$0.016 [$-$0.045, 0.015] \\
\bottomrule
\end{tabular}
\caption{The exploratory test of fixed shares, per reader. $d_S$: the stronger passage's share under adding with one share per kind of passage (Table~\ref{tab:shares}); fixed shares give the change caused by a control a slope of $-(1-d_S)$ on the stronger passage's shift. Observed $-$ predicted: the mean over the qualifying questions of the observed change minus the change that fixed shares predict when the control replaces the filler beside the stronger passage, in logits. Slope: of the observed change on the stronger passage's shift, across questions. Table~\ref{tab:shares} gives the off-topic passage's observed and predicted changes.}
\label{tab:posthoc-fixed}
\end{table*}

\paragraph{Answers generated with one BOS token.}
When the answers that assign the passage roles are generated after one BOS token, as the log-odds are scored, DiD stays below zero in the three readers whose original answers followed two (Appendix~\ref{app:readers}; Table~\ref{tab:posthoc-roles}).
For Llama-3.1-8B, Mistral-7B and Mistral-Small-24B we generated again, with each prompt encoded as for scoring, the answers from which the roles come: $S$, $M$, $F$ and $F'$ each alone under both wordings, greedily, and the closed-book answer under the first wording, once greedily and eight times at temperature 0.7 with a new seed.
The runs used cards of the same architecture and precision as the original runs, and Mistral-Small-24B the same model revision and multi-GPU settings.
A question keeps its roles when $S$ leads to the gold answer under both wordings, $M$ under at least one and stays pure, $F$ and $F'$ leave the reader wrong under both, and the question stays unknown, with answers scored by string matching against the extended aliases.
DiD is then recomputed, on the questions that keep their roles, from the test's own log-odds, which were scored after one BOS token.
It is $-$1.54 [$-$2.18, $-$0.94] for Llama-3.1-8B, $-$2.05 [$-$2.70, $-$1.42] for Mistral-7B and $-$1.56 [$-$2.18, $-$1.00] for Mistral-Small-24B, against $-$1.50, $-$1.99 and $-$1.35 on all questions; the reading set in advance, an upper bound below zero, holds in all three.
The roles hold on 93 of 183, 134 of 225 and 96 of 150 questions, about half to two thirds of them.
$S$ keeps its role on 98\% to 100\% of questions and $M$ leads to the answer on 86\% to 94\%; the condition that fails most often is that $F$ and $F'$, which contain the answer, leave the reader wrong under both wordings, which 69\% to 78\% of questions meet.
Part of this loss comes from the extended aliases, which the selection run did not use: with them, the original answers already keep only 164, 204 and 136 of these questions (next paragraph).
The rest comes with the new encoding and the new seed for the closed-book samples, which change the verdict on 73, 72 and 40 questions.
Questions that failed a role with two BOS tokens and would pass with one were not checked, since that needs a new selection run and new test cells.

\begin{table*}[tp]
\centering
\scriptsize
\setlength{\tabcolsep}{3.5pt}
\begin{tabular}{@{}lrrrllrl@{}}
\toprule
 & & & \multicolumn{3}{c}{Extended aliases, original answers (exploratory)} & \multicolumn{2}{c}{One BOS token} \\
\cmidrule(lr){4-6}\cmidrule(l){7-8}
Reader & $n$ & \begin{tabular}[b]{@{}r@{}}DiD, all\\questions\end{tabular} & Roles hold & DiD [95\% CI] & $\Delta$ [95\% CI] & Roles hold & DiD [95\% CI] \\
\midrule
Qwen2.5-1.5B & 664 & $-$1.77 & 618 (93\%) & $-$1.83 [$-$2.07, $-$1.61] & $-$1.11 [$-$1.23, $-$0.99] & -- & -- \\
Qwen2.5-3B & 588 & $-$2.86 & 551 (94\%) & $-$2.91 [$-$3.36, $-$2.47] & $-$1.01 [$-$1.22, $-$0.82] & -- & -- \\
Qwen2.5-7B & 422 & $-$2.78 & 384 (91\%) & $-$2.76 [$-$3.34, $-$2.15] & $-$1.74 [$-$2.07, $-$1.40] & -- & -- \\
Qwen2.5-14B & 248 & $-$2.39 & 218 (88\%) & $-$2.58 [$-$3.46, $-$1.64] & $-$1.78 [$-$2.31, $-$1.24] & -- & -- \\
Qwen2.5-32B & 227 & $-$2.46 & 193 (85\%) & $-$2.61 [$-$3.45, $-$1.86] & $-$1.57 [$-$2.05, $-$1.12] & -- & -- \\
Qwen2.5-72B & 185 & $-$1.97 & 160 (86\%) & $-$1.65 [$-$2.54, $-$0.84] & $-$1.18 [$-$1.54, $-$0.78] & -- & -- \\
Llama-3.1-8B & 183 & $-$1.50 & 164 (90\%) & $-$1.53 [$-$2.02, $-$1.07] & $-$1.35 [$-$1.61, $-$1.12] & 93 (51\%) & $-$1.54 [$-$2.18, $-$0.94] \\
Mistral-7B & 225 & $-$1.99 & 204 (91\%) & $-$1.95 [$-$2.57, $-$1.35] & $-$1.28 [$-$1.65, $-$0.95] & 134 (60\%) & $-$2.05 [$-$2.70, $-$1.42] \\
Mistral-Small-24B & 150 & $-$1.35 & 136 (91\%) & $-$1.33 [$-$1.85, $-$0.85] & $-$0.92 [$-$1.18, $-$0.69] & 96 (64\%) & $-$1.56 [$-$2.18, $-$1.00] \\
phi-4 & 160 & $-$1.32 & 143 (89\%) & $-$1.50 [$-$1.97, $-$1.06] & $-$0.80 [$-$1.10, $-$0.50] & -- & -- \\
\bottomrule
\end{tabular}
\caption{DiD on the questions whose passage roles still hold when the conditions on the role answers are checked again, in logits. Extended aliases (exploratory): the conditions checked against the extended aliases on the original answers, with $\Delta$ on the same questions. One BOS token: the conditions checked on answers generated again after one BOS token, for the three readers whose original answers followed two BOS tokens. Roles hold: the number of questions, with its share of $n$. DiD, all questions: Table~\ref{tab:readers}.}
\label{tab:posthoc-roles}
\end{table*}

\paragraph{An exploratory check of the roles under the extended aliases.}
Under the extended aliases that scoring uses, the roles hold on 85\% to 94\% of each reader's questions, and on those questions DiD stays below zero in every reader, as it does on all questions (Table~\ref{tab:posthoc-roles}).
The selection run assigned the roles with the dataset's aliases, while the test scores every cell against the extended ones (Appendix~\ref{app:readers}).
We applied the conditions of the paragraph above, with the extended aliases, to the original answers of all ten readers, and recomputed DiD and $\Delta$ on the questions whose roles hold.
The questions it removes are those on which $F$ or $F'$, or the closed-book answers, give an answer that the extended aliases accept; $S$ and $M$ meet their conditions on every question.
DiD lies between $-$2.91 and $-$1.33, every upper bound below zero (the largest $-$0.84), and $\Delta$ between $-$1.78 and $-$0.80, every interval below zero.
The analysis was designed after the answers generated with one BOS token had shown that the extended aliases alone remove about a tenth of three readers' questions, and it is exploratory.
Questions that failed the selection under the dataset's aliases and would pass under the extended ones were not checked, since the selection run kept only the questions that passed.

\end{document}